\documentclass[11pt,a4paper,onecolumn]{googledeepmind}
\usepackage{mathtools,multirow,placeins,flafter,float}
\usepackage[hyphens]{xurl}
\usepackage[numbers,sort&compress]{natbib}

\usepackage[capitalize,noabbrev,nameinlink]{cleveref}
\definecolor{ewmblue}{HTML}{244D6B}
\colorlet{blue}{ewmblue}
\renewcommand{\titlefont}{\color{ewmblue}\normalfont\bfseries\fontsize{19}{21}\selectfont}
\renewcommand{\headingfont}{\color{ewmblue}\normalfont\bfseries\fontsize{13}{14}\selectfont}
\newcommand{\reportname}{A Coactive Code World Model for Multi-Agent Environments}
\newcommand{\reporttitle}{CS:WM: \reportname}
\hypersetup{colorlinks=true,allcolors=ewmblue,
  pdftitle={\reporttitle},
  pdfauthor={Weiyu Ma, Zeyuan Gong, Xinyu Cui, Jian Zhao}}
\renewcommand{\absfont}{\normalfont\fontsize{10}{12}\selectfont}
\newcolumntype{Y}{>{\raggedright\arraybackslash}X}
\renewcommand{\footrule}{\textcolor{black}{\DefaultFootRule}}
\fancypagestyle{firststyle}{
  \fancyhf{}
  \fancyhead[L]{\headerfont Preprint}
  \fancyhead[R]{\headerfont December 2026}
  \fancyfoot[R]{\footerfont\thepage}
  
  }
\newcommand{\code}[1]{\texttt{\small\detokenize{#1}}}
\newcommand{\E}{\mathbb{E}}

\title{{\fontsize{32}{36}\selectfont CS:WM}\\[0.25em]\reportname\\[0.4em]{\large A Case Study on Counter-Strike 2: Model Architecture, Training, and Inference}}
\makeatletter
\renewcommand\AB@authnote[1]{\if0#1\else\textsuperscript{\normalfont#1}\fi}
\makeatother
\author[0]{Weiyu Ma\textsuperscript{\normalfont\textdagger}}
\author[1]{Zeyuan Gong}
\author[2]{Xinyu Cui}
\author[3,4,*]{Jian Zhao}
\affil[1]{KAUST}
\affil[2]{Institute of Automation, Chinese Academy of Sciences}
\affil[3]{Zhongguancun Academy}
\affil[4]{Zhongguancun Institute of Artificial Intelligence}
\makeatletter
\g@addto@macro\@author{\par\vskip1pt{\Affilfont\textsuperscript{\textdagger}Project leader: \href{mailto:sc2meisah@gmail.com}{sc2meisah@gmail.com}\qquad
  \textsuperscript{*}Corresponding author: \href{mailto:jianzhao@zgci.ac.cn}{jianzhao@zgci.ac.cn}}\par
  \vskip10pt{\fontsize{10}{12}\selectfont\bfseries Project page and videos:\enspace
  \url{https://sc2musa.github.io/CS2_World_Model/}}\par}
\makeatother
\date{}
\begin{document}
\begin{abstract}
World models simulate how an environment evolves under action and how that evolution appears to an observer. Most video world models are single-agent: they predict future pixels for one camera directly from ego actions, entangling environment dynamics with visual synthesis and losing causal consistency when multiple agents act concurrently under partial observability. We introduce the \emph{Coactive Code World Model}, a factorized paradigm that separates executable multi-agent dynamics from neural observation rendering. At each step, an executable code engine resolves all agents' joint actions to advance a single, persistent, observer-invariant world state; a typed interface and shared neural renderer then synthesize first-person observations for any chosen viewpoint at rendering time. Because dynamics live in code rather than pixels, off-screen actions persist faithfully and switching observers preserves the underlying world. We instantiate this paradigm in \textbf{CS:WM} on Counter-Strike~2 (CS2), a demanding ten-agent 3D testbed across seven environments, pairing a coding-agent-authored Rust engine with a single map-aware video Transformer. On 145 views from 42 held-out windows, the final renderer generates eight-second 720p videos from one initial frame with a median per-view pixel error of 22.4 on a 0--255 scale (improving over 24.1 before multiview alignment in 121 views). Driven by Rust-engine rollouts without retraining on a separate proxy-refined renderer, trajectories remain within 100 world units of recorded play in 34 of 40 views, where rendering error stays close to recorded-state inputs (23.9 vs.\ 21.8). By decoupling coding-agent-authored dynamics, a typed state-to-observation interface, and shared neural rendering, CS:WM demonstrates a domain-agnostic blueprint toward generalized multi-agent world models beyond CS2.
\end{abstract}
\maketitle

\begin{figure}[!htbp]
\centering
\includegraphics[width=\linewidth]{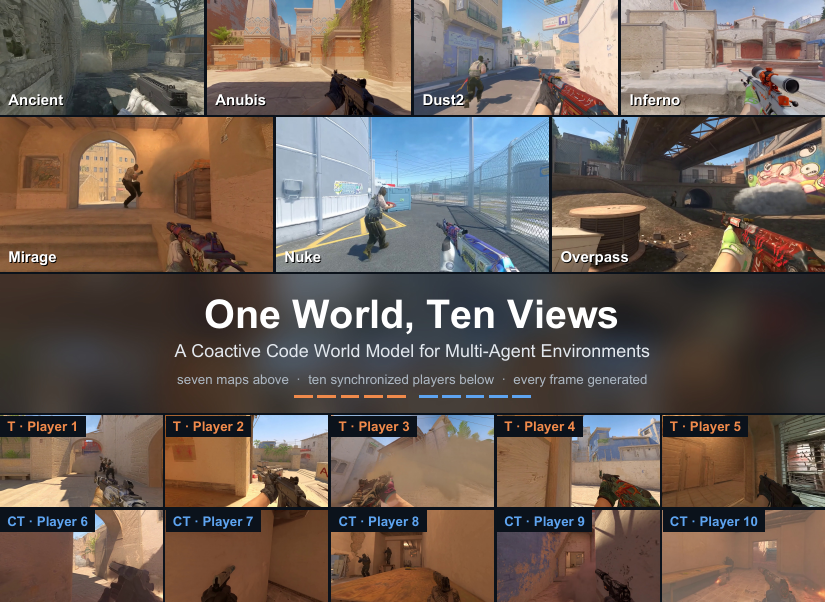}
\caption{\textbf{Seven maps and ten players, all generated.} Top: frames of the final model on the seven supported maps, four seconds into held-out benchmark windows; the seven windows are independent and were selected visually (\cref{sec:selection}). Bottom: all ten player views of one Mirage round at the same instant, five seconds into the window, five Terrorists (T) and five Counter-Terrorists (CT), rendered with shared weights from one synchronized world state. This roster comes from the map-aware renderer (Stage~3), because the stored outputs of the final model contain at most six views per window. The band behind the title is a blurred copy of the adjacent frames; the frames themselves are only extracted and resized.}
\label{fig:teaser}
\end{figure}

\section{Introduction}
\label{sec:introduction}

An interactive multi-agent environment admits two complementary descriptions. One is an evolving \emph{world state}: the positions, dynamics, and attributes of all agents and objects, together with the discrete events that alter them. The other is an \emph{observation} of that state: what a particular agent perceives from a particular viewpoint at a particular instant. Under partial observability, every agent contributes to the evolution of the shared world through its actions while witnessing only a local slice of it. An action taken out of sight must therefore causally persist and govern what another agent encounters later.

Recent video world models predict future observations conditioned on agent controls \citep{bruce2024genie,guo2025mineworld}, entity-directed instructions, or descriptions of overlapping events \citep{zhu2026incantation,shu2026tie}. Most of these systems are single-agent, entangling latent state transitions with pixel synthesis for a single camera. Multi-agent extensions coordinate observations across several viewpoints through learned shared state or peer exchange \citep{cai2026mass,ye2026worldcast}, yet a structural failure persists when one agent modifies the world outside another's field of view. If one agent moves an object or changes a shared variable while another is away, the second agent should later observe the updated world consistently; benchmarks of multi-agent video models show how readily off-screen interventions vanish or contradict each other upon revisit \citep{xu2026multiworldbench}.

We address this bottleneck with the \emph{Coactive Code World Model}, extending the code world model paradigm \citep{chen2026code} to coactive multi-agent interaction. The formulation factorizes world modeling into two explicitly coupled modules:
(i)~an \emph{executable code engine} that takes the joint actions of all agents at each simulation step to advance a single, persistent, inspectable world state, and
(ii)~a \emph{shared neural renderer} that translates that state into high-dimensional first-person observations for any chosen \emph{point-of-view (POV) agent} (the POV player in our Counter-Strike~2 case study).
Because rules, collisions, and long-horizon state variables live in code rather than inside video latents, off-screen actions persist without drift and counterfactual interventions are exact. Because the choice of POV agent enters only at rendering time, switching viewpoints at a fixed instant changes whose observation is synthesized while leaving the underlying world unchanged: the \emph{world state is invariant to the choice of observer}.

As a demanding, full-scale instantiation of this paradigm, we build \textbf{CS:WM} on Counter-Strike~2 (CS2). Rather than being a narrow game target, CS2 stresses virtually every failure mode of multi-agent embodied simulation: ten concurrently acting agents in two interacting teams, 64\,Hz continuous and discrete control, severe 3D occlusion across multi-room and multi-floor architectures, extreme geometric sensitivity where small pose errors shift architectural edges by many pixels, distinct rendering conventions between third-person agent bodies and the POV agent's hands and weapon, long-horizon room revisits requiring appearance continuity beyond local image similarity, and multiple asynchronous clocks spanning native control ticks, 32\,Hz video, and temporally compressed video latents. In CS:WM, a coding-agent-authored Rust engine resolves all ten agents' joint inputs to advance the shared state, while a single map-aware video Transformer renders 720p first-person observations across seven environments (Ancient, Anubis, Dust2, Inferno, Mirage, Nuke, and Overpass) using shared weights for every camera.

Crucially, this factorization points beyond CS2 toward \emph{generalized multi-agent world models}. While our trained renderer weights and executable dynamics in this report cover the seven CS2 environments, the underlying architecture is domain-agnostic: an explicit multi-agent state updated by code, a typed state-to-observation condition compiler that keeps scene geometry, world-indexed appearance, past observation memory, ego pose, and agent entities in separate channels, and a pretrained video foundation model adapted to render those conditions consistently across viewpoints. As coding agents become increasingly capable of synthesizing, verifying, and calibrating executable simulators for new physical, robotic, and interactive domains, the Coactive Code World Model provides a modular blueprint for generalized world simulation---combining the exact causal persistence of code with the perceptual fidelity of generative video models.

In CS:WM, the renderer is trained on OpenCS2 and the CS2 portion of our Esports World Model Dataset \citep{opencs2,ma2026esports} in four stages: visual domain adaptation, a duration and resolution curriculum, map-aware training on calibrated geometry, and synchronized multiview alignment, which yields the final model. At inference, the Rust engine writes trajectories in the same typed schema as recorded matches, allowing the renderer to synthesize observations from engine-driven rollouts without further training. The project page\footnote{\url{https://sc2musa.github.io/CS2_World_Model/}} hosts synchronized multi-agent video streams on a shared replay clock.

Because dynamics and rendering are factorized, we evaluate state evolution and observation synthesis independently (\cref{sec:results}). On a synchronized benchmark of 42 held-out windows across all seven environments (six per map), the final renderer generates eight-second 720p videos per view from one observed frame and the recorded state trajectory (\cref{fig:teaser,fig:final_timeline1,fig:final_multiview}). Across 145 scored views, the median per-view pixel difference from the recording is 22.4 on the 0--255 scale, growing mainly in the first second and varying little across environments (\cref{sec:results_quantitative}). To test closed-loop state evolution under joint agent actions, we drive a separate proxy-refined renderer with Rust-engine trajectories without retraining: in 34 of 40 selected replay views, the simulated POV agent stays within 100 world units of the recorded path throughout the window, and scripted movement and turning interventions produce the expected viewpoint responses (\cref{sec:results_engine}). \Cref{sec:methods} details the typed interface, renderer architecture, training data mixtures, four-stage training recipe, Rust engine calibration, and evaluation protocol; \cref{sec:showcase} and \cref{sec:visual_catalogue} present qualitative and extended visual results; \cref{sec:related} situates the work in the world-model literature; \cref{sec:limitations} discusses evaluation challenges, generalization toward broader domains, and limitations; and \cref{app:negative} documents negative results that informed the final design.

This technical report makes three contributions:
\begin{enumerate}
    \item \textbf{The Coactive Code World Model paradigm for multi-agent simulation.} We formulate multi-agent world modeling around a single executable code state advanced by joint actions and a shared, observer-invariant neural renderer. This domain-agnostic factorization preserves off-screen causal persistence across viewpoints and outlines a modular path toward generalized multi-agent world models.
    \item \textbf{A full-scale instantiation (CS:WM) with decoupled state and observation evaluation.} Using CS2 as a high-complexity ten-agent 3D testbed across seven environments, we connect a coding-agent-authored Rust engine to a single 720p video Transformer through a shared typed state schema, enabling independent measurement of executable state fidelity and view-specific rendering quality.
    \item \textbf{Architecture, staged multiview training, and diagnostic failure analysis.} We detail the typed condition compiler, four-stage training pipeline (spanning visual adaptation, curriculum scaling, calibrated geometric conditioning, and synchronized multiview alignment), and failure analysis tracing errors to state dynamics, camera-state projection, or neural rendering.
\end{enumerate}

\section{Results}
\label{sec:results}

\subsection{The final system}
\label{sec:results_system}
\begin{figure}[!tbp]
\centering
\includegraphics[width=\linewidth]{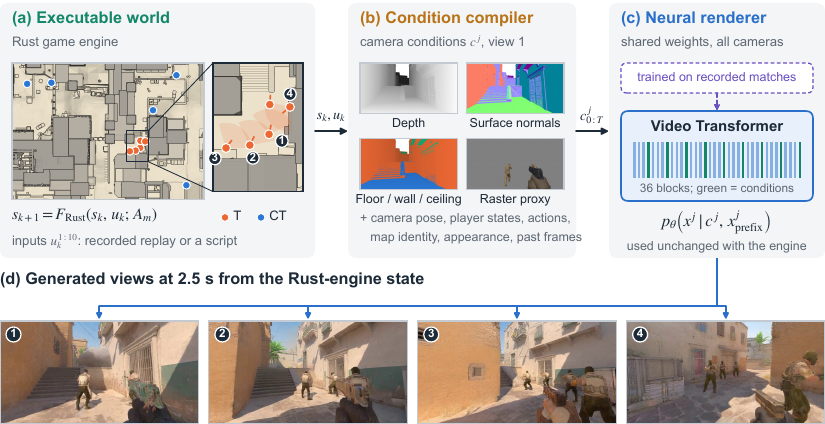}
\caption{\textbf{CS:WM at inference: executable state and neural observations.} One Dust2 window at 2.5\,s. (a)~The Rust engine holds one state for all ten players (orange: T, blue: CT); the zoom shows the four rendered T players and their fields of view. (b)~The condition compiler turns the shared state, the map assets, and past observations into the conditions of each camera; shown for view~1, with geometry rasterized from the collision mesh. (c)~The renderer is trained on recorded matches only and used unchanged with the engine. (d)~Frames generated from the engine state by the proxy-refined renderer, the renderer of the engine experiments (\cref{sec:results_engine}).}
\label{fig:system}
\end{figure}

\Cref{fig:system} shows CS:WM at inference on one Dust2 window. A Rust game engine holds one state for all ten players and advances it under the game rules. For each camera, a condition compiler projects that state, the canonical geometry and appearance of the map, and past observations into camera-specific conditions, and a latent video Transformer renders the camera's video from these conditions and one clean frame. The same weights render every camera. During training the state comes from recorded matches; at inference the engine writes its states in the same format and takes the place of the recording, and the renderer is used without further training. \Cref{sec:system,sec:renderer,sec:engine} describe the interface, the renderer, and the engine.

\begin{figure}[p]
\centering
\includegraphics[width=\linewidth,height=0.78\textheight,keepaspectratio]{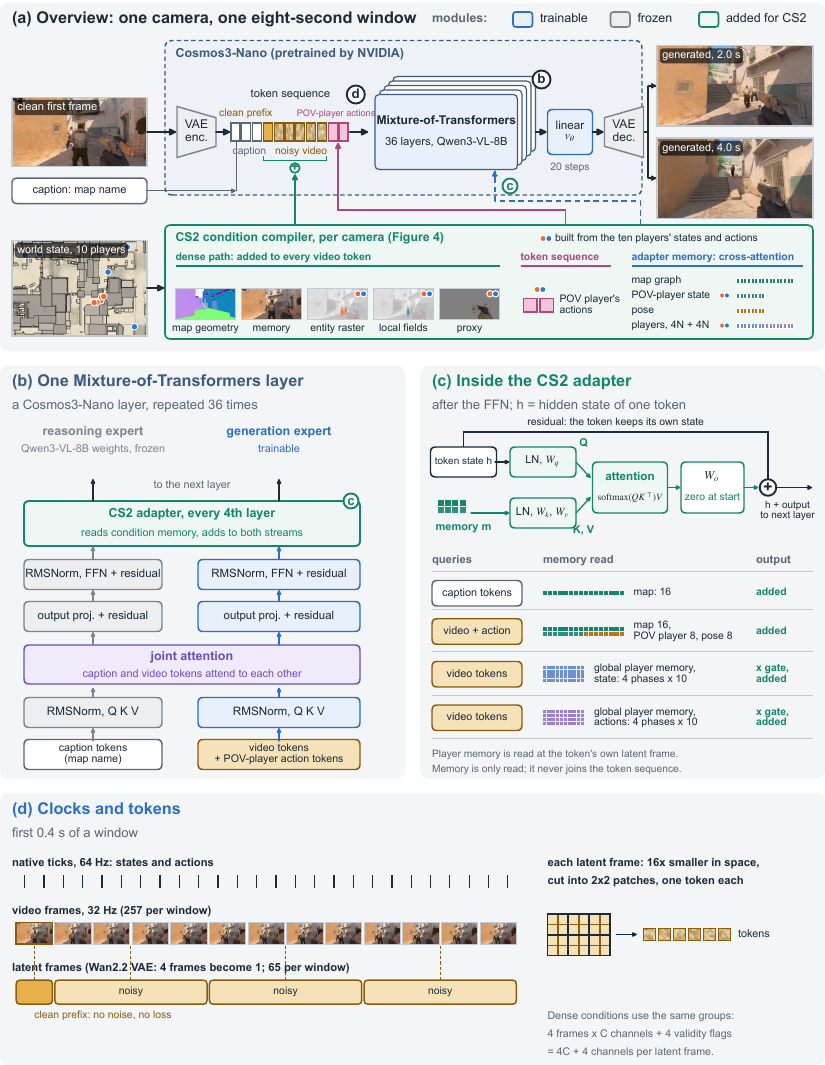}
\caption{\textbf{Architecture of the renderer: Cosmos3-Nano with the CS2 adapter.} (a)~One camera, one eight-second window. Dashed: the pretrained Cosmos3-Nano (frozen Wan2.2 VAE, 36-layer Mixture-of-Transformers on Qwen3-VL-8B, linear velocity head). The token sequence holds the caption tokens, the video tokens (clean prefix and noisy latents), and the action tokens of the POV player, whose view is rendered. The CS2 compiler feeds three paths: dense residuals added to every video token before layer~1 (green), action tokens (pink), and adapter memory (blue, dashed); a two-color dot marks inputs built from the ten players. Circled letters mark the parts enlarged in (b)--(d). (b)~One layer: frozen reasoning expert for caption tokens, trainable generation expert for video and action tokens, joint attention, and the CS2 adapter after every fourth layer. (c)~The adapter's four cross-attention readouts (\cref{eq:adapter_read}): queries from the hidden state $h$ of a caption or video token, output starting at zero and added to $h$. (d)~The three clocks and how a window becomes tokens.}
\label{fig:renderer}
\end{figure}

\begin{figure}[p]
\centering
\includegraphics[width=\linewidth,height=0.85\textheight,keepaspectratio]{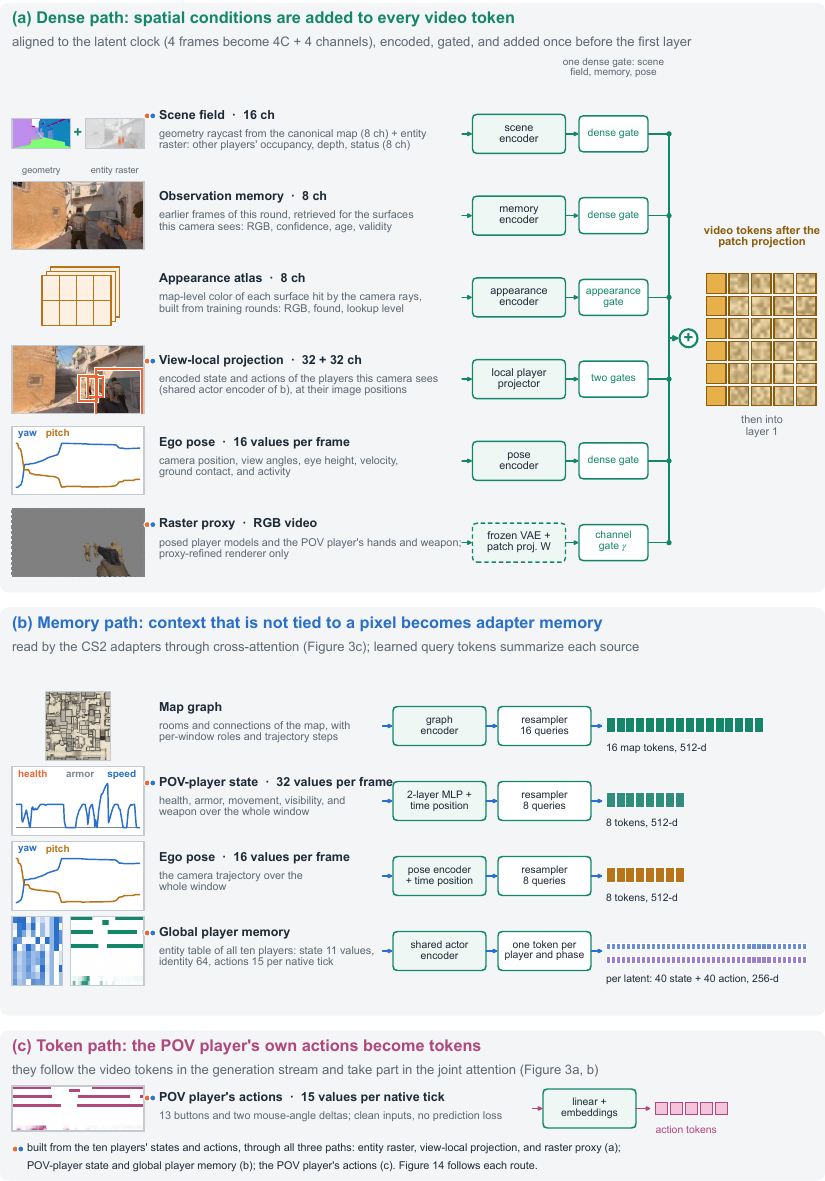}
\caption{\textbf{How the CS2 conditions enter Cosmos3-Nano.} View~2 of the Dust2 window of \cref{fig:system} at 2.0\,s. (a)~Dense path: image-aligned conditions are encoded, gated, and added to every video token before layer~1; visible players are outlined. (b)~Memory path: the map graph, the POV player's state and camera trajectory, and all ten players become memory tokens read by the adapters (\cref{fig:renderer}c). (c)~Token path: the POV player's actions (last 2\,s shown) become action tokens. A two-color dot marks inputs built from the ten players. The appearance glyph is schematic, and the map is drawn as its collision mesh.}
\label{fig:conditions}
\end{figure}

\Cref{fig:renderer} shows the renderer, which is built on the pretrained Cosmos3-Nano model \citep{nvidia2026cosmos3}. Its frozen Wan2.2 video autoencoder encodes the clean first frame, and its 36-layer Mixture-of-Transformers, built on Qwen3-VL-8B, generates the rest of the window: in every layer, caption tokens pass through a frozen reasoning expert and video tokens through a trainable generation expert, with separate weights and one joint attention over both. On this backbone we add the CS2 conditions along two paths (\cref{fig:conditions}). Conditions tied to image positions, such as the map geometry, the appearance atlas, past observations, and the visible players, are encoded and added to the video tokens before the first layer. Context that is not tied to a pixel, namely the map graph, the POV player's state and camera trajectory, and the state and actions of all ten players, is encoded into memory tokens, which are built from the current window and, unlike the observation memory of past pixels, store no image content; after the feed-forward block of every fourth layer, a CS2 adapter reads this memory through cross-attention and adds the result to the caption and video tokens. Its outputs start at zero, so training begins from the unchanged pretrained model. Stage~4 adds supervision across synchronized views during training only; at inference every camera is rendered in a separate call. \Cref{sec:renderer} describes every component.

The final model is the \emph{multiview renderer}, obtained in four stages from the pretrained Cosmos3-Nano video model (\cref{fig:training_lineage}): adaptation to the visual domain of CS2, a duration and resolution curriculum, map-aware training on calibrated geometry with the state and actions of all players, and 300 updates of synchronized multiview alignment. All stages read recorded matches. We call the model after the third stage the \emph{map-aware renderer}; it is the parent of the final model and its baseline in the comparisons below. A separate 3,200-update branch from the map-aware renderer, the \emph{proxy-refined renderer}, additionally conditions on a raster proxy of the players and of the POV player's hands and weapon. \Cref{sec:datasets} gives the data of every stage, and \cref{sec:multistage_training} its objectives and optimization and the measurements that motivated it.

The final model is evaluated on a synchronized benchmark of 42 eight-second 720p windows from held-out matches, six per map (\cref{sec:benchmarks}). In four of the six windows of a map, a group of 2, 3, 5, or 10 players see each other or the same players; in the other two, 2 or 3 players fight. Each view is generated from the recorded state trajectory of its window and one clean first frame, with the sampling settings of \cref{sec:setup}. The engine experiments of \cref{sec:results_engine} use the proxy-refined renderer.

\subsection{Generated observations of seven maps and ten players}
\label{sec:results_maps}
\label{sec:results_multiview}
\begin{figure}[!tbp]
\centering
\includegraphics[width=\linewidth]{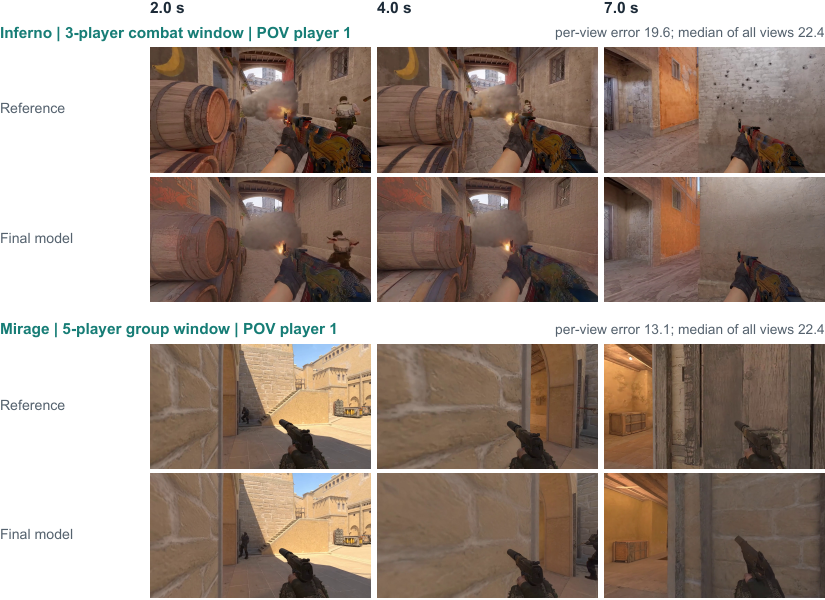}
\caption{\textbf{The final model follows the recording over the eight-second window.} Reference and final-model frames at 2, 4, and 7 seconds for two visually selected views: a T player with a rifle in a 3-player combat window on Inferno, and a CT player with a pistol in a 5-player group window on Mirage. \Cref{fig:final_timeline1,fig:final_timeline2} show the median-error view of every map, chosen by rule.}
\label{fig:results_timeline}
\end{figure}

\Cref{fig:teaser} shows the final model on all seven maps and, rendered by the map-aware renderer, all ten POV players of one Mirage round. On all seven maps the generated video keeps the map structure and follows the camera through movement and turns up to seven seconds: walls, doorways, and buildings appear where the recording shows them, with the materials and lighting of each map, and players and smoke appear in roughly the recorded places. Each view is generated in a separate call with the same weights, so agreement between views comes only from the shared world state and the conditions compiled from it: players and smoke that one POV player sees appear in the views of the others from their own positions. The differences from the recording lie in detail and in transient content: contrast is slightly lower, colors deviate in places, and the item in the POV player's hands sometimes differs (\cref{sec:results_failures}). \Cref{fig:results_timeline} compares the generated video with the recording over time on two maps, and \cref{sec:showcase} shows the corresponding visual results: two visually selected views per map, the median-error view of every map next to the recording over time, and all five POV players of the 5-player window of every map.

\subsection{Quantitative evaluation}
\label{sec:results_quantitative}
On the 145 scored views, the median per-view difference between the final model's video and the recording is 22.4 on the 0--255 scale (interquartile range 19.3--26.6). The first frame is given, so it differs from the recording only by the autoencoder reconstruction (median 2.2); the generated frames reach a median of 19.0 after one second and about 24 by eight seconds. The difference varies little between maps, from 20.1 on Anubis to 23.7 on Nuke, and more between window types: it is lowest in the 2-player group windows (13.7) and highest in the 2-player combat windows (26.9). The largest values come from views the model does not reproduce, such as a POV player inside smoke or a view through a sniper scope (\cref{sec:results_failures}). These measures average over the whole frame: they respond strongly to global color and contrast and hardly to deformations of the hands, weapon, and players, which are therefore judged visually (\cref{sec:metric_limits,sec:metric_discussion}). \Cref{sec:result_tables} lists every measure, and \cref{sec:training_multiview} compares the final model with the map-aware renderer it is trained from.

\subsection{Driving the renderer with the Rust engine}
\label{sec:results_engine}
\label{sec:engine_results}
\begin{figure}[!tbp]
\centering
\includegraphics[width=\linewidth]{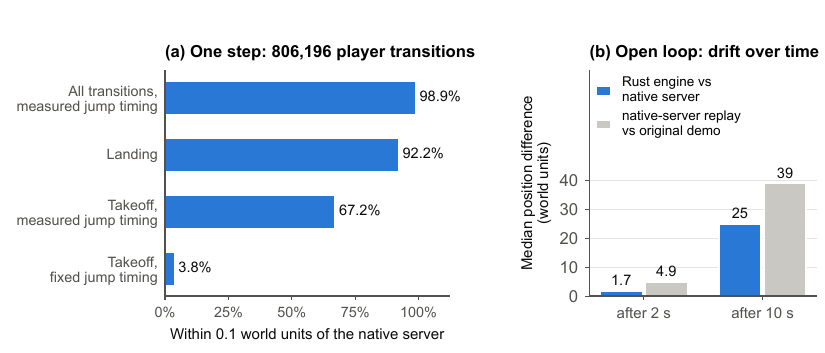}
\caption{\textbf{The Rust engine moves players like the native CS2 server.} One Dust2 recording with 20 rounds. (a)~Share of one-step transitions within 0.1 world units of the server; takeoff needs the measured jump timing. (b)~Median position difference after 2 and 10\,s of open-loop rollout, against the native server and, for reference, server replay against the demo (\cref{tab:native}).}
\label{fig:native_movement}
\end{figure}

\paragraph{The engine reproduces native movement.} On one Dust2 recording with 20 rounds and ten players, 806,196 one-step player transitions of the Rust engine are compared with the native CS2 server (\cref{sec:engine}). When the measured within-tick jump timing is supplied, the median one-step position error is 0.001 world units and 98.9\% of transitions are within 0.1 units (\cref{fig:native_movement}a and \cref{tab:native}); takeoff is the hardest case. In open-loop rollouts with fixed jump timing, the median difference from the native server is 1.7 units after two seconds and 25 units after ten seconds, while native-server replay itself departs from the original demo by 4.9 and 39 units over the same horizons, because a demo does not record every input (\cref{fig:native_movement}b).

\begin{figure}[!tbp]
\centering
\includegraphics[width=\linewidth]{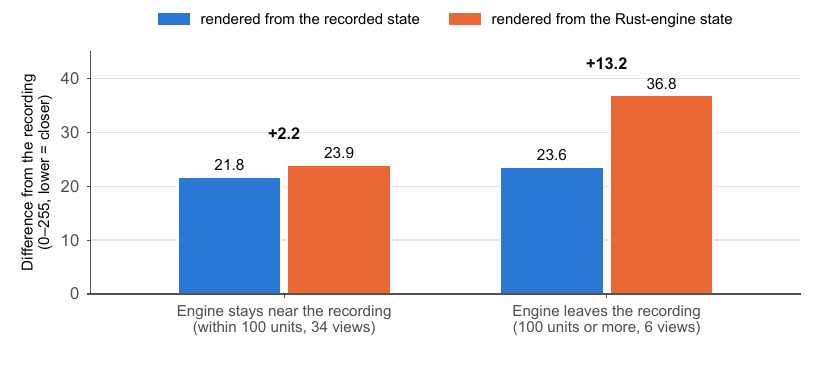}
\caption{\textbf{Rust-engine states render as well as recorded states unless the engine leaves the recorded path.} Median difference from the recording (0--255, lower is closer) of the proxy-refined renderer with recorded and with engine states, for the 34 views whose engine trajectory stays within 100 world units and the 6 that drift farther; bold: the increase with engine states (\cref{tab:engine}).}
\label{fig:engine_groups}
\end{figure}

\begin{figure}[!tbp]
\centering
\includegraphics[width=\linewidth]{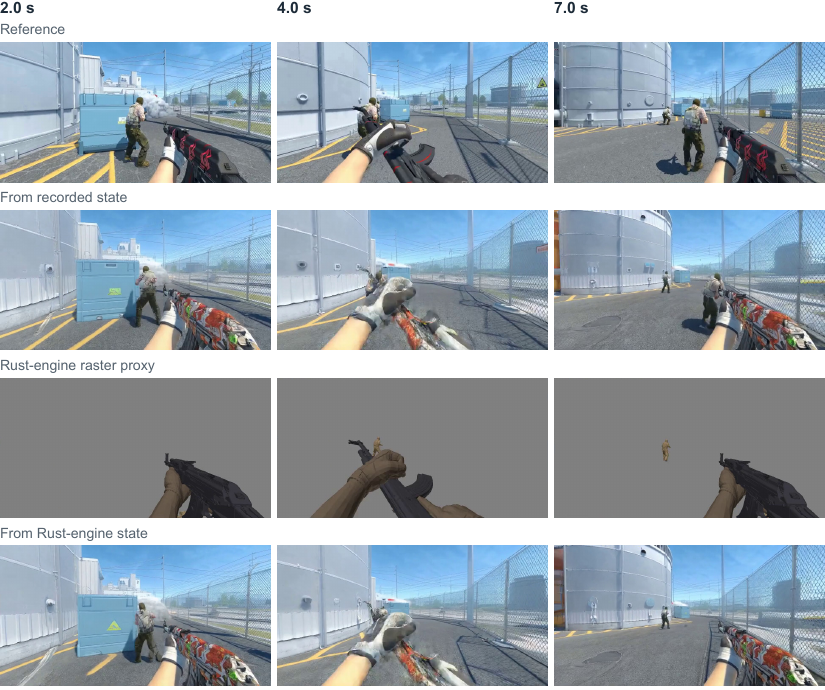}
\caption{\textbf{Rust-engine rendering over time.} A T player on Nuke at 2, 4, and 7 seconds. Rows show the reference, generation from recorded states, the Rust-engine raster proxy, and generation from Rust states. Both generated rows use the proxy-refined renderer with the fixed default first-person camera. The maximum position deviation of the POV player in this window is about eight world units.}
\label{fig:engine_temporal}
\end{figure}

\paragraph{Rendering from engine states.} The engine replays 40 benchmark views from their recorded prefixes with the demo inputs and with combat and round rules enabled (\cref{sec:integration_protocols}). The comparison fixes the proxy-refined renderer, the sampling settings, and the default first-person camera, and changes only the source of the state trajectory: recorded state or Rust replay state. Across 40 views, median full-frame MAE changes from 22.230 to 24.415, and the first-two-second median from 19.720 to 20.520 (\cref{tab:engine}). Median hands-and-weapon proxy-edge agreement stays at 0.428 and 0.427. For the 34 views whose engine trajectory stays within 100 units of the recording, Rust-state rendering is close to recorded-state rendering. The six high-deviation views have a much larger gap, 36.810 versus 23.575, because the engine moves the camera or players to different places (\cref{fig:engine_groups}). \Cref{fig:engine_temporal} shows a low-deviation example over time, and \cref{sec:showcase_engine} one view per map.


\paragraph{Code-level inputs change the generated view.} When the POV player's path is changed through the Rust input script, the rasterized players move relative to the new camera and the neural output shows the corresponding new viewpoint (\cref{fig:script}), so code-level input changes propagate through engine state and condition compilation to the generated video. Across the eight scripted views, median proxy-edge agreement is 0.422. The median MAE between scripted and replay outputs is 48.910, and the scripted output's MAE to the original demo is 51.440: changing the POV player's inputs changes the rendered view substantially. \Cref{sec:visual_catalogue} shows all 40 engine views and all eight scripted cases.

\subsection{Remaining errors}
\label{sec:results_failures}
\paragraph{Views the model does not reproduce.} \Cref{fig:final_failures} shows three failure types. When the POV player stands inside a smoke cloud, the recording is fogged, but the final model renders the scene behind the smoke. When the recording is seen through a sniper scope, the final model renders the unscoped first-person view: the four views with the highest per-view error (50 to 73) all contain such scoped stretches. And the item in the POV player's hands sometimes differs from the recording, for example a knife instead of a grenade.

\paragraph{Engine trajectories that leave the recording.} When the Rust engine drives the renderer, the main failure is a state trajectory that departs from the recording: the rendering then shows a different view, which is consistent with the engine state but far from the recorded video (\cref{fig:failures}). Player silhouettes also remain imperfect, and the hands and weapon are sometimes blurred or distorted; the proxy-refined branch improves both (\cref{sec:proxy_branch}).

\section{Methods}
\label{sec:methods}

This section describes how CS:WM (\cref{sec:results}) is built and evaluated: the interface between game state and video (\cref{sec:system}), the renderer (\cref{sec:renderer}), the training data and mixtures of every stage (\cref{sec:datasets}), the four training stages with the measurements that motivated each of them (\cref{sec:multistage_training}), the Rust engine and how it drives the renderer (\cref{sec:engine}), and the evaluation protocol (\cref{sec:setup}). Designs we tried and abandoned, with the measurements that ruled them out, are collected in \cref{app:negative}.

\subsection{State-to-video interface}
\label{sec:system}

\subsubsection{Problem formulation}
Let $m\in\mathcal M$ denote one of the seven supported maps, $A_m$ its canonical assets, $s_k$ the world state at native simulation tick $k$, and $u_k$ the inputs for the players at that tick. At inference, the game engine (\cref{sec:engine}) advances the state according to
\begin{equation}
    s_{k+1}=F_{\mathrm{Rust}}(s_k,u_k;A_m);
    \label{eq:transition}
\end{equation}
during training, the states are instead read from recorded matches. Any pseudorandom state used by the engine belongs to the executable state or its configured seed.

In our Coactive Code World Model, the joint input $u_k$ of all ten agents (players in CS2) updates a single world state from $s_k$ to $s_{k+1}$ in executable code. Each agent's action can therefore change the situation the others face on their next move. For example, once a player moves to cover a passage, an opponent entering it comes into that player's line of sight.

\begin{figure}[!tbp]
\centering
\includegraphics[width=\linewidth]{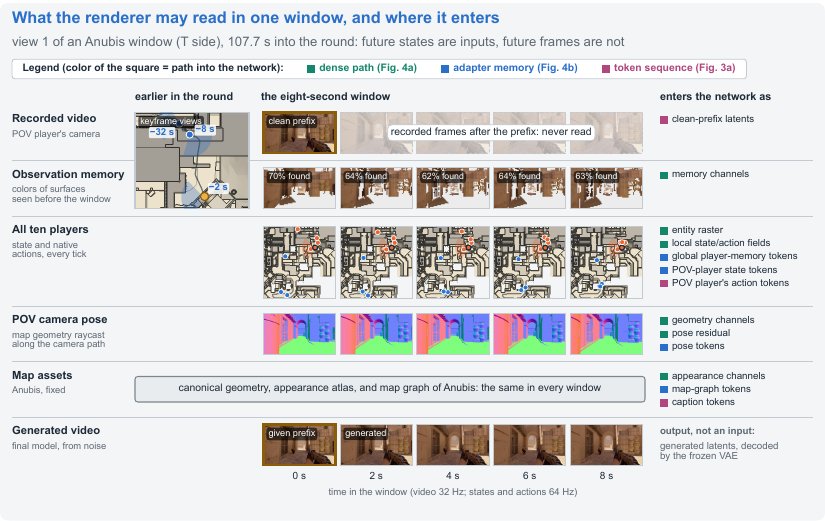}
\caption{\textbf{What the renderer may read in one window, and where each input enters.} View~1 of an Anubis window (T side), 107.7\,s into the round. Left: the POV player's views at the keyframes 32, 8, and 2\,s before the window; the one 128\,s before precedes the round. The observation memory is written from these keyframes and the prefix and only read during the window; here it is written from the prefix alone, with the share of map cells found. Player states and actions, camera pose, and map assets cover the whole window, future included; recorded frames after the prefix are never read. Right: the form in which each input enters the network; the color of its square gives the path, as keyed in the legend at the top.}
\label{fig:window_timeline}
\end{figure}

For POV player $j$, a condition compiler maps the state trajectory into frame-aligned rendering inputs,
\begin{equation}
    c_t^j=\mathcal C(A_m,s_{\mathcal I(t)},u_{\mathcal I(t)},j;\mathcal A_m,\mathcal H_{\leq p}),
    \label{eq:compiler}
\end{equation}
where $\mathcal I(t)$ is the native-tick interval associated with video frame $t$, $\mathcal A_m$ is the canonical appearance atlas, and $\mathcal H_{\leq p}$ is the observation memory, built from frames observed up to the end of the clean prefix: keyframes from earlier in the same round and the prefix itself (\cref{sec:appearance}). The neural observation model generates a suffix conditioned on that prefix and on the rendering conditions of the whole window:
\begin{equation}
    \hat x_{p+1:T}^j\sim p_\theta\!\left(x_{p+1:T}^j\mid x_{0:p}^j,c_{0:T}^j,m,\epsilon\right),
    \label{eq:renderer}
\end{equation}
where $\epsilon$ denotes the sampling noise. Within a bidirectional window the renderer reads the planned or replayed state conditions of every frame, while the observation memory holds only frames observed before the generated suffix, the earlier keyframes and the clean prefix: future state specifications are inputs, future reference images are not. \Cref{fig:window_timeline} shows what each input covers in one window.

The factorization separates two sources of error. The engine can diverge from a recorded trajectory while the renderer faithfully follows the new states, and a correct state trajectory can still be rendered with a missing player, wall, or weapon. The evaluation measures the two separately.

\subsubsection{Time-aligned interface}
The interface keeps three clocks: native 64\,Hz input and state ticks, the 32\,Hz source video, and the temporally compressed latents of the video autoencoder, which group four frames after the initial one. A video interval can contain several native input events; the action representation keeps their order and interval instead of collapsing them into one interpolated value. A validity mask marks missing or unavailable player states rather than fabricating a dense, always-alive roster. Map identity, player identity, team, state, actions, camera pose, and renderer-specific state remain separate fields.

At inference, the map identity and caption identify a known map, and the canonical geometry and appearance atlas are prepared assets. State and pose come from the chosen state source, either the recording or the Rust engine, and the raster proxy is rendered from those states. Observation memory reads only past frames, so replacing the state source requires no future game video. The window sampler takes the state trajectory of the whole window before synthesis.

\subsection{Map-aware renderer}
\label{sec:renderer}

\subsubsection{Backbone and division of responsibility}
The observation model is based on the Cosmos3-Nano Mixture of Transformers (MoT) architecture \citep{nvidia2026cosmos3}, which is built on Qwen3-VL-8B: 36 layers of hidden width 4,096, each with two sets of weights, a reasoning expert for text tokens and a generation expert for video tokens, which share one joint attention. A frozen video variational autoencoder (VAE) encodes RGB frames into latents and decodes the generated latents. The generation stream, its time embedding, and its latent/token projections are trainable during CS2 adaptation; the pretrained reasoning stream and tokenizer are frozen. Newly introduced condition modules are trainable, including those that provide context to the frozen pretrained stream.

\paragraph{Token sequence.}
\label{sec:token_sequence}
For one camera, the reasoning stream holds the caption tokens, and the generation stream holds the video tokens of the window followed by the POV player's action tokens (\cref{fig:renderer}a). The caption of the map-aware and final models is the fixed sentence ``First-person Counter-Strike 2 gameplay on \emph{map}.'': it names the map and nothing else. The POV player's side, health, and weapon, and the state and actions of the other players, are not written into the caption; they enter through the conditions of \cref{tab:conditions}. The video tokens are the patchified VAE latents of all 65 latent frames of the window. The first latent frame, or the first two for a short prefix (\cref{sec:data_stages}), encodes the clean observed frames: these \emph{prefix} tokens carry no noise, receive no timestep embedding, and are excluded from the loss, and the remaining latents are generated from noise while attending to them. The prefix is part of the pretrained image-to-video interface of Cosmos3-Nano, not a CS2 addition. The POV player's action tokens are described at the end of \cref{sec:fusion}. No other condition occupies a position in the sequence.

The renderer learns image formation and conditional visual dynamics over the supplied trajectory. At inference, the Rust transition function of \cref{eq:transition} is the only source of state updates: moving a player in the image does not change collision, health, inventory, or round state. \Cref{tab:conditions} lists all conditions, and \cref{fig:renderer} shows how they enter the network.

\begin{table}[!tbp]
\caption{\textbf{Every condition and how it enters the network.} Groups follow the paths of \cref{fig:conditions}; the entity table feeds both the dense and the memory path. Sizes are source or encoder features, not token counts.}
\label{tab:conditions}
\centering\footnotesize
\setlength{\tabcolsep}{4pt}
\begin{tabularx}{\linewidth}{@{}l l Y l@{}}
\toprule
Condition & Size & Content & Enters as \\
\midrule
\multicolumn{4}{@{}l}{\emph{Dense path: per-pixel conditions added to every video token (\cref{fig:conditions}a)}} \\
World-view geometry & 8 channels & Log depth; camera normals; hit, floor, wall, and ceiling masks from canonical raycasts & scene field \\
Entity raster & 8 channels & Other players: team-relative occupancy and inverse depth; alive, health, armor, visibility confidence & scene field \\
Observation memory & 8 channels & RGB of surfaces seen earlier in the round (keyframes and clean prefix); confidence, age, validity, disocclusion, source reliability & memory encoder \\
Canonical appearance & 8 channels & RGB, lookup-found indicator, four lookup-level indicators; built from training matches & atlas encoder \\
Local state/action fields & 32 channels each & View-local projection: encoded state and actions of the players this camera sees, at their image positions (\cref{fig:entity_table}c) & two encoders \\
Ego pose & 16 values/frame & Position, angles, eye height, velocity, trigonometric angles, ground fields, activity & pose residual \\
Raster proxy & RGB video & Posed players and the POV player's hands and weapon; proxy-refined renderer only & frozen VAE \\
\midrule
\multicolumn{4}{@{}l}{\emph{Adapter memory: tokens read by cross-attention (\cref{fig:conditions}b, \cref{fig:renderer}c)}} \\
Map graph & 16 values/area & Navigation areas and walkable links (8 values/link); room, portal, stair, floor features; start, route, neighbor roles (\cref{fig:map_graph}) & 16 tokens \\
POV-player state & 32 values/frame & Health, armor, team, movement, visibility summaries, weapon state, renderer validity & 8 tokens \\
Ego pose & 16 values/frame & The camera trajectory over the window & 8 tokens \\
Global player memory & 256 each & Encoded state and actions of every player at every frame phase (\cref{fig:entity_table}b) & $4N{+}4N$ per latent \\
\midrule
\multicolumn{4}{@{}l}{\emph{Entity table of all $N$ players: input of the shared actor encoder (\cref{fig:entity_table}a)}} \\
World-player state & 11 values/player & Position, yaw and pitch, velocity, health, armor, weapon; team, alive, and validity are separate & both paths \\
Native player actions & 15 values/tick & Thirteen buttons and two mouse-angle deltas, with tick timing and validity & both paths \\
Player identity & 64 values & Fixed key-derived identity code & both paths \\
\midrule
\multicolumn{4}{@{}l}{\emph{Token sequence (\cref{fig:renderer}a)}} \\
POV player's actions & 15 values/tick & The rendered player's own buttons and mouse deltas & action tokens \\
Caption & text & ``First-person Counter-Strike 2 gameplay on \emph{map}.'' & caption tokens \\
\bottomrule
\end{tabularx}
\end{table}

\subsubsection{Geometry and map-view features}
For each video frame, the canonical map assets are raycast from the POV player's camera. Eight geometry channels encode log depth, camera-space normals, hit validity, and floor, wall, and ceiling indicators. Eight entity-raster channels encode teammate and enemy occupancy and inverse depth together with alive, health, armor, and line-of-sight confidence, giving a 16-channel scene field. A separate 16-dimensional ego-pose feature represents position, orientation, eye height, velocity, trigonometric angles, ground information, and activity, and a 32-dimensional POV-player state feature records player and renderer state separately from actions.

The world camera uses a $106.26^\circ$ horizontal field of view, matching the recorded video. Calibration matters: a correct map raycast with an incompatible camera produces widespread edge and depth errors (\cref{sec:training_problems}). The POV player's hands and weapon follow a separate first-person camera convention (\cref{sec:proxy}).

\begin{figure}[!tbp]
\centering
\includegraphics[width=\linewidth]{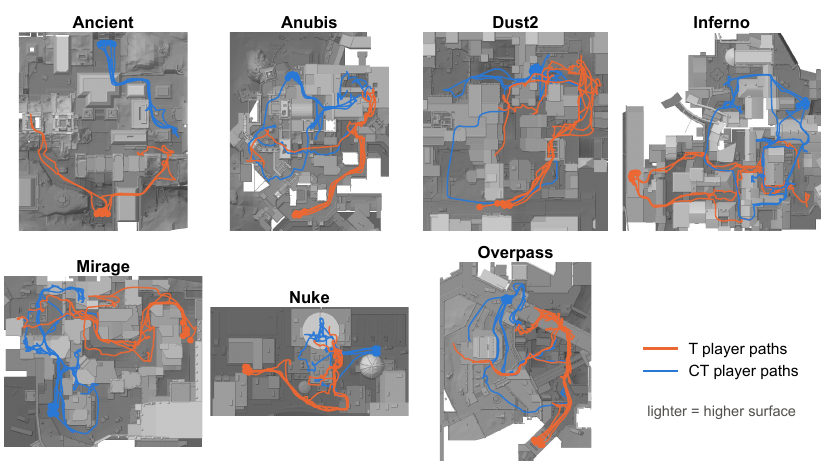}
\caption{\textbf{The seven maps.} Collision meshes of the Rust engine from above (lighter is higher), with the recorded paths of all ten players in one round of each map (orange: T, blue: CT). The renderer's geometry is raycast from the more detailed canonical render meshes.}
\label{fig:map_meshes}
\end{figure}

\begin{figure}[!tbp]
\centering
\includegraphics[width=\linewidth]{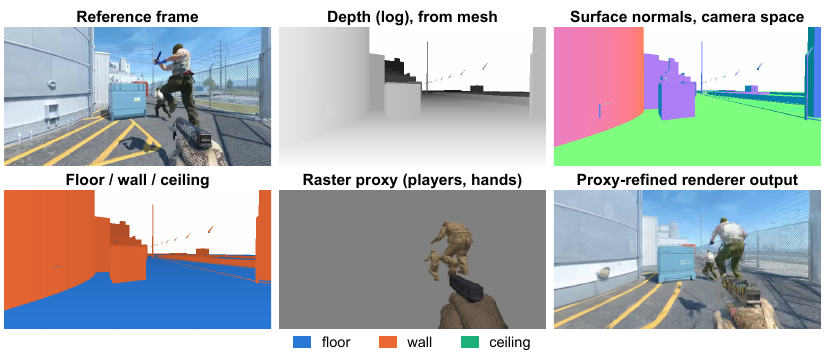}
\caption{\textbf{From map mesh to geometry channels.} One Nuke frame at 4\,s (T side, two players in view): log depth, camera normals, and floor/wall/ceiling classes rasterized from the collision mesh at the recorded camera pose (training raycasts the canonical render mesh), with the raster proxy and the proxy-refined renderer's output.}
\label{fig:mesh_conditions}
\end{figure}

Rays start at the POV player's eye: the recorded position raised by an eye height of 64 world units when standing and 46 when crouching, with a short linear transition when the crouch input changes. Yaw and pitch set the camera axes, and one ray passes through the center of each cell of an $80\times45$ raster; Embree \citep{wald2014embree}, through Open3D \citep{zhou2018open3d}, finds the first triangle of the canonical render mesh that each ray meets. For training, the raycasts of every view are computed once and stored as the depth and the index of the hit face of each cell; the eight channels are rebuilt from them whenever a window is read. Log depth is $\log(1+d)/\log(1+4096)$, with the depth $d$ clipped at 4,096 world units. The normal is that of the hit face, turned toward the camera and expressed in the camera axes. A hit whose normal has a vertical component of magnitude at least 0.65 is floor when the ray points downward and ceiling otherwise; every other hit is wall. The same raycast gives each cell a face identity, a world-space hit point, and a world-space normal, by which the canonical atlas and the observation memory are indexed (\cref{sec:appearance}). Before encoding, each frame of the scene field is resized to the latent token grid, bilinearly for depth, normals, and the entity raster, and by nearest neighbor for the hit and class masks. At inference, the rays are cast in the same way from the Rust-engine states. \Cref{fig:map_meshes} shows the seven maps, and \cref{fig:mesh_conditions} illustrates the geometry channels for one frame.

Dense fields are matched to the latent clock by keeping their ordered source frames. The map-view encoder handles the initial frame separately and packs each subsequent group of four source frames, appending per-frame validity, so an input with $C$ channels becomes a $4C+4$-channel representation. Spatial convolutions, normalization, and nonlinearities map it to the Transformer feature dimension. The convolutional temporal kernel is one, so frame order is carried by the packed channels and changes within a latent interval, such as a turn, a shot, a crouch, or a player appearing, are preserved. Continuous fields are resized with continuous interpolation, and masks keep discrete validity.

\subsubsection{Map graph: the POV player's surroundings}
\label{sec:map_graph}
The geometry channels describe only what the camera sees. The map graph supplies the layout around the POV player that lies outside the view: the room the POV player is in, the rooms the window passes through, and the areas connected to them. Its nodes are the navigation areas of the map's Source~2 navigation mesh, between 1,969 (Ancient) and 3,938 (Overpass) per map, and its directed edges are the walkable connections between areas. Rooms are groups of areas computed once per map by Louvain community detection (resolution 2) on the area graph, with each connection weighted by $1/(1+d/128)$ for its length $d$ in world units and by a further factor of 0.05 if it climbs more than 64 units; rooms follow connectivity and are not the callout names used by players. Each area has 16 features: normalized center and extent, log area, degree, flags for areas on a room boundary (portal), on stairs or height changes, and with ladders, a floor level in 64-unit height steps, room size, a dynamic-area flag, and two constant indicators. Each edge has 8: normalized offset and length, portal, vertical, and floor-change flags, and an inverse-distance term.

For each window, the POV player's position at every frame is assigned to a room, through the $128\times128\times64$-unit grid cell of an area or, failing that, the nearest area. Every area then receives one of four roles: \emph{start} for the areas of the room occupied at the first frame; \emph{route} for the areas of the other rooms entered during the window, together with their order of first entry normalized to $[0,1]$; \emph{neighbor} for areas connected by an edge to a start or route area; and \emph{global} for the rest. Because the state trajectory of the whole window is an input (\cref{sec:system}), the route covers the whole window. The node budget of 4,096 exceeds the area count of every map, so the whole graph is kept, and the POV player's surroundings are marked by the roles rather than by cropping the graph.

\begin{figure}[!tbp]
\centering
\includegraphics[width=\linewidth]{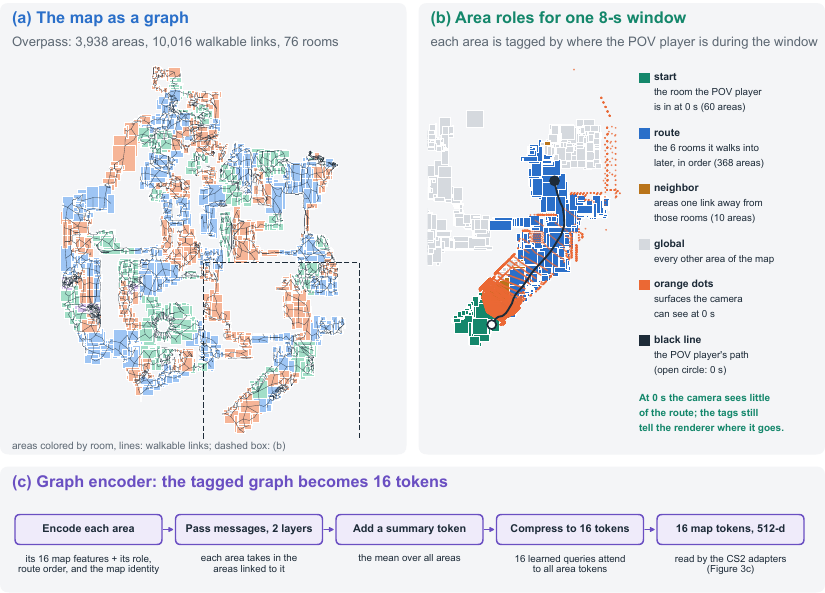}
\caption{\textbf{The map graph gives the renderer the layout around the POV player, including what the camera cannot see.} (a)~Overpass: 3,938 navigation areas joined by 10,016 walkable links and grouped into 76 rooms. (b)~Each area is tagged by the POV player's room at 0\,s (start), the rooms it enters later (route), their neighbors, and all others (global); shown for view~3 of an Overpass window over the first 8\,s of its record. The camera sees only the orange surfaces at 0\,s. (c)~The graph encoder turns the tagged graph into the 16 map tokens.}
\label{fig:map_graph}
\end{figure}

The graph encoder sums, for every area, projections of its features and normalized position, a role embedding, a projection of the route order, and an embedding of the map identity, at width 256. Two message-passing layers update each area from its incoming edges, and a global token, the mean over areas plus a learned token and the map embedding, is prepended. A learned resampler with 16 queries compresses these tokens into the 16 map tokens of width 512 that the map adapters read (\cref{sec:fusion}); the graph adds no per-pixel residual. \Cref{fig:map_graph} shows the graph of Overpass, the roles for one window, and the encoder.

\subsubsection{Canonical appearance and past observation memory}
\label{sec:appearance}
The canonical atlas is a persistent map asset built from training rounds, excluding evaluation matches. At a raycast hit, its lookup tries a fine surface cell, a fine world-space cell, a coarse surface cell, and finally a face-level fallback, with fine and coarse grids of 32 and 128 world units. An eight-channel lookup supplies normalized RGB, a found indicator, and four indicators of the lookup level; the found indicator marks surfaces without appearance. The atlas thus gives map-level appearance coverage.

The observation memory holds the colors of static map surfaces that the POV player has actually seen earlier in the current round, and is reset when the map, the geometry version, or the round changes. Unlike the atlas, which is the same for every round, it carries sequence-specific evidence, such as the current look of a surface the camera returns to. It works at the resolution of the raycast raster, $80\times45$ at 720p, so one memory cell covers $16\times16$ pixels. The memory is a fixed data structure, not a learned module: writing, storage, eviction, and lookup follow the rules below and have no parameters. The only learned part is the encoder that reads the looked-up raster, together with its gate (\emph{Reading} below). \Cref{fig:observation_memory} applies these rules, and the atlas lookup, to one window.

\paragraph{What is written.} Before any frame is generated, two sources are written in time order: up to four keyframes of the same round, taken 64, 256, 1,024, and 4,096 source frames (2, 8, 32, and 128\,s) before the window starts, of which only those inside the recorded round exist; and then the clean prefix, the first frame or the five frames of a short prefix. Training windows and the benchmark windows use the same keyframe offsets. Nothing else is written within a window, neither generated frames nor reference frames after the prefix.

\paragraph{Writing.} Every written frame comes with the raycast of its own camera, which gives each raster cell a mesh-face identity, a world-space hit point, and a normal. Cells without a map hit are skipped, and so are cells that may show something other than a static surface: fixed screen regions of the HUD, of the hands and weapon, and of the crosshair, and the region around every other player described next. The remaining cells are stored per mesh face as points with color, world position, normal, time, write confidence, and source reliability; cells with a write confidence below 0.05 are dropped. New points are appended to those already stored for their face. Two capacity rules then apply. A face keeps at most 64 points: when it has more, the selection starts from the newest, most reliable point nearest the face's center and adds points by farthest-point sampling, preferring newer and then more reliable points among equally distant ones, so that a revisited surface takes its new colors while its samples stay spread over the surface. The memory keeps at most 65,536 points: when it has more, whole faces are removed in order of the time they were last seen, oldest first.

\paragraph{Region around each player.} Players move, so their pixels must not be stored as the color of the surface behind them. For every occupied player slot of a written frame, a standing body 72 world units tall and 36 wide is projected at the player's depth through the $106.26^\circ$ camera; the box reaches from the head to 15\% of the body height below the feet and is widened on each side by 1.25\% of the larger raster dimension. For players in the POV player's line of sight, the whole box is excluded; for occluded or dead players, only the cells where the player lies in front of the raycast surface, or within 16 units behind it, are excluded. The same mask, enlarged by one raster cell, also removes these regions from the new-region weight of \cref{eq:weights}.

\paragraph{Reading.} After the prefix has been written, every frame of the window queries the memory with its own raycast. For a cell that hits face $f$ at point $X$ with normal $n$, the nearest stored point of the same face is accepted if it lies within 96 world units of $X$ and its normal $n'$ satisfies $n\cdot n'\geq0.35$. No camera motion is estimated from the images; association uses only the mesh face, the world position, and the normal. The eight channels of a cell are the stored RGB; the confidence $c\,\rho\,e^{-d/96}$, from the write confidence $c$ and the source reliability $\rho$, both one for recorded frames, and the distance $d$ to the stored point; the age of the observation, divided by 30\,s and clipped at one; a validity flag; a disocclusion flag, set where the raycast hits a surface for which the memory has no match, that is, a surface not yet seen in this round; and $\rho$. The memory has its own instance of the map-view encoder, which resizes validity and disocclusion as masks and age and reliability as continuous values, and it shares the dense gate of the scene field (\cref{sec:fusion}). Surfaces seen neither in the keyframes nor in the prefix have geometry in the raycast but no color in memory; for them, the renderer relies on the canonical atlas and on the backbone.

A map asset prepared from training data and previously observed frames are both available at deployment; reference frames of the target window after the prefix are not, and no condition reads them.

\begin{figure}[!tbp]
\centering
\includegraphics[width=\linewidth]{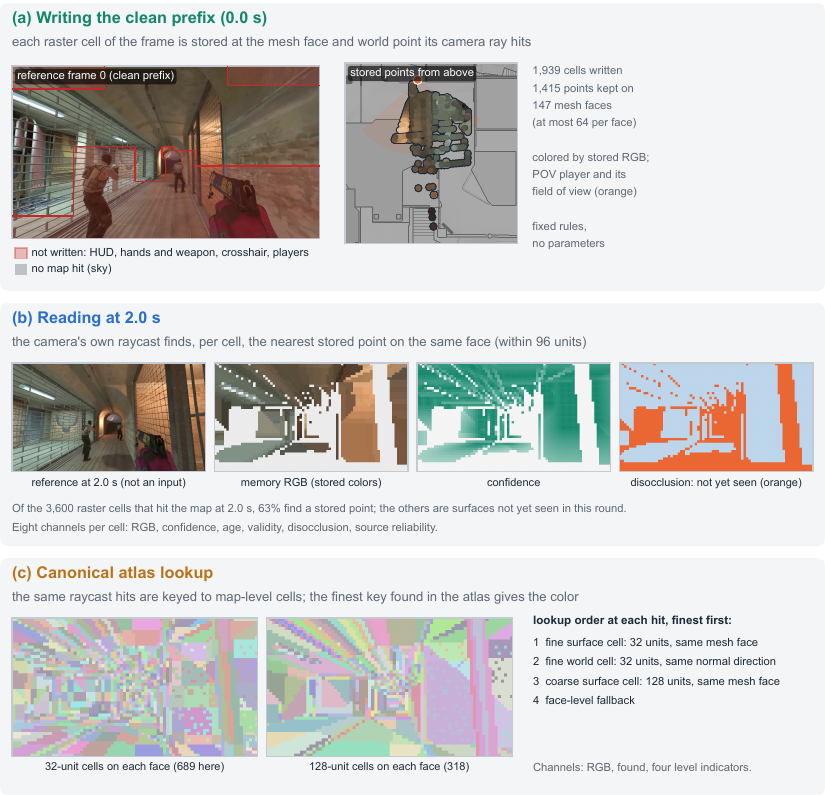}
\caption{\textbf{Observation memory and canonical atlas.} View~1 of a Mirage window (T side, Desert Eagle). (a)~Writing the clean prefix: cells in red outlines (HUD, hands and weapon, crosshair, players) are skipped, and 1,939 of 3,600 cells are written; right, the stored points from above. (b)~Reading at 2.0\,s with the camera's raycast: stored color, confidence, and disocclusion; 63\% of the map-hitting cells find a stored point. The reference is not an input. (c)~The atlas is keyed by the same hits, finest cell first. Only the prefix is written here (training also writes earlier keyframes); geometry is rasterized from the collision mesh.}
\label{fig:observation_memory}
\end{figure}

\subsubsection{Multiplayer world state: entity table and actor encoder}
\label{sec:players}
\begin{figure}[p]
\centering
\includegraphics[width=\linewidth,height=0.76\textheight,keepaspectratio]{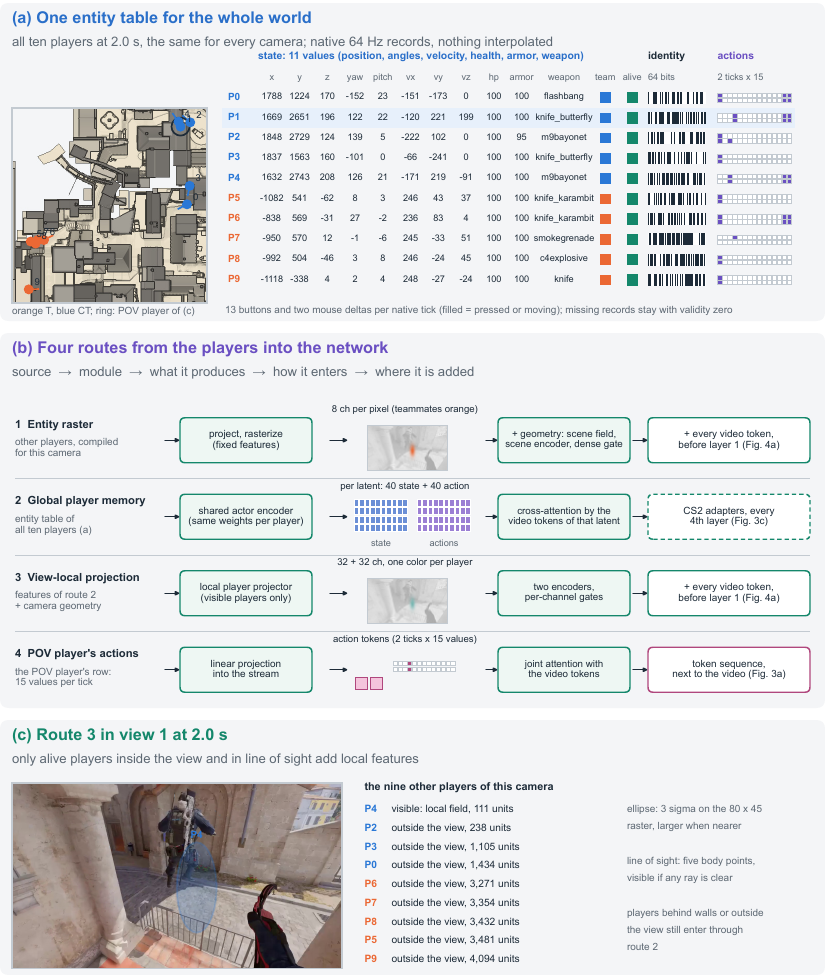}
\caption{\textbf{How the ten players enter the network.} An Inferno window at 2.0\,s, seen from a CT player. (a)~The entity table: one row per player with its state, identity code, and the actions of the frame's two native ticks; it is the same for every camera (shaded: the POV player of view~1). (b)~The four routes from the players to the network (\cref{tab:conditions}). (c)~Route~3 in view~1: one visible teammate adds local features over its $3\sigma$ ellipse; occluded and out-of-view players enter only through route~2. Colors in route~3 mark players, not feature values.}
\label{fig:entity_table}
\end{figure}

The players reach the network along four routes, drawn in \cref{fig:entity_table}b and listed in \cref{tab:conditions}. Three apply to every player: the entity raster inside the scene field of the dense path, the global player memory read by the adapters, and the view-local projection on the dense path; the last two are built from the entity table described here. The fourth carries the POV player's own actions into the token sequence. Every camera is rendered from one shared world state, so the players enter the renderer as a world-level entity table, not as a list prepared for one POV player. The table is the same for every POV player, one encoder whose parameters do not depend on the number of players is shared by all of them, a memory keeps every player at every frame, and a separate projection maps them into each camera (\cref{fig:conditions}). Only the eight-channel entity raster of \cref{tab:conditions} and the player mask of the observation memory are compiled per camera.

\paragraph{The entity table.} \Cref{fig:entity_table} shows the table, the global memory, and the projection for one frame. For each round, the native 64\,Hz records of all ten players are joined on the round's tick clock. For a window of $T$ video frames and $N$ players, the table holds the state $s\in\mathbb R^{T\times N\times 11}$ at the tick of every frame (position, yaw and pitch, velocity, health, armor, and semantic weapon class), with team, alive status, and state validity as separate $T\times N$ fields; and the actions of every native tick between consecutive frames, 15 values each (13 buttons and the two mouse deltas), with their tick indices, timestamps, and validity. A frame interval holds up to four ticks, usually two at 64 and 32\,Hz. Missing or invalid records stay in the table with zero payload and validity zero; nothing is interpolated or filled. Each player carries a 64-bit identity code, hashed from the round and the player's slot and scaled to $\pm\tfrac18$ per bit, so that identity is stable within the round and independent of row order and of the number of players. The table also records which entry is the POV player. Our data have $N=10$, but nothing in the model fixes $N$.

\paragraph{Shared actor encoder.} One encoder, applied to every player, maps the table to separate 256-dimensional state and action features. The state of a frame, with horizontal and vertical positions divided by 8,192 and 4,096 units, angles as sines and cosines, velocity divided by 320, health and armor by 100, and the weapon class by 64, passes through layer normalization and a two-layer perceptron. The actions of a frame interval fill four ordered tick slots, each holding the 15 action values, the tick's phase within the interval, its spacing from the previous tick, the interval length, and a validity bit; a two-layer perceptron encodes the resulting 76 values, so order and timing inside the interval are kept. The projected identity code and a team embedding are added to both features, followed by layer normalization and a residual perceptron, and invalid entries are set to zero. The encoder receives no POV-player-specific input.

\paragraph{Global player memory.} The latent clock groups four video frames (\cref{sec:system}). For every latent, the global memory holds one token per player and frame phase: $4N$ tokens of width 256 for the state and another $4N$ for the actions. Phase embeddings mark the frame inside the latent, an alive embedding is added to the state tokens, and invalid tokens are masked. Players outside the view or behind walls are kept, so this memory does not depend on the camera; it is neither compressed into a fixed number of tokens nor averaged over players. The adapters read it with the video tokens of the same latent as queries (\cref{sec:fusion}), so each part of the video reads the players at its own instant.

\paragraph{View-local projection.} For the POV player's camera, every other player is projected through the $106.26^\circ$ camera into eight geometry values: position in camera coordinates and distance, both divided by 4,096 units; screen coordinates; inverse distance $\iota=1/(1+d/128)$ for distance $d$; and line-of-sight confidence. Line of sight is traced against the map mesh from the POV player's eye to five body points, the pelvis, torso, head, and both shoulders, and a player is visible if any ray is clear. A small perceptron maps the player's shared feature, these values, and an embedding of its relation to the POV player (teammate, enemy, self, or unknown) to 32 channels, separately for state and actions. Each projected player covers an ellipse on the raycast raster ($80\times45$ at 720p) of three standard deviations around its screen position, with $\sigma_x=0.65+1.8\iota$ and $\sigma_y=1.25+4.5\iota$ cells, so nearer players cover more. A player contributes only if its state is valid, it is alive, inside the view, and in line of sight, and it is not the POV player; its action field additionally needs an action record. Where players overlap, the nearer one wins, and ties are broken by the stable identity, so the result does not depend on the order of the table. The two 32-channel fields are encoded by their own map-view encoders and added to the video tokens through separate zero-initialized per-channel gates.

This split makes visibility a property of the observation rather than of the world: an occluded player stays in the global memory but contributes no local feature. Because the table, the encoder, and the global memory are the same for every camera, rendering another player's view changes only the projection and the POV-player-specific inputs. This is what lets Stage~4 train several views of one window together with the same weights (\cref{sec:training_multiview}), and what lets the Rust engine drive any camera from its one world state.

\subsubsection{Raster proxy for players and the POV player}
\label{sec:proxy}
The raster proxy is used by the proxy-refined renderer (\cref{sec:proxy_branch}) and underlies its player-shape results and the engine-inference results in \cref{sec:results_engine}. Occupancy and bounding information do not specify a player's silhouette or weapon configuration. The proxy therefore renders posed player models and the POV player's hands and weapon on a neutral background, giving explicit image-space support for body configuration, visible equipment, and first-person geometry; backgrounds, appearance details, and residual motion are left to the learned renderer.

\begin{figure}[!tbp]
\centering
\includegraphics[width=\linewidth]{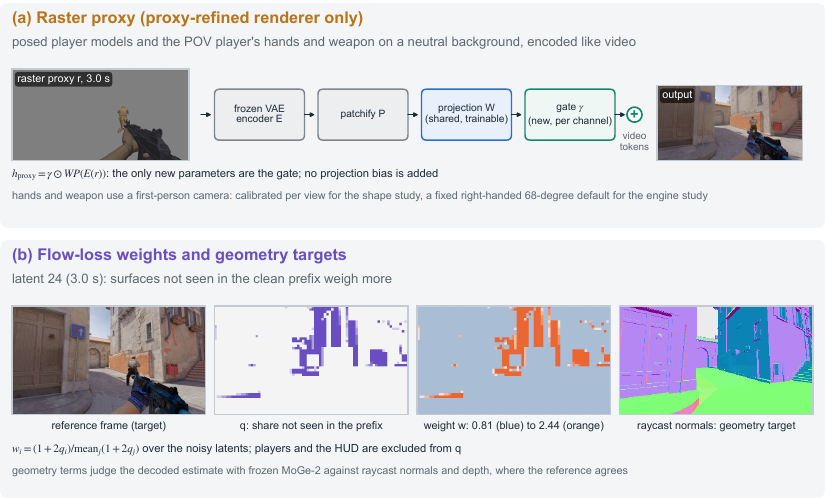}
\caption{\textbf{Raster proxy and flow-loss weights.} View~2 of an Inferno window (T side, Galil AR) at 3.0\,s. (a)~The raster proxy passes through the frozen VAE and the latent-to-token projection, is scaled by a per-channel gate, and is added to the video tokens (\cref{eq:proxy}); right, the proxy-refined renderer's output. (b)~The new-region weight of \cref{eq:weights} for latent~24, 0.81 to 2.44 after normalization over the window; right, raycast normals, a geometry target of the frozen MoGe-2 judge. Every static surface is treated as atlas-covered here; geometry is rasterized from the collision mesh.}
\label{fig:proxy_loss}
\end{figure}

Let $r$ denote a proxy video, $E$ the frozen VAE encoder, $P$ the latent patchification, and $W$ the weight of the existing trainable latent-to-token projection. Proxy features are injected as
\begin{equation}
    h_{\mathrm{proxy}}=\gamma\odot W P(E(r)),
    \label{eq:proxy}
\end{equation}
where $\gamma$ is a learned per-channel gate; the projection bias is not added for this condition. The path reuses the frozen encoder and the trainable projection, and its only new parameter is the gate; its initialization and proxy dropout are given in \cref{sec:proxy_branch}. \Cref{fig:proxy_loss}a shows the path for one frame.

The POV player's hands and weapon need their own camera convention. The player-shape evaluation uses the calibrated first-person cameras of its recorded views; the engine-inference study uses a fixed right-handed default, with a $68^\circ$ field of view and offsets $(2.5,0,-1.5)$, for both demo-state and engine-state generation.

\subsubsection{Fusion into the Transformer}
\label{sec:fusion}
Conditions enter the backbone along two paths (\cref{fig:conditions}): a dense path for conditions tied to image positions, and adapters that read memory tokens inside the network for context that is not.

\paragraph{Dense path.} Dense conditions are encoded on the latent grid of the camera's video, one feature per video token. After the latents are patchified and projected to the 4,096-dimensional width, the gated sum of these features is added to every video token of the window, the clean prefix as well as the noisy latents, once, before the first layer; caption and action tokens receive no dense residual. The scene field, the observation memory, and the local pose residual share one dense-conditioning gate; canonical appearance, the two local player fields of \cref{sec:players}, and the proxy (\cref{eq:proxy}) each have their own, so each source keeps its own semantics and scale.

\paragraph{Adapter memory.} Following \cref{fig:renderer,fig:conditions}, we call the tokens read by the adapters \emph{adapter memory}; \cref{tab:adapter_memory} lists them. The map memory is the 16-token output of the graph resampler (\cref{sec:map_graph}). The POV-player state (over the $T-1$ frames after the first, aligned with actions) and pose records (over all $T$ frames) are encoded, given time features, and compressed by learned-query resamplers into eight tokens each. The time features are the physical elapsed time, the time since the start of generation, and the normalized progress through the window, each with its sines and cosines at 12 frequencies; without them, a learned-query resampler would not see the order of events (\cref{app:negative_conditions}). The player memories keep every player at every frame (\cref{sec:players}). All these tokens are encoded from the conditions of the current window and store no pixels. The observation memory of \cref{sec:appearance} is the only memory of earlier observations, and it enters through the dense path, not through the adapters.

\begin{table}[t]
\caption{\textbf{Adapter memory.} What the adapters of every fourth layer read. $N$ is the number of players in the entity table (ten in our data); player memories are rebuilt for every latent and read only by the video tokens of that latent.}
\label{tab:adapter_memory}
\centering\small
\begin{tabularx}{\linewidth}{@{}l Y r r l@{}}
\toprule
Memory & Built from & Tokens & Width & Read by \\
\midrule
Map & Map graph, 16-query resampler (\cref{sec:map_graph}) & 16 & 512 & Caption, video, POV actions \\
POV-player state & 32 values per frame ($T-1$ frames), time features, 8-query resampler & 8 & 512 & Video, POV actions \\
Pose & 16 values per frame ($T$ frames), time features, 8-query resampler & 8 & 512 & Video, POV actions \\
Player state & Shared actor encoder, phase and alive embeddings & $4N$ per latent & 256 & Video, same latent \\
Player actions & Shared actor encoder, phase embeddings & $4N$ per latent & 256 & Video, same latent \\
\bottomrule
\end{tabularx}
\end{table}

\paragraph{How the adapters read.} Adapters follow layers 4, 8, \ldots, 36 of the 36-layer backbone, after the layer's attention and feed-forward residuals (\cref{fig:renderer}b,c). In each, the caption tokens of the reasoning stream read the map memory, except at the last layer; all generation-stream tokens (video tokens and POV-player action tokens) first read the 32 map, POV-player state, and pose tokens; the updated video tokens then read the player state and action memories of their own latent in two parallel reads, whose outputs are added (action tokens skip the player-memory reads). Let $h$ denote the hidden state of one caption, video, or action token after the layer's feed-forward residual, that is, the residual stream that the next layer receives. A read from memory $m$ computes
\begin{equation}
h \leftarrow h + W_o\,\mathrm{Attn}\!\left(\mathrm{LN}(h)\,W_q,\ \mathrm{LN}(m)\,W_k,\ \mathrm{LN}(m)\,W_v\right),
\label{eq:adapter_read}
\end{equation}
with queries, keys, and values in the memory width (512, or 256 for the players) and eight-head attention restricted to the sample's own memory; $W_o$ projects back to the 4,096-dimensional width, and the updated $h$ continues to the next layer. The memory is only read and never becomes part of the token sequence. The output projections of the map, state, and pose reads start at zero, and the two player reads have per-channel gates that start at zero; a latent without any valid action record attends to a zero token. Every adapter therefore adds nothing at initialization.

\paragraph{The POV player's own actions.} The POV player's 15 native action values are projected into tokens of the generation stream with their own modality and position embeddings. They are clean conditions without an action-prediction loss, and they take part in the joint attention, whereas the actions of the other players enter only through the player memories and the local fields. A camera pose, a button press, and an appearance lookup thus never share one feature.

\subsubsection{Flow-matching and geometry-aware objectives}
\label{sec:loss}
For a clean target latent $z_0$ and Gaussian noise $\epsilon$, we sample a flow time $\sigma$ and construct
\begin{equation}
    z_\sigma=(1-\sigma)z_0+\sigma\epsilon,\qquad
    v^*=\epsilon-z_0.
\end{equation}
The network predicts $v_\theta(z_\sigma,\sigma,c)$ from the clean-prefix tokens and all conditions; clean-prefix elements are excluded from the denoising loss. To emphasize difficult regions, let $q_i$ denote the new-region appearance weight and $c_i^{\mathrm{proxy}}$ the proxy coverage at latent position $i$. The two factors are combined multiplicatively,
\begin{equation}
    \widetilde w_i=(1+2q_i)(1+\lambda_p c_i^{\mathrm{proxy}}),\qquad
    w_i=\frac{\widetilde w_i}{\operatorname{mean}_{j\in\Omega}\widetilde w_j},
    \label{eq:weights}
\end{equation}
where $\Omega$ contains the noisy target latents. The proxy-refined renderer uses $\lambda_p=1$; the map-aware and multiview renderers use the new-region factor alone, which \cref{fig:proxy_loss}b shows for one latent. The normalized weighted flow loss is
\begin{equation}
    \mathcal L_{\mathrm{flow}}=
    \E\left[\frac{1}{|\Omega|}\sum_{i\in\Omega}
    w_i\|v_{\theta,i}-v_i^*\|_2^2\right].
    \label{eq:flow}
\end{equation}
Normalization keeps the aggregate loss scale while changing the relative importance of image regions.

Geometry supervision acts on decoded estimates through a frozen MoGe-2 judge \citep{wang2025moge2}, with gradients propagated to the generated image. Raycast geometry supplies camera-aligned targets, and agreement with the reference image filters unreliable supervision. The objective combines normal agreement, affine-aligned depth, sky occupancy, depth-edge structure, and temporal reprojection:
\begin{align}
    \mathcal L={}&\mathcal L_{\mathrm{flow}}+0.2368\mathcal L_{\mathrm{normal}}
       +0.02848\mathcal L_{\mathrm{depth}}+0.3168\mathcal L_{\mathrm{sky}}\nonumber\\
       &+0.048\mathcal L_{\mathrm{edge}}+1.44\mathcal L_{\mathrm{reproj}}.
    \label{eq:total_loss}
\end{align}
Stage~4 of training adds cross-view surface and player terms to this objective (\cref{sec:training_multiview}).

\paragraph{Geometry-loss implementation.}
The clean-latent estimate is $\hat z_0=z_\sigma-\sigma v_\theta$. A short slice of four latents is decoded through the frozen VAE for samples with $\sigma\leq0.99$; the decoded pixel budget is capped at 414,720 with a central crop when necessary, and every third decoded frame is supervised. The judge is frozen, but its input path is differentiable, so the decoded prediction receives gradients, and all geometry terms are scaled by $(1-\sigma)$. Raycast cells are projected to the exact image locations implied by the camera field of view and any crop. The reference image is judged as well, and cells where its estimated geometry disagrees with the raycast are excluded, which removes uncertain boundaries, asset mismatches, dynamic objects, and surfaces on which monocular geometry fails. The normal loss compares surface orientation, the depth loss uses per-frame affine alignment, the sky loss uses the probability of finite geometry, and the edge loss compares adjacent log-depth steps. Temporal reprojection compares predicted colors at corresponding static surface locations after visibility and reference-photometric filtering.

\subsection{Training data}
\label{sec:datasets}

\subsubsection{Sources}
\begin{figure}[!tbp]
\centering
\includegraphics[width=0.618\linewidth]{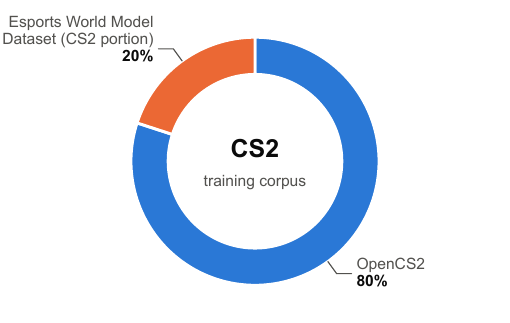}
\caption{\textbf{Training corpus by source.} OpenCS2 contributes approximately 80\% of the training corpus and the CS2 portion of our Esports World Model Dataset approximately 20\%, with about the same ratio on each of the seven maps.}
\label{fig:data_corpus}
\end{figure}

The project uses two datasets: OpenCS2 \citep{opencs2} and the CS2 component of our Esports World Model Dataset \citep{ma2026esports}. Both are processed into one training format that associates each player-view video with map identity, camera information, the state of all players, and native action intervals on a shared timeline; the conditions of \cref{sec:system,sec:players,sec:appearance} are built from these records. The StarCraft~II and Dota~2 components of the Esports World Model Dataset are not used. Our Esports World Model Dataset contributes approximately 20\% of the training corpus and OpenCS2 approximately 80\%, with about the same ratio on each of the seven maps (\cref{tab:datasets,fig:data_corpus}). Training and evaluation data are partitioned by match, and the canonical appearance atlas excludes evaluation matches.

\begin{table}[t]
\caption{\textbf{Data sources.} The share of each source in the training corpus is shown in \cref{fig:data_corpus}.}
\label{tab:datasets}
\centering\small
\begin{tabularx}{\linewidth}{@{}>{\raggedright\arraybackslash}p{0.25\linewidth} Y Y@{}}
\toprule
Source & Data used in the project & Relevant representation \\
\midrule
OpenCS2 & CS2 gameplay recordings and associated timelines & Player views with aligned game-state and action information \\
Esports World Model Dataset & CS2 portion of our multi-game dataset & Up to ten first-person views per round on a shared replay clock, connected to native actions, structured state, and events \\
\bottomrule
\end{tabularx}
\end{table}

\subsubsection{Data of each training stage}
\label{sec:data_stages}
All data mixtures of the report are collected here; \cref{tab:stage_data} summarizes them. Resolutions are $320\times192$ (low), $832\times480$ (480p), and $1280\times720$ (720p). A \emph{short prefix} means that the first two latent frames are given clean instead of only the first frame. Percentages are shares of sampled windows.

\begin{table}[t]
\caption{\textbf{Training data of each stage.} Resolution and conditioning shares are percentages of sampled windows, except Stage~4 resolution shares, which are percentages of updates and seven-view blocks (1,800 blocks / 12,600 views over 300 updates, each block packed from one or more whole windows). Lengths marked * include windows sampled at 16\,Hz; all other windows are sampled at 32\,Hz.}
\label{tab:stage_data}
\centering\footnotesize
\setlength{\tabcolsep}{4pt}
\begin{tabularx}{\linewidth}{@{}l r c c c Y@{}}
\toprule
Stage & Windows & Low / 480p / 720p & Length & First frame / prefix & Sampling and selection \\
\midrule
1 & 603,565 & 100 / 0 / 0 & 8\,s & 80 / 20 & Window-level sampling \\
2 & five phases & \cref{tab:stage2_data} & 2--120\,s* & 80 / 20 & Window-level sampling \\
3 & 192,000 & 40 / 20 / 40 & 2--120\,s* & 70 / 30 & Fixed order; 42\% general coverage, 58\% event strata \\
4 & 1,800 blocks & 20 / 25 / 55 & 8\,s & 100 / 0 & Fixed seed; 40\% kill windows; 2--7 co-visible views per window, packed into 7-view blocks \\
Proxy branch & 99,792 & \multicolumn{2}{c}{right-handed subset of Stage~3} & as Stage~3 & Fixed order \\
\bottomrule
\end{tabularx}
\end{table}

\paragraph{Stages 1 and 2.} Stage~1 samples 603,565 eight-second low-resolution windows at 32\,Hz. Stage~2 changes the mix in five phases (\cref{tab:stage2_data}): long low-resolution windows first, then 480p and 720p windows while low-resolution long windows are replayed. Phase~2 samples part of its windows at 16\,Hz, which doubles the physical time covered per temporal token, and keeps 32\,Hz windows for dense motion. Both stages condition 80\% of the windows on the first frame and 20\% on a short prefix, and sample at window level.

\begin{table}[t]
\caption{\textbf{Stage~2 window mix by phase.} Share of sampled windows at each resolution and their lengths; a dash means that the resolution is not sampled in that phase. 480p and 720p windows are sampled at 32\,Hz; from phase~3 on, the low-resolution windows are the 16\,Hz windows of phase~2. The optimization settings of each phase are given in \cref{tab:visual_curriculum}.}
\label{tab:stage2_data}
\centering\footnotesize
\setlength{\tabcolsep}{4pt}
\begin{tabularx}{\linewidth}{@{}l Y Y Y@{}}
\toprule
Phase & Low resolution & 480p & 720p \\
\midrule
1. Low resolution & 100\%: 8, 16, 32\,s at 32\,Hz & -- & -- \\
2. Long windows & 100\%: 32, 64, 120\,s at 16\,Hz (70\%) and 64, 120\,s at 32\,Hz (30\%) & -- & -- \\
3. 480p bridge & 35\%: 32, 64, 120\,s at 16\,Hz & 65\%: 4, 8, 16\,s & -- \\
4. 720p & 25\%: 32, 64, 120\,s at 16\,Hz & 20\%: 4, 8, 16\,s & 55\%: 2, 4, 8\,s \\
5. Consolidation & 40\%: 32, 64, 120\,s at 16\,Hz & 20\%: 4, 8, 16\,s & 40\%: 2, 4, 8\,s \\
\bottomrule
\end{tabularx}
\end{table}

\begin{figure}[!tbp]
\centering
\includegraphics[width=\linewidth]{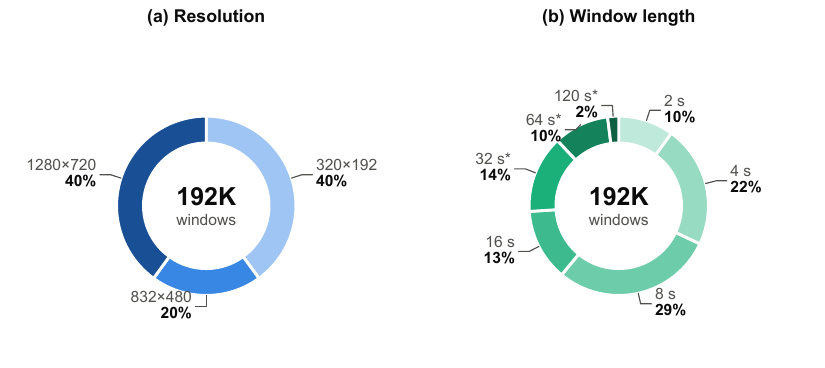}
\caption{\textbf{Stage~3 windows by resolution and by length.} The 192,000 windows of the Stage~3 plan, (a) by resolution and (b) by window length over all resolutions. 720p windows are 2, 4, or 8\,s long, 480p windows 4, 8, or 16\,s, and low-resolution windows 8 or 16\,s at 32\,Hz or 32, 64, or 120\,s at 16\,Hz (marked *). Shares are sampling weights from the training configuration.}
\label{fig:stage3_resolution_length}
\end{figure}

\begin{figure}[!tbp]
\centering
\includegraphics[width=\linewidth]{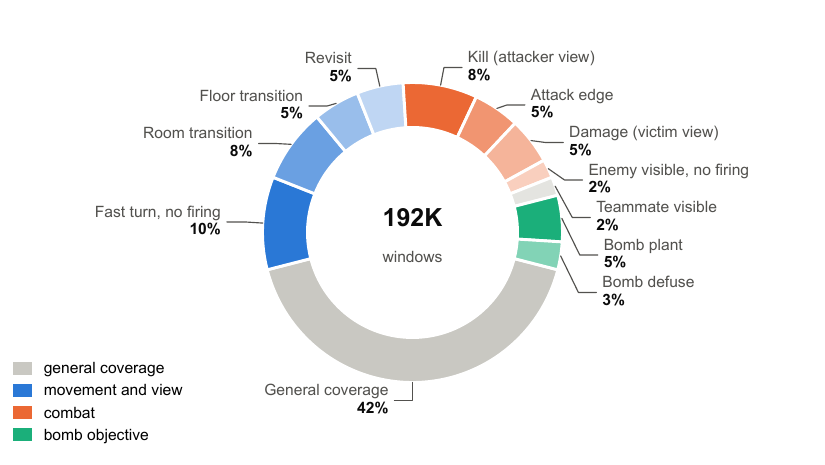}
\caption{\textbf{Stage~3 windows by event stratum.} About 42\% of the windows are sampled for general coverage. The other strata over-sample events that stress the renderer and are grouped by color into movement and view (blue), combat (orange), and bomb objective (green); windows with a visible teammate are shown in light gray. Each window belongs to one stratum.}
\label{fig:stage3_events}
\end{figure}

\paragraph{Stage 3.} The plan contains 192,000 windows from the seven maps, read in a fixed order without shuffling or repetition. Window resolutions are 40\% low resolution, 20\% 480p, and 40\% 720p; lengths are 2, 4, and 8\,s at 720p, 4, 8, and 16\,s at 480p, and 8 and 16\,s at 32\,Hz or 32, 64, and 120\,s at 16\,Hz at low resolution (\cref{fig:stage3_resolution_length}). Seventy percent of the windows are conditioned on the first frame and thirty percent on a short prefix. About 42\% of the windows are sampled for general coverage; the rest over-sample events that stress the renderer: room and floor transitions, revisits, fast camera turns without firing, kills and damage, visible teammates or enemies, and bomb plants and defuses (\cref{fig:stage3_events}).

\begin{figure}[!tbp]
\centering
\includegraphics[width=\linewidth]{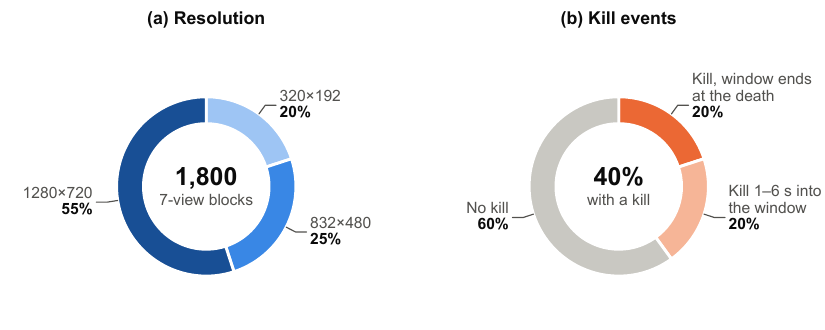}
\caption{\textbf{Stage~4 data.} The 300 updates (1,800 seven-view blocks, six blocks per update, 12,600 views in total): (a)~resolution shares by block and update, and (b)~kill-event shares by window within each resolution. Each seven-view block is packed from one or more whole windows of two to seven co-visible views. When a window ends at the victim's death, the victim's view is included; when the kill happens one to six seconds into the window, the selected views include the killer or a player who saw the victim shortly before the death.}
\label{fig:stage4_data}
\end{figure}

\paragraph{Stage 4.} Over 300 updates, training uses 1,800 seven-view blocks (12,600 views in total, six blocks per update) built from eight-second windows of the seven maps, selected with a fixed seed and conditioned on the first frame. Resolutions are 20\% low resolution, 25\% 480p, and 55\% 720p by update (and by block and view), and all six nodes use the same resolution within an update. Within each resolution, 40\% of the windows contain a kill: in half of them the window ends at the victim's death and includes the victim's view; in the other half the kill happens one to six seconds into the window and the selected views include the killer or a player who saw the victim shortly before the death. The remaining 60\% contain no such event (\cref{fig:stage4_data}). Views are selected in two steps. A coarse filter keeps up to seven views that stay within 1,536 world units of another view for more than half of the window. A co-visibility filter then keeps a view only if it observes common static surfaces with at least one other view of the window: at nine or more of seventeen instants sampled every half second, the two views must both see at least twenty cubic world cells of about 0.8\,m (\cref{fig:multiview_diagram}a). Each usable window keeps two to seven co-visible views (about 4.5 on average), and each node's seven-view block is packed from one or more whole windows of that step's resolution.

\paragraph{Proxy branch.} The proxy-refined renderer trains on the right-handed views with calibrated first-person cameras in the Stage~3 plan: 99,792 windows from 1,533 recorded points of view across all seven maps, read in a fixed order.

\subsection{Multi-stage training}
\label{sec:multistage_training}

\begin{figure}[!tbp]
\centering
\includegraphics[width=\linewidth]{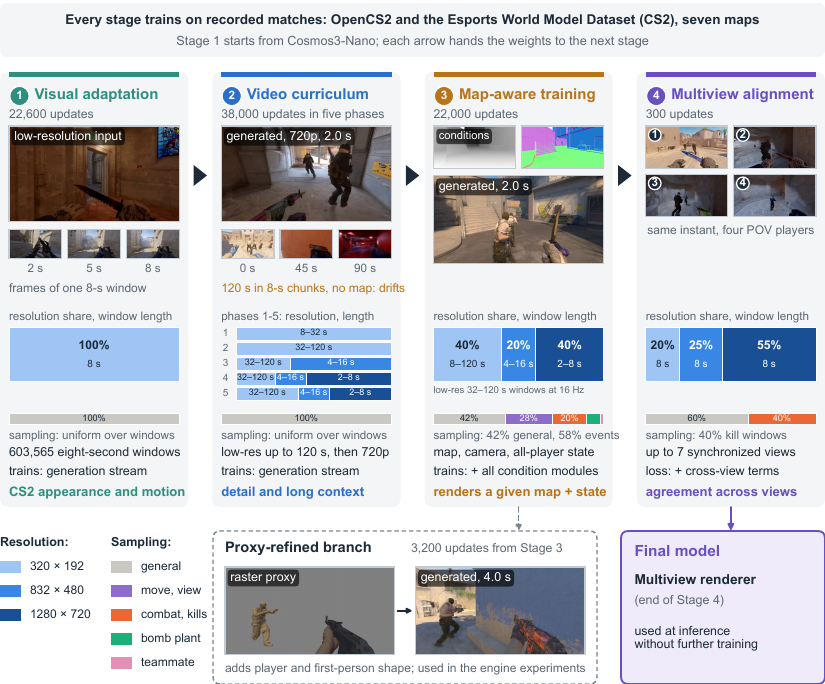}
\caption{\textbf{How the final model is obtained.} Stages~1--2 learn the visual domain, Stage~3 learns to render a supplied map and state trajectory, and Stage~4 yields the final multiview renderer after 300 updates; all train on recorded matches, and each arrow passes the weights on (Stage~3 takes only the backbone). Under each stage, the upper bar gives the resolution mix with window lengths (Stage~2: one row per phase), and the lower bar how windows are sampled (Stage~3 over-samples events, \cref{fig:stage3_events}; Stage~4 keeps 40\% kill windows). Images, each stage on another map: Stage~1 frames of an Inferno window at training resolution; Stage~2 samples, including a 120-s rollout that drifts without map conditions; Stage~3 geometry and output on Overpass; Stage~4 four synchronized views on Anubis (one T, three CT). Dashed: the proxy-refined branch (3,200 updates from Stage~3), shown on Mirage.}
\label{fig:training_lineage}
\end{figure}

\begin{figure}[!tbp]
\centering
\includegraphics[width=\linewidth]{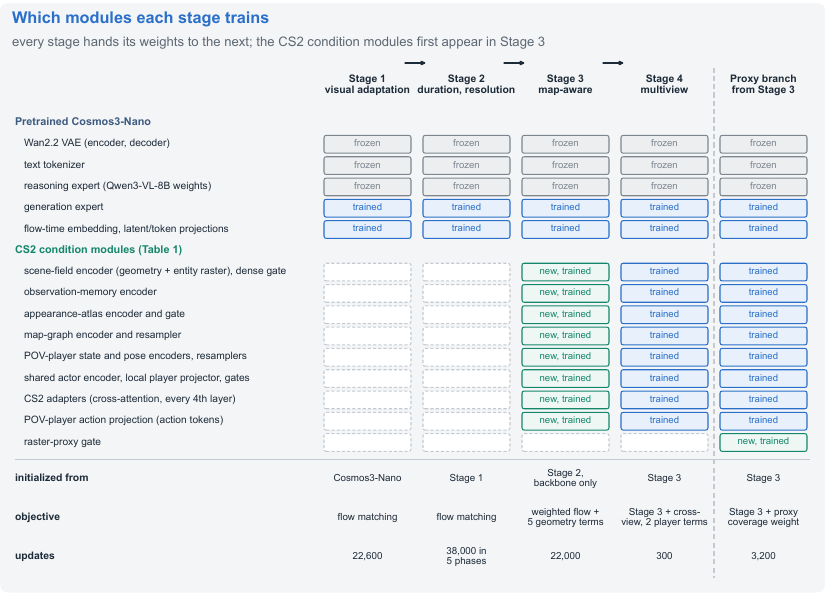}
\caption{\textbf{Which modules each stage trains.} Stages~1--2 adapt only the generation side of Cosmos3-Nano. Stage~3 adds all CS2 condition modules of \cref{tab:conditions}, with zero-initialized outputs or gates, and trains them with the generation expert; Stage~4 and the proxy branch continue from Stage~3. The VAE, the tokenizer, and the reasoning expert stay frozen.}
\label{fig:training_modules}
\end{figure}

The renderer is trained in four stages (\cref{tab:training_overview,fig:training_lineage,fig:training_modules}). Stages~1 and~2 adapt the pretrained video model to the visual domain of CS2 and extend its resolution and temporal context. Stage~3 attaches the full map, pose, player, memory, and appearance interface of \cref{sec:renderer} and trains the model to render a supplied state trajectory on a known map. Stage~4 trains synchronized views of the same world together. We refer to the resulting models as the \emph{CS2-adapted model} (Stage~1), the \emph{visual model} (Stage~2), the \emph{map-aware renderer} (Stage~3), and the \emph{multiview renderer} (Stage~4). The multiview renderer is the final model. A separate branch from the map-aware renderer, the \emph{proxy-refined renderer}, adds explicit player and first-person shape conditioning (\cref{sec:proxy_branch}); it is used in the player-shape and engine-inference experiments. Update counts are given per stage. The VAE, the text tokenizer, and the pretrained reasoning stream stay frozen throughout. All stages train on recorded matches; the data of every stage are collected in \cref{sec:datasets}.

\begin{table}[!htbp]
\caption{\textbf{Training stages.} Each row starts from the output of the row above it, except the proxy branch, which starts from Stage~3. In every stage the VAE, text tokenizer, and reasoning stream are frozen. The data of each stage are given in \cref{tab:stage_data}.}
\label{tab:training_overview}
\centering\footnotesize
\setlength{\tabcolsep}{4pt}
\begin{tabularx}{\linewidth}{@{}>{\raggedright\arraybackslash}p{0.25\linewidth} >{\raggedright\arraybackslash}p{0.14\linewidth} Y >{\raggedright\arraybackslash}p{0.21\linewidth} r@{}}
\toprule
Stage / target & Initialization & Trained modules & Objective & Updates \\
\midrule
1. Visual adaptation \newline \emph{CS2 appearance and motion} & Cosmos3-Nano & Generation stream, flow-time embedding, latent/token projections & Flow matching & 22,600 \\
2. Duration and resolution curriculum \newline \emph{detail, temporal context} & Stage~1 & Same as Stage~1 & Flow matching & 38,000 \\
3. Map-aware training \newline \emph{camera turning, map structure, surface color} & Stage~2, backbone only & Generation stream and all newly initialized condition modules & Region-weighted flow matching + five geometry terms & 22,000 \\
4. Multiview alignment \newline \emph{agreement across POV players} & Stage~3, weights only & Same as Stage~3 & Stage~3 objective + cross-view surface and two player terms & 300 \\
\midrule
Branch: proxy refinement \newline \emph{player and first-person shape} & Stage~3, weights only & Same as Stage~3 + proxy gate & Stage~3 objective with proxy-coverage weighting & 3,200 \\
\bottomrule
\end{tabularx}
\end{table}

\subsubsection{Optimization and implementation details}
\label{sec:training_details}
All stages use fused AdamW with $\beta_1=0.9$, $\beta_2=0.95$, $\epsilon=10^{-6}$, and no weight decay, and clip the global gradient norm at 0.1. Training runs on H100 GPUs, eight per node, with BF16 mixed precision, fully sharded data parallelism, full activation checkpointing, and context parallelism for long sequences; in all stages, the sharded master weights are kept in FP32, non-finite gradients are zeroed before clipping, and updates with a non-finite loss are skipped. Windows are packed into training sequences up to a fixed token budget. Flow times are drawn from the mode-sampling density of \citet{esser2024sd3}, $t=1-u-s\left(\cos^2(\tfrac{\pi}{2}u)-1+u\right)$ with $u\sim\mathcal U(0,1)$ and $s=1.29$, which concentrates training on intermediate noise levels, followed by a resolution-dependent flow-schedule shift of 3 at low resolution, 5 at 480p, and 10 at 720p.

In Stages~1 and~2, every window carries a structured caption generated from a template with the map name, the POV player's side, and the primary weapon. From Stage~3 on, the caption is the fixed sentence ``First-person Counter-Strike 2 gameplay on \emph{map}.'', which names only the map; the POV player's side and weapon and all other players reach the renderer through the conditions of \cref{tab:conditions} (\cref{sec:token_sequence}). The caption is replaced by an empty string for 10\% of windows, which trains the unconditional branch used by classifier-free guidance at inference. The residual gates of newly attached Stage~3 condition branches---the dense-conditioning gate, the appearance gate, the two view-local player gates, and the two per-layer global player-readout gates---are initialized to zero, so each new branch initially leaves the backbone output unchanged and its effect grows during training; the proxy gate in the proxy branch is initialized to one. Stages~1 and~2 maintain an exponential moving average of the weights (configured rate 0.1), but each stage hands the raw weights, not the average, to the next; from Stage~3 on, no average is kept. \Cref{tab:hparams} lists the settings that differ between stages.

\begin{table}[!htbp]
\caption{\textbf{Optimization and batch settings of each stage.} Rates are peak values. Settings shared by all stages are given in the text, and the data of each stage in \cref{tab:stage_data}.}
\label{tab:hparams}
\centering\footnotesize
\setlength{\tabcolsep}{4.5pt}
\begin{tabular}{@{}l ccccc@{}}
\toprule
& Stage 1 & Stage 2 & Stage 3 & Stage 4 & Proxy branch \\
\midrule
\multicolumn{6}{@{}l}{\emph{Learning rate}} \\
\quad Generation stream & $2\times10^{-5}$ & $0.8$--$1.5\times10^{-5}$\,$^{a}$ & $10^{-5}$ & $10^{-5}$ & $3\times10^{-5}$ \\
\quad Condition modules & -- & -- & $10^{-4}$ & $10^{-4}$ & $10^{-4}$ \\
\quad Appearance branch & -- & -- & $10^{-3}$ & $10^{-3}$ & $10^{-3}$ \\
\quad Proxy gate & -- & -- & -- & -- & $10^{-3}$ \\
\addlinespace
\multicolumn{6}{@{}l}{\emph{Schedule}} \\
\quad Warm-up updates & 50 & 100--300\,$^{a}$ & 100 & 20 & 100 \\
\quad After warm-up & cosine decay\,$^{b}$ & cosine decay\,$^{a}$ & constant & constant & constant \\
\quad Updates & 22,600 & 38,000 & 22,000 & 300 & 3,200 \\
\addlinespace
\multicolumn{6}{@{}l}{\emph{Hardware and batch}} \\
\quad H100 GPUs & 48 & 48 & 48 & 48 & 48 \\
\quad Context-parallel degree & 1 & 1 or 4\,$^{a}$ & 8 & 8 & 8 \\
\quad Sequences per update & 48 & 48 or 12\,$^{a}$ & 6 & 6 blocks\,$^{c}$ & 6 \\
\quad Tokens per sequence & 45,056 & 65,536 / 81,920\,$^{a}$ & 147,456 & -- & 147,456 \\
\quad Weight average & kept\,$^{d}$ & kept\,$^{d}$ & none & none & none \\
\bottomrule
\end{tabular}
\par\smallskip
\begin{minipage}{\linewidth}\footnotesize
$^{a}$Per phase; see \cref{tab:visual_curriculum}.
$^{b}$Configured to decay over 60,000 updates; stopped at 22,600, at 69\% of the peak.
$^{c}$One seven-view block per node of eight GPUs, packed from one or more whole windows (2--7 views each); its seven views are processed one after another with gradient accumulation, 42 views per update.
$^{d}$An exponential moving average is maintained, but the raw weights are handed to the next stage.
\end{minipage}
\end{table}

\subsubsection{Stage 1: CS2 visual adaptation}
Cosmos3-Nano has not seen CS2. Before any game-state conditioning, Stage~1 teaches it the visual distribution of the game: map textures, lighting, player models, the POV player's hands and weapon, and the motion of first-person footage. Training uses the 603,565 eight-second low-resolution windows of \cref{sec:data_stages}; every window has a caption, and there are no text-only samples. The optimizer updates the generation stream, the flow-time embedding, and the latent-to-token and token-to-latent projections. The learning rate warms up linearly over 50 updates to $2\times10^{-5}$ and then follows a cosine decay to zero over a 60,000-update cycle. We stop at 22,600 updates, when the learning rate is 69\% of its peak, and hand this checkpoint to Stage~2. Training uses 48 H100 GPUs, each processing one packed sequence of at most 45,056 tokens per update.

\subsubsection{Stage 2: Duration and resolution curriculum}
\label{sec:visual_curriculum}
After Stage~1, generated frames lack fine detail, and the model has seen only eight-second windows. High resolution and long temporal context compete for the same token budget, so Stage~2 learns them in sequence: long low-resolution windows first, then progressively higher resolutions while low-resolution long windows are replayed. The five phases continue one model; each starts from the final checkpoint of the previous phase. Their window mixes are given in \cref{tab:stage2_data} and their optimization settings in \cref{tab:visual_curriculum}. Each phase warms up linearly and then follows a cosine decay to zero over its own length, except phase~1, which was configured for 20,000 updates and handed on at 16,000, when its learning rate was 9.7\% of the peak. Trainable parameters are the same as in Stage~1, and all phases use 48 H100 GPUs. Stage~2 totals 38,000 updates.

\begin{table}[!htbp]
\caption{\textbf{Stage~2 optimization by phase.} Each phase continues from the final checkpoint of the previous one, warms up linearly, and then follows a cosine decay to zero over the stated number of updates. The window mix of each phase is given in \cref{tab:stage2_data}.}
\label{tab:visual_curriculum}
\centering\small
\setlength{\tabcolsep}{5pt}
\newcommand{\twoline}[2]{\begin{tabular}[b]{@{}c@{}}#1\\#2\end{tabular}}
\begin{tabular}{@{}l r c r r r c@{}}
\toprule
Phase & Updates & \twoline{Peak}{learning rate} & Warm-up & \twoline{Decay}{over} & \twoline{Tokens per}{sequence} & \twoline{Context}{parallel} \\
\midrule
1. Low resolution & 16,000 & $1.5\times10^{-5}$ & 200 & 20,000\,$^{a}$ & 65,536 & 1 \\
2. Long windows & 8,000 & $1.5\times10^{-5}$ & 200 & 8,000 & 65,536 & 1 \\
3. 480p bridge & 4,000 & $1.0\times10^{-5}$ & 200 & 4,000 & 65,536 & 1 \\
4. 720p & 8,000 & $1.0\times10^{-5}$ & 300 & 8,000 & 81,920 & 4 \\
5. Consolidation & 2,000 & $8\times10^{-6}$ & 100 & 2,000 & 81,920 & 4 \\
\midrule
Total & 38,000 & & & & & \\
\bottomrule
\end{tabular}
\par\smallskip
\begin{minipage}{\linewidth}\footnotesize
$^{a}$Handed on to phase~2 at 16,000 updates, when the learning rate was 9.7\% of the peak.
\end{minipage}
\end{table}

\subsubsection{Stage 3: Map-aware renderer training}
\label{sec:map_training_stage}
Stage~3 turns the visual model into a renderer of an explicitly specified world. It loads only the backbone weights of the visual model and learns the whole condition interface on calibrated geometry from its first update; \cref{sec:training_problems} describes map-aware-v1, the earlier model that it replaced. All condition modules of \cref{sec:renderer} are newly initialized: the map-view and observation-memory encoders, the map-graph and pose encoders, the POV-player state and action inputs, the attention adapters, the shared world-player encoder, and the appearance encoder with its gate.

\paragraph{Data.} Stage~3 reads the 192,000-window plan of \cref{sec:data_stages} in a fixed order: three resolutions, windows of 2 to 120\,s, and over-sampled events that stress the renderer (\cref{fig:stage3_resolution_length,fig:stage3_events}). Every window carries the calibrated $106.26^\circ$ raycast geometry, appearance-atlas lookups, past observation memory, and the state and native actions of all players.

\paragraph{Objective and optimization.} The loss is the region-weighted flow loss of \cref{eq:weights,eq:flow}, without the proxy factor, so that surfaces first revealed after the clean prefix receive up to three times the weight, plus the normal, depth, sky, depth-edge, and temporal-reprojection terms of \cref{eq:total_loss}. The generation stream and all condition modules train jointly with learning rates $10^{-5}$, $10^{-4}$, and $10^{-3}$ for the generation stream, the condition modules, and the appearance branch, respectively, using 100 warm-up updates followed by a constant rate. Training runs for 22,000 updates on 48 H100 GPUs with context parallelism of eight, at about 10--11\,s per update; the first 10,000 updates took about 37 hours.

\subsubsection{Stage 4: Synchronized multiview alignment}
\label{sec:training_multiview}
After Stage~3, each POV player is rendered independently from the shared world state, so two cameras can disagree about a wall's color or a player's appearance. When two players face the same doorway, its edge falls at different pixels in their recordings. Stage~4 uses the shared map geometry and the recorded camera poses to project a surface point visible to both players into each view and compare its rendered color at the two projections. For a moving player, identity links the visible regions in the two views. We compare color statistics over those regions, which can show different sides of the same player. Training loads the weights of the map-aware renderer and starts with a fresh optimizer. The architecture is unchanged, and inference still renders each camera separately with the same weights; no attention between cameras is introduced.

\paragraph{Data.} Stage~4 trains on eight-second windows conditioned on the first frame, each contributing two to seven views that see common static surfaces; 40\% of the windows contain a kill. The resolution mix, kill events, and view selection are given in \cref{sec:data_stages} (\cref{fig:stage4_data}).

\begin{figure}[p]
\centering
\includegraphics[width=\linewidth,height=0.8\textheight,keepaspectratio]{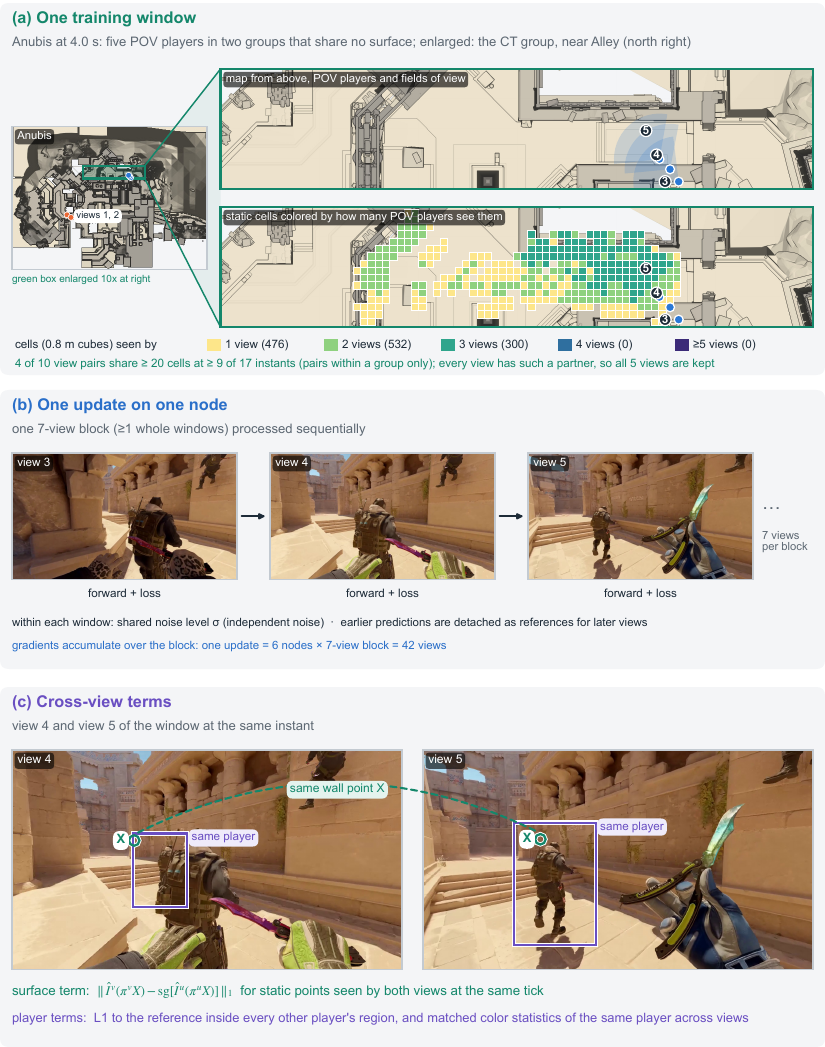}
\caption{\textbf{Stage~4 training on one real window.} A held-out Anubis window at 4.0\,s whose five POV players form two groups that see no common surface: two T players near their spawn and three CT players. (a)~Its location, and the static cells of the CT group colored by how many of its views see them; a view is kept if it shares at least 20 cells with another view at 9 of 17 instants: the four pairs within the groups pass, so every view has a partner and all five are kept. (b)~Inside each seven-view block, views are processed one after another with gradient accumulation into one update; within a window they share a noise level and keep earlier predictions as detached references. (c)~Cross-view terms on views 4 and 5: a static point $X$ is compared at its two projections, and a shared player is color-matched.}
\label{fig:multiview_diagram}
\end{figure}

\paragraph{Procedure.} Each node of eight GPUs processes one seven-view block per update, packed from one or more whole windows of the same resolution (two to seven co-visible views per window). Its seven views are processed one after another with gradient accumulation; within each window, the views share the sampled noise level and the decoded time slice (with independent noise tensors), and earlier predictions are detached and kept as references for later views of that window. With six nodes, an update covers 42 views; 300 updates cover 1,800 seven-view blocks, or 12,600 views. \Cref{fig:multiview_diagram} summarizes the procedure and the cross-view terms.

\paragraph{Objective.} The Stage~3 objective is retained. For a static surface point $X$ visible in views $u$ and $v$ at the same native tick, a cross-view term compares the generated colors at its projections,
\begin{equation}
    \mathcal L_{\mathrm{cross}}=
    \operatorname{mean}_{(u,v,t,X)\in\mathcal V}
    \tfrac13\left\|\widehat I^v_t(\pi^v_t(X))-
    \operatorname{sg}\!\left[\widehat I^u_t(\pi^u_t(X))\right]\right\|_1,
    \label{eq:cross_view_training}
\end{equation}
where $\pi$ projects a world point into a view, $\operatorname{sg}$ stops gradients, and $\mathcal V$ contains correspondences that pass projection, depth-agreement, and static-surface checks. Pairs that already disagree strongly in the reference videos are excluded, so view-dependent lighting and occlusion are not forced to match. The term is computed on the decoded slice used by the geometry losses, weighted by $1-\sigma$, with coefficient 1.44, equal to the temporal-reprojection coefficient. Two player terms are added. Player-region fidelity applies an L1 loss against the reference inside the projected region of every other visible player: an axis-aligned standing box of half-width 16 and height 72 world units, padded by 8 units on the sides and top ($[-24,24]^2\times[0,80]$) and projected to a 2D screen box, with pixels behind walls removed and overlaps assigned to the nearer player. Cross-view player statistics penalize differences in the per-channel color mean and standard deviation of the same player seen by two views at the same instant; pairs whose reference statistics differ by more than 0.15 are skipped, and gradients flow only to the current view. Their coefficients, 0.481424 and 0.024072, come from a calibration in which each term contributes a fixed share of the flow-matching gradient, scaled up eightfold. Color statistics constrain appearance but not body shape, which is the motivation for the separate proxy branch in \cref{sec:proxy_branch}.

\paragraph{Optimization.} Learning rates are $10^{-4}$ for the condition modules, $10^{-5}$ for the generation stream, and $10^{-3}$ for the appearance branch, with 20 warm-up updates followed by a constant rate. Training runs for 300 updates on 48 H100 GPUs.

\begin{figure}[!tbp]
\centering
\includegraphics[width=\linewidth]{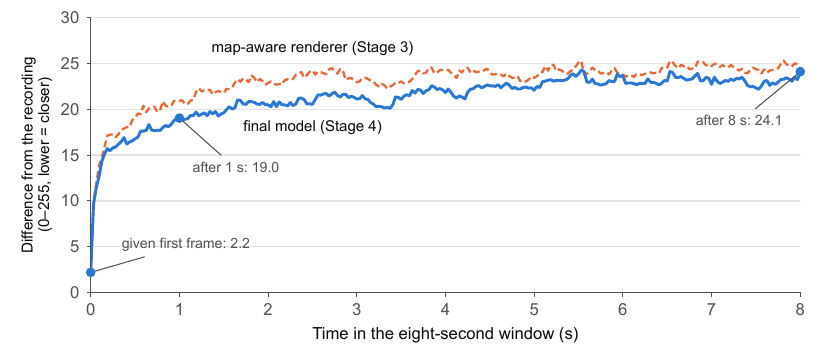}
\caption{\textbf{The generated video departs from the recording mostly in the first second; the final model stays slightly closer throughout.} Per-frame mean color difference to the recording (0--255, lower is closer), median over the 145 views, for the final model and the map-aware renderer on identical inputs. Frame~0 is the given frame, so its difference is only the autoencoder reconstruction.}
\label{fig:final_drift}
\end{figure}

\begin{figure}[!tbp]
\centering
\includegraphics[width=\linewidth]{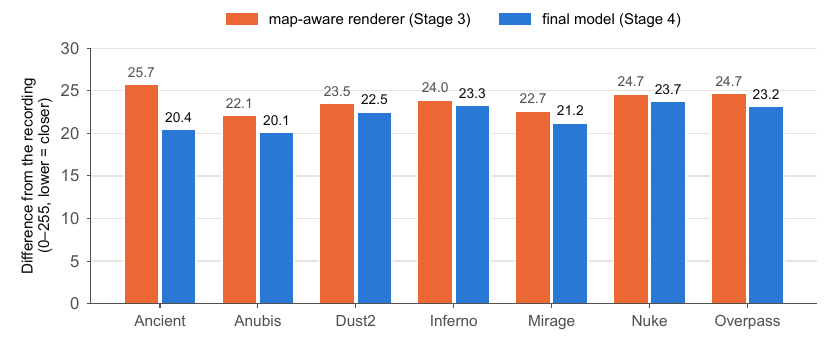}
\caption{\textbf{The final model is closer to the recording than the map-aware renderer on every map.} Median per-view difference from the recording (0--255 scale, lower is closer) over the 20 or 21 scored views of each map, for both models on identical inputs (\cref{tab:final_by_map}).}
\label{fig:final_by_map}
\end{figure}

\begin{figure}[!tbp]
\centering
\includegraphics[width=\linewidth]{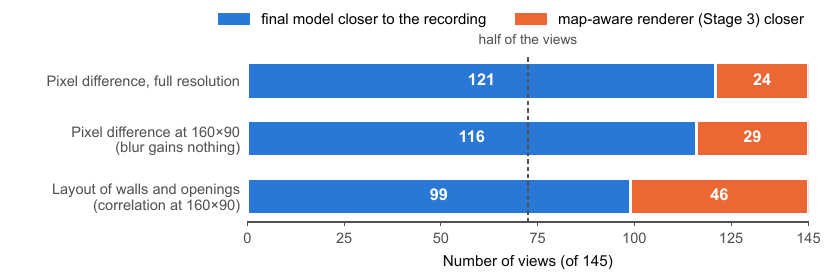}
\caption{\textbf{The final model is closer to the recording than the map-aware renderer in most of the 145 views.} Per view, which model is closer by pixel difference at full resolution, by pixel difference at $160\times90$, where blur gains nothing, and by layout correlation at $160\times90$.}
\label{fig:final_wins}
\end{figure}

\paragraph{Effect.} Stage~4 yields the final model. We compare it with the map-aware renderer on the 145 scored views of the synchronized benchmark, with identical inputs and seeds; \cref{fig:final_drift,fig:final_by_map,fig:final_wins} summarize the comparison, and \cref{tab:multiview_stage,tab:final_by_map} list every measure.

\paragraph{The final model follows the recording more closely.} The median per-view error of the final model is 22.4 on the 0--255 scale (interquartile range 19.3--26.6), against 24.1 for the map-aware renderer, and it is lower in 121 of 145 views (\cref{fig:final_wins}). Because per-pixel error at full resolution favors smooth output, we also compare the videos at $160\times90$, where fine detail no longer matters (\cref{sec:metrics}). There the final model's error is 20.1 against 21.5, lower in 116 views, and its layout correlation with the recording, which is also insensitive to contrast and brightness, is 0.680 against 0.668, higher in 99 views. The gain in layout is largest in the first half of the window, 0.739 against 0.705 at two seconds, and has disappeared by the end, 0.64 against 0.66 at eight seconds. Error grows over the window (\cref{fig:final_drift}): the clean first frame differs from the reference only by the autoencoder reconstruction (median 2.2), the generated frames reach a median of 19.0 after one second, and the median rises to about 24 by eight seconds. The final model's error is lower than the map-aware renderer's on every map and in every window type (\cref{fig:final_by_map,tab:final_by_map}). It varies little between maps, from 20.1 on Anubis to 23.7 on Nuke, and more between window types: it is lowest in the 2-player group windows (13.7) and highest in the 2-player combat windows (26.9).

\paragraph{Edge strength and contrast.} The final model's median edge-strength ratio is 0.74, against 0.85 for the map-aware renderer, and it is lower in 139 of 145 views. Most of this difference is a contrast difference rather than lost detail: the grayscale contrast of the final model is 0.89 of the recording's, against 0.96 for the map-aware renderer (lower in 137 views), with mean brightness within two levels for both, and after downsampling to $320\times180$ the edge-strength ratios are 0.72 and 0.78, a gap that matches the contrast gap. Only at full resolution is there an additional reduction of about 4\% at the finest scale. Side by side, frames of the two models look nearly the same (\cref{fig:multiview_training_examples,fig:multiview_crops}). The edge-strength ratio exceeds one in ten views; in these the recording itself is fogged by smoke or seen through a sniper scope, and the generated view is not (\cref{sec:results_failures}).

\paragraph{First views and other measures.} The benchmark's review tool scored only the first view of each window. On these 42 views the error is 21.5 against 22.1 (lower in 36), the coarse error lower in 34, and the layout correlation higher in 28, although its median is slightly lower (0.707 against 0.713). Player-mask overlap on these views is essentially unchanged, and the cross-view surface discrepancy, which Stage~4 is meant to reduce, has not been measured for the final model (\cref{tab:multiview_stage}). \Cref{fig:multiview_training_examples} shows both POV players of two windows from both models.

\subsubsection{Branch: proxy-conditioned player refinement}
\label{sec:proxy_branch}
Neither Stage~3 nor Stage~4 fixes the shape of other players or of the POV player's hands and weapon: raw player-mask overlap stays at about 0.39 for both (\cref{tab:multiview_stage}). This branch starts again from the map-aware renderer and adds the raster proxy of \cref{sec:proxy}, which draws posed player models and the POV player's hands and weapon, injected through the frozen VAE, the existing latent-to-token projection, and a new per-channel gate (\cref{eq:proxy}). Proxy coverage also enters the flow-loss weighting of \cref{eq:weights} with $\lambda_p=1$.

The run starts from the map-aware renderer with gate initialization one and region coefficient one, chosen in short pilots (\cref{app:negative_shape}), and the proxy dropped for 15\% of windows so that the model keeps a usable proxy-free path. It trains only on right-handed views with calibrated first-person cameras, 99,792 windows of the Stage~3 plan (\cref{sec:data_stages}). Learning rates are $3\times10^{-5}$ for the generation stream, $10^{-4}$ for the condition modules, and $10^{-3}$ for the appearance branch and the proxy gate, with 100 warm-up updates followed by a constant rate, on 48 H100 GPUs with context parallelism of eight. It runs for 3,200 updates. The cross-view terms of Stage~4 are not used. The proxy-refined renderer is the renderer of the Rust-engine experiments in \cref{sec:results_engine}; its comparison with the map-aware renderer follows. All proxy models start from the map-aware renderer, and the two proxy-refined rows of \cref{tab:lineage} share the same weights but use different first-person camera conventions.

\begin{table}[!htbp]
\caption{\textbf{Models and evaluation conditions of the proxy branch.} ``Updates'' counts training after the map-aware renderer.}
\label{tab:lineage}
\centering\small
\begin{tabularx}{\linewidth}{@{}l r Y Y@{}}
\toprule
Model / condition & Updates & Training population & Proxy / camera at evaluation \\
\midrule
Map-aware renderer & 0 & Stage~3 training data & No proxy path \\
Proxy-refined, calibrated camera & 3,200 & Right-handed calibrated views & Calibrated proxy \\
Proxy-refined, fixed camera & 3,200 & Same weights & Default right-handed proxy; demo or Rust state \\
\bottomrule
\end{tabularx}
\end{table}

\begin{figure}[!tbp]
\centering
\includegraphics[width=\linewidth]{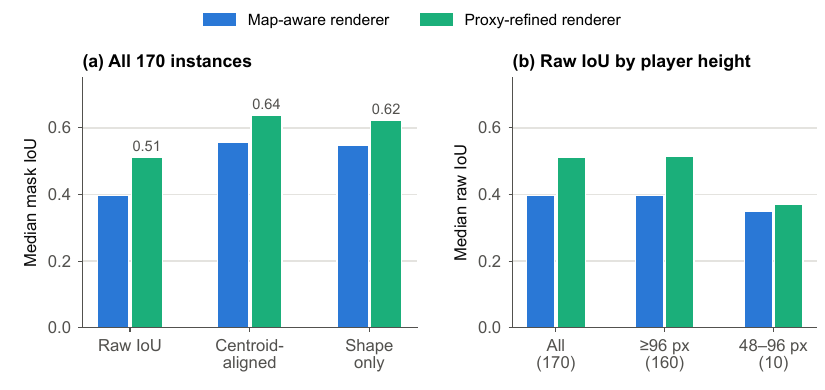}
\caption{\textbf{Player-mask overlap.} Median IoU for the map-aware and the proxy-refined renderer, (a) for all 170 reliable instances and (b) for raw IoU by projected player height.}
\label{fig:player_shape_bars}
\end{figure}

\begin{figure}[!tbp]
\centering
\includegraphics[width=\linewidth]{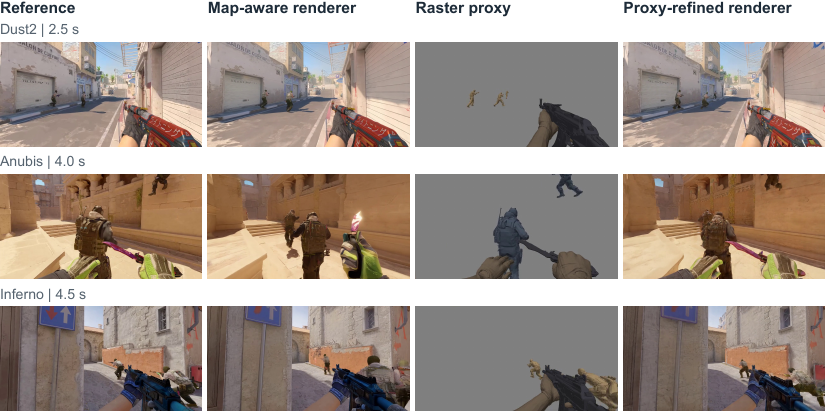}
\caption{\textbf{Proxy-conditioned rendering examples.} Columns show reference video, the map-aware renderer, the calibrated raster proxy, and the proxy-refined renderer, at 2.5 seconds in Dust2, four seconds in Anubis, and 4.5 seconds in Inferno.}
\label{fig:proxy}
\end{figure}

\paragraph{Effect on player shape.} \Cref{tab:players} shows that median raw player-mask IoU rises from 0.397 for the map-aware renderer to 0.511 for the proxy-refined renderer. Translation-aligned IoU rises from 0.557 to 0.638 and shape-normalized IoU from 0.549 to 0.622, and player-region MAE falls from 33.226 to 29.458. Raw overlap improves in 129 of 170 paired instances, with a median paired gain of 0.116. Gains are concentrated on larger players: for the 160 instances at least 96 pixels tall, raw IoU rises from 0.398 to 0.513, and for the ten instances between 48 and 96 pixels it rises from 0.348 to 0.371, with six of them improving. \Cref{fig:player_shape_bars} shows the three overlap measures and \cref{fig:proxy} shows examples.

\begin{table}[!htbp]
\caption{\textbf{Player-shape diagnostics on 170 reliable instances.} Instance medians. IoU measures automated mask overlap; region MAE uses the padded player crop on the 0--255 scale. The proxy-refined renderer uses calibrated cameras.}
\label{tab:players}
\centering\small
\begin{tabular}{@{}lrrrrr@{}}
\toprule
Model & Raw IoU $\uparrow$ & Shift IoU $\uparrow$ & Shape IoU $\uparrow$ & MAE $\downarrow$ & Improved \\
\midrule
Map-aware renderer & 0.397 & 0.557 & 0.549 & 33.226 & -- \\
Proxy-refined renderer & \textbf{0.511} & \textbf{0.638} & \textbf{0.622} & \textbf{29.458} & 129/170 \\
\bottomrule
\end{tabular}
\end{table}

\begin{figure}[!tbp]
\centering
\includegraphics[width=\linewidth]{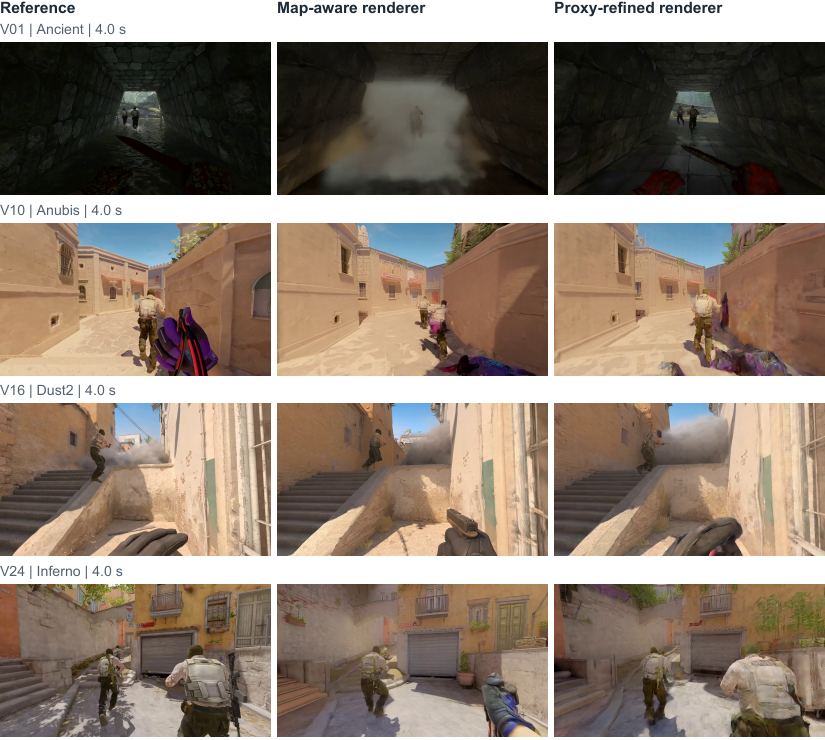}
\caption{\textbf{Map-aware versus proxy-refined renderer, part I.} Ancient, Anubis, Dust2, and Inferno at four seconds, with calibrated cameras and recorded states. Columns show the reference, the map-aware renderer, and the proxy-refined renderer. The views are the map representatives of \cref{fig:gallery1}; their display identifiers are defined in \cref{sec:all_views}.}
\label{fig:calibrated_maps1}
\end{figure}

\begin{figure}[!tbp]
\centering
\includegraphics[width=\linewidth]{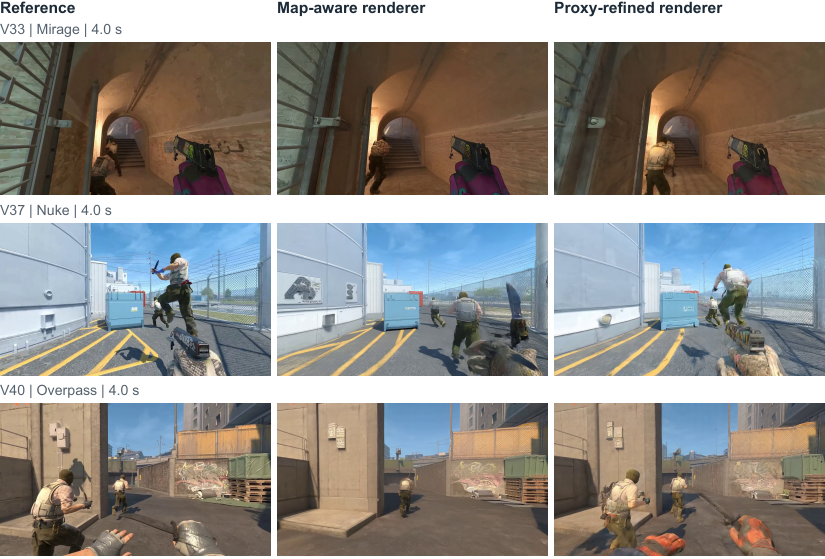}
\caption{\textbf{Map-aware versus proxy-refined renderer, part II.} Mirage, Nuke, and Overpass under the same conventions as \cref{fig:calibrated_maps1}.}
\label{fig:calibrated_maps2}
\end{figure}

\paragraph{Effect on the hands and weapon.} \Cref{tab:hands} shows that the proxy-refined renderer reproduces the recorded hands and weapon more closely: it lowers the foreground MAE from 45.380 to 35.785 and raises the agreement with the proxy edges from 0.320 to 0.449. \Cref{fig:calibrated_maps1,fig:calibrated_maps2} compare the map-aware and proxy-refined renderers on one view per map under recorded states.

\begin{table}[!htbp]
\caption{\textbf{Hands-and-weapon diagnostics, calibrated cameras.} Medians across 40 views. Edge agreement is measured against the raster proxy (the reference video scores 0.473); MAE is measured against reference RGB in the proxy-defined foreground region.}
\label{tab:hands}
\centering\small
\begin{tabular}{@{}lrr@{}}
\toprule
Model & Proxy-edge agreement $\uparrow$ & Foreground MAE $\downarrow$ \\
\midrule
Map-aware renderer & 0.320 & 45.380 \\
Proxy-refined renderer & \textbf{0.449} & \textbf{35.785} \\
\bottomrule
\end{tabular}
\end{table}

\subsection{Rust engine at inference}
\label{sec:engine}
The four training stages read every state, action, and camera pose from recorded matches. At inference the trained renderer is connected to a game engine that takes the place of the recording (\cref{fig:system}). The engine is the authoritative world: it advances all ten players under the game rules, every POV player's conditions are compiled from the same engine state, and that state persists across consecutive windows and outside the field of view of every camera. The generated views therefore stay consistent with each other and with the game rules, because the image of each camera is an observation of one executable state. The engine writes its states in the format of the recorded data, so every renderer of \cref{fig:training_lineage}, including the final model, takes engine states without change; replacing the state source is the only step.

\begin{figure}[!tbp]
\centering
\includegraphics[width=\linewidth]{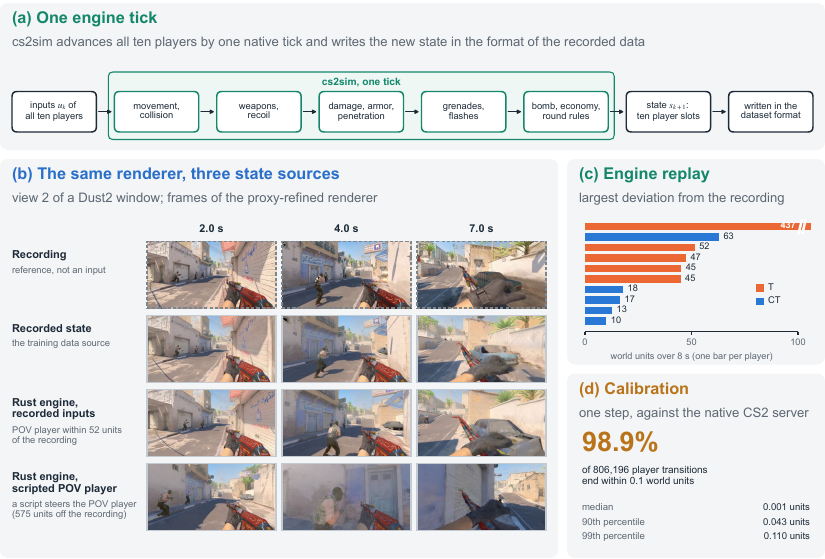}
\caption{\textbf{The Rust engine at inference.} (a)~One \code{cs2sim} tick advances all ten players and writes the new state in the format of the recorded data, so the condition compiler and the renderer run unchanged. (b)~View~2 of a 2-player Dust2 window (T side, AK-47) rendered by the proxy-refined renderer from the recorded state, from the engine replaying the recorded inputs, and from the engine with a scripted POV player. (c)~Largest position deviation per player between engine replay and recording. (d)~One-step calibration against the native CS2 server (\cref{tab:native}).}
\label{fig:engine_pipeline}
\end{figure}

\paragraph{Engine.} The Rust engine, \code{cs2sim}, implements the state transition in \cref{eq:transition}. The engine maintains ten player slots and implements movement and collision, weapon firing and reloading, combat and damage, armor and penetration, recoil, grenades and flashes, bomb planting and defusing, economy, and round progression. It accepts recorded inputs or an external POV-player script. \Cref{fig:engine_pipeline} shows one engine tick, the renderer driven by the engine in both protocols, the replay deviation in one window, and the calibration.

\paragraph{Calibration protocol.} Movement parameters are calibrated against the native CS2 server on one Dust2 recording with 20 rounds and ten players: every one-step player transition is replayed in both, with the within-tick jump timing either measured from the server or fixed. Open-loop rollouts from the same starting states compare the engine trajectory with the native server and with the original demo after two and ten seconds. \Cref{tab:native} lists the result, and \cref{sec:results_engine} discusses it.

\begin{table}[!htb]
\caption{\textbf{One-step movement calibration on Dust2.} Position errors of the Rust engine against the native CS2 server in world units, with measured or fixed within-tick jump timing.}
\label{tab:native}
\centering\small
\begin{tabular}{@{}lrrrrr@{}}
\toprule
Subset / timing & Transitions & Median & 90th pct. & 99th pct. & Within 0.1 \\
\midrule
All, measured jump timing & 806,196 & 0.001 & 0.043 & 0.110 & 98.9\% \\
Takeoff, fixed jump timing & 1,215 & 1.230 & 2.260 & 10.300 & 3.8\% \\
Takeoff, measured jump timing & 1,215 & 0.060 & 1.320 & 9.000 & 67.2\% \\
Landing & 1,318 & 0.030 & 0.080 & 1.780 & 92.2\% \\
\bottomrule
\end{tabular}
\end{table}

\paragraph{Driving the renderer.}
\label{sec:integration_protocols}
Engine replay starts at the native tick of the last clean-prefix frame. For the suffix, every state consumer is replaced together, namely the world-player tape, POV-player state, action intervals, raycast camera, and hands-and-weapon state, and the result is written in the dataset format; in this report the engine runs ahead of the renderer for each window. The inference experiments use two protocols with the proxy-refined renderer (\cref{sec:proxy_branch}). In \emph{recorded-input replay}, the engine starts from the recorded prefix of 40 views across seven maps and is driven by the demo inputs with combat and round rules enabled. In the \emph{scripted POV player} protocol, a script changes the POV player's movement and turning on eight Dust2 views while the other players keep their recorded inputs; combat and deaths follow the recording, and round rules are disabled. \Cref{tab:engine} lists the image errors of recorded-input replay, and \cref{sec:results_engine} discusses the results.

\begin{table}[t]
\caption{\textbf{Recorded-state versus Rust-state rendering.} Proxy-refined renderer with the fixed default camera and replay inputs. MAE values are medians of per-view means on the 0--255 scale. Groups use the maximum position deviation of the POV player over the window. All 40 engine runs have round rules enabled.}
\label{tab:engine}
\centering\small
\begin{tabular}{@{}lrrrrr@{}}
\toprule
& & \multicolumn{2}{c}{Full-window MAE $\downarrow$} & \multicolumn{2}{c}{First 2\,s MAE $\downarrow$} \\
\cmidrule(lr){3-4}\cmidrule(l){5-6}
Subset & Views & Demo state & Rust state & Demo state & Rust state \\
\midrule
All & 40 & 22.230 & 24.415 & 19.720 & 20.520 \\
Deviation $<100$ & 34 & 21.765 & 23.935 & 18.765 & 19.485 \\
Deviation $\geq100$ & 6 & 23.575 & 36.810 & 23.310 & 26.760 \\
\bottomrule
\end{tabular}
\end{table}

\subsection{Evaluation protocol}
\label{sec:setup}

\subsubsection{Benchmarks}
\label{sec:benchmarks}
\begin{figure}[!tbp]
\centering
\includegraphics[width=\linewidth]{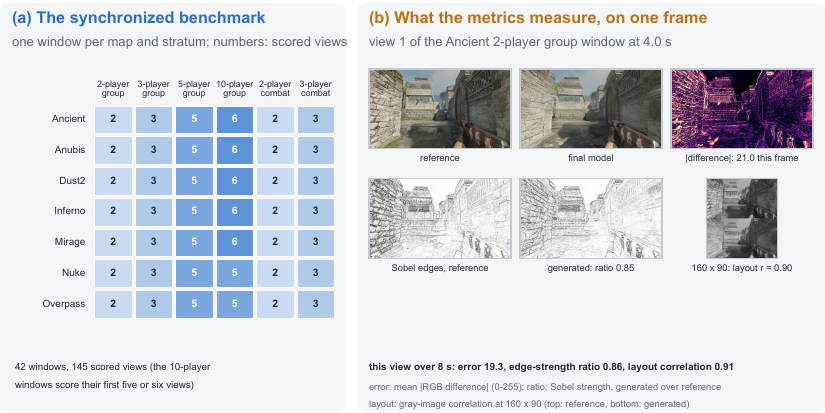}
\caption{\textbf{Benchmark and metrics.} (a)~The 42 windows, one per map and stratum, with the number of scored views, 145 in total (10-player windows: first five or six views). (b)~The three main metrics on view~1 of the Ancient 2-player window at 4.0\,s (T side, AK-47): per-view error, edge-strength ratio, and layout correlation at $160\times90$; over all 257 frames this view scores 19.3, 0.86, and 0.91.}
\label{fig:benchmark_metrics}
\end{figure}

\paragraph{Synchronized benchmark.} The final model is evaluated on 42 eight-second 720p windows from held-out validation matches, six per map (\cref{fig:benchmark_metrics}a). Each window is chosen for interaction between its POV players. Four strata contain a group of 2, 3, 5, or 10 players in which members see each other or the same player during the window; two combat strata contain 2 or 3 players who see a living enemy and stay alive through the window. Each stratum contributes one window per map, and a round is used by at most one window. The final model was run on 146 views: all views of the combat windows and of the 2-, 3-, and 5-player windows, and the first five or six views of the 10-player windows. The map-aware renderer was run with the same inputs and seeds. One output of the final model, the sixth view of the Nuke 10-player window, is stored incompletely and cannot be decoded, and the map-aware renderer's output for that view is not stored; all scores therefore use the same 145 views for both models.

\paragraph{Engine evaluation.} The player-shape and engine evaluations use 40 views selected from the synchronized benchmark. The map counts are Ancient 1, Anubis 10, Dust2 8, Inferno 13, Mirage 3, Nuke 4, and Overpass 1. After filtering for reliable reference masks, 170 player instances remain: 160 with a projected box height of at least 96 pixels and ten between 48 and 96 pixels.

\subsubsection{Generation settings}
Evaluation videos are $1280\times720$ with a 32\,Hz video clock and 257 frames, eight seconds including the initial frame. Sampling uses 20 steps, guidance scale 1.5, and flow schedule shift 5, with canonical appearance enabled. Seeds are matched across compared models: the view in slot $i$ of a window uses seed $20260731+i$. The clean observed prefix anchors the window, and the sampler attends bidirectionally over the whole window while synthesizing the noisy suffix under the supplied map, trajectory, appearance, memory, and proxy conditions. Each view of a window is generated by a separate call with the same weights.

\subsubsection{Metrics and aggregation}
\label{sec:metrics}
\paragraph{Per-view error and edge strength.} For every stored view, the generated and reference videos are decoded to 8-bit RGB. Per-view error is the mean absolute RGB difference to the reference over all 257 frames and pixels, on the 0--255 scale. Edge strength is the mean magnitude of the $3\times3$ Sobel gradient of the grayscale frame; the edge-strength ratio of a view is the mean edge strength of the generated frames divided by that of the reference frames, so 1 means as sharp as the reference and lower values mean weaker edges, from smoother texture or lower contrast. We report medians over views. The benchmark's review tool, which scored only the first view of each window, used its own implementation of the two quantities; on those 42 views its medians are 22.24 and 21.69 (error) and 0.918 and 0.808 (edge-strength ratio) for the map-aware renderer and the final model, with lower error for the final model in 35 and lower edge strength in 42 of the 42 views. With the definition above, the same views give 22.06 and 21.49, 0.910 and 0.816, 36, and 41. All values in this report use the definition above.

\paragraph{Coarse-scale agreement, contrast, and multi-scale edge strength.} Per-pixel error at full resolution favors smooth output, so agreement with the recording is also measured where fine detail does not matter. Every fourth frame after the clean first frame is area-downsampled to $160\times90$, together with the reference frame at the same time. The coarse error is the mean absolute RGB difference at that size, and the layout correlation is the normalized cross-correlation of the grayscale images, as in the Stage~3 evaluation (\cref{sec:map_training_stage}); both are averaged over the window and, for the layout correlation, also over seconds 4--8. On the same frames, edge strength is also computed after downsampling to $640\times360$ and $320\times180$, and contrast is the standard deviation of the grayscale image at $320\times180$, reported as the ratio to the reference. The per-view values are in \path{anc/final_view_alignment.json}.

\paragraph{What the image metrics do not show.}
\label{sec:metric_limits}
Per-view error, coarse error, edge strength, and contrast are averages over the whole frame. A global change of color, brightness, or contrast touches nearly every pixel, so it moves these measures strongly even when the map structure, the camera motion, and the players are rendered correctly. The POV player's hands and weapon and the other players cover a small part of the frame, so a deformed or missing weapon or player hardly changes them. The Anubis view of \cref{fig:final_timeline1}, whose per-view error of 20.1 is the median of the map with the lowest error, shows no hands or weapon at 2\,s and a deformed knife at 4\,s. The player-silhouette and hands-and-weapon measures below are restricted to these regions, but they compare masks and edges, not whether a shape is plausible. The image metrics are therefore coarse indicators of agreement with the recording, not of rendering quality: deformations of the hands, weapon, and players are judged by inspecting the videos (\cref{sec:metric_discussion}).

\paragraph{Cross-view discrepancy.} At static world cells observed by two views of a window at the same tick, the color difference between the generated views is compared with the difference between the reference views,
\begin{equation}
    e_{\mathrm{cross}}=
    \frac{d_{\mathrm{generated}}-d_{\mathrm{reference}}}
         {\max(d_{\mathrm{reference}},5)},
\end{equation}
on the 0--255 scale, aggregated within a window before taking the median, so view-dependent differences already present in the real videos are not counted.

\paragraph{Player silhouette and region appearance.}
SAM~2 masks are generated with projected player boxes as prompts. Reference masks require confidence of at least 0.7 and foreground occupancy between 5\% and 75\% of the padded box. Raw intersection-over-union (IoU) measures mask overlap in the original crop; translation-aligned IoU shifts the predicted mask to the reference center; and shape-normalized IoU resizes each mask's tight bounding box to $64\times64$ before comparison. The three measure combined placement and shape error, residual error after translation correction, and shape disagreement independent of position and scale. Player-region mean absolute error (MAE) is computed over the padded box on the 0--255 RGB scale. We report medians across retained instances; paired gains are medians of per-instance differences.

\paragraph{Hands-and-weapon agreement.}
The proxy's bottom-connected components define a foreground mask for the POV player's hands and weapon. Boundary agreement is the fraction of proxy boundary pixels with a generated image edge within three pixels. Frames are sampled every fourth video frame, averaged within a view, and summarized by the median across views. Pixel MAE to the reference video is measured inside the foreground mask dilated with a $15\times15$ kernel. For reference, the recorded video itself reaches a boundary agreement of 0.473 with the calibrated proxy.

\paragraph{Engine-state replacement.}
Full-frame MAE is averaged over the frames of each view, including the clean prefix, and summarized by the median across views; a second variant averages the first 64 frames, about two seconds. We also report the maximum position deviation of the POV player from the recorded trajectory over the window,
\begin{equation}
    d_j=\max_{k\in\mathcal K_j}\|p_{k,j}^{\mathrm{engine}}-p_{k,j}^{\mathrm{demo}}\|_2,
\end{equation}
and group views by whether this deviation is below 100 world units.

\subsubsection{Selection of displayed examples}
\label{sec:selection}
The seven map frames of \cref{fig:teaser} and the showcases of \cref{fig:generated_showcase1,fig:generated_showcase2} are visually selected: all 145 decodable final-model views were inspected at four seconds, and two views per map from different windows were chosen for clear structure, lighting, and surface detail; \cref{fig:teaser} uses the first of each pair. They are not a random or median-quality sample, and neither are the two views of \cref{fig:results_timeline}, which are also visually selected. The temporal comparisons of \cref{fig:final_timeline1,fig:final_timeline2} are rule-based: for each map, the view whose per-view error is the lower median among that map's views, at fixed frames. \Cref{fig:final_multiview} shows every POV player of the 5-player window of each map, without further selection. The ten player views of \cref{fig:teaser} come from the map-aware renderer, because the final model's stored outputs contain at most six views per window. \Cref{fig:multiview_training_examples} shows both POV players of the 2-player combat windows on the first two maps in alphabetical order. \Cref{fig:proxy} uses visually selected frames with visible players. The engine galleries and the map-aware versus proxy-refined comparisons use, for each map, the view with the lower-median Rust-state error at frame 128. The extended results in \cref{sec:visual_catalogue} show every engine-evaluation view and every scripted case. Panels are extracted from the stored videos without color or content editing. Where a $1280\times720$ copy is stored (all final-model figures, \cref{fig:teaser,fig:multiview_training_examples,fig:calibrated_maps1,fig:calibrated_maps2}, and all columns of \cref{fig:proxy} except the raster proxy), full frames are used; the panels of the engine and scripted POV-player evaluations come from $640\times360$ evaluation montages and are shown at that resolution with a 30-pixel label strip removed from the top. The ancillary files of the arXiv submission record the source video, hash, and frame index of the evaluation and showcase panels (\path{anc/figure_manifest.json}), the source of every reported metric (\path{anc/evidence_summary.json}), the per-view scores of the final model (\path{anc/final_view_scores.json}), and the coarse-scale alignment and sharpness records (\path{anc/final_view_alignment.json}).

\subsubsection{Result tables}
\label{sec:result_tables}
\Cref{tab:multiview_stage,tab:final_by_map} list every measure of the final model and the map-aware renderer on the synchronized benchmark that \cref{sec:results_quantitative} summarizes.

\begin{table}[!htbp]
\caption{\textbf{Final model on the synchronized benchmark.} Medians over the same 145 views (\cref{sec:metrics}); ``Paired change'' counts views by the direction of change from the map-aware renderer to the final model. Reduced-resolution measures use every fourth frame. Player-mask overlap uses SAM~2 masks on 362 player instances in the first view of each window; the cross-view discrepancy uses the 25 (full window) and 23 (seconds 4--8) windows with at least 500 matched static-cell observations.}
\label{tab:multiview_stage}
\centering\footnotesize
\setlength{\tabcolsep}{4pt}
\begin{tabularx}{\linewidth}{@{}Y r r r@{}}
\toprule
Metric & Map-aware (Stage~3) & Final (Stage~4) & Paired change \\
\midrule
\multicolumn{4}{@{}l}{\emph{Agreement with the recording}} \\
Per-view error (0--255) $\downarrow$ & 24.15 & 22.38 & lower in 121/145 \\
Per-view error, first views $\downarrow$ & 22.06 & 21.49 & lower in 36/42 \\
Error at $160\times90$ $\downarrow$ & 21.50 & 20.10 & lower in 116/145 \\
Layout correlation at $160\times90$ $\uparrow$ & 0.668 & 0.680 & higher in 99/145 \\
Layout correlation, seconds 4--8 $\uparrow$ & 0.636 & 0.637 & higher in 87/145 \\
\midrule
\multicolumn{4}{@{}l}{\emph{Edge strength and contrast, relative to the recording (1 is equal)}} \\
Edge-strength ratio, $1280\times720$ & 0.846 & 0.742 & lower in 139/145 \\
Edge-strength ratio, $320\times180$ & 0.778 & 0.720 & lower in 136/145 \\
Contrast ratio, $320\times180$ & 0.964 & 0.895 & lower in 137/145 \\
\midrule
\multicolumn{4}{@{}l}{\emph{Players and agreement between views}} \\
Player-mask overlap, raw/centroid/shape $\uparrow$ & .394/.546/.545 & .392/.542/.556 & -- \\
Cross-view discrepancy, full/4--8\,s $\downarrow$ & .166/.235 & ---\,$^{a}$ & -- \\
\bottomrule
\end{tabularx}
\par\vspace{2pt}
\begin{minipage}{\linewidth}\footnotesize
$^{a}$Measured for the Stage~3 baseline only in this initial preprint; Stage~4 evaluation is deferred to a future revision.
\end{minipage}
\end{table}

\begin{table}[!htbp]
\caption{\textbf{Agreement with the recording by map and window type.} Medians over the views of each group. Error is the per-view error on the 0--255 scale; layout is the layout correlation at $160\times90$. The last two columns count views in which the final model's error is lower, or its layout correlation higher, than the map-aware renderer's.}
\label{tab:final_by_map}
\centering\footnotesize
\setlength{\tabcolsep}{4pt}
\begin{tabular}{@{}lrrrrrrr@{}}
\toprule
& & \multicolumn{2}{c}{Error $\downarrow$} & \multicolumn{2}{c}{Layout $\uparrow$} & \multicolumn{2}{c}{Final model better} \\
\cmidrule(lr){3-4}\cmidrule(lr){5-6}\cmidrule(l){7-8}
Group & Views & Final & Map-aware & Final & Map-aware & Error & Layout \\
\midrule
Ancient & 21 & 20.45 & 25.73 & 0.693 & 0.650 & 20/21 & 17/21 \\
Anubis & 21 & 20.13 & 22.10 & 0.679 & 0.664 & 19/21 & 16/21 \\
Dust2 & 21 & 22.54 & 23.54 & 0.751 & 0.711 & 18/21 & 13/21 \\
Inferno & 21 & 23.28 & 23.96 & 0.685 & 0.666 & 16/21 & 13/21 \\
Mirage & 21 & 21.24 & 22.66 & 0.678 & 0.676 & 15/21 & 12/21 \\
Nuke & 20 & 23.74 & 24.65 & 0.661 & 0.646 & 17/20 & 13/20 \\
Overpass & 20 & 23.17 & 24.70 & 0.689 & 0.689 & 16/20 & 15/20 \\
\midrule
2-player combat & 14 & 26.91 & 28.81 & 0.540 & 0.552 & 13/14 & 9/14 \\
3-player combat & 21 & 23.42 & 26.51 & 0.703 & 0.729 & 15/21 & 12/21 \\
2-player group & 14 & 13.72 & 16.25 & 0.917 & 0.864 & 13/14 & 11/14 \\
3-player group & 21 & 21.00 & 24.74 & 0.738 & 0.731 & 15/21 & 14/21 \\
5-player group & 35 & 22.56 & 24.09 & 0.665 & 0.650 & 32/35 & 26/35 \\
10-player group & 40 & 22.69 & 23.75 & 0.645 & 0.648 & 33/40 & 27/40 \\
\midrule
All views & 145 & 22.38 & 24.15 & 0.680 & 0.668 & 121/145 & 99/145 \\
\bottomrule
\end{tabular}
\end{table}

\FloatBarrier
\section{Visual Results}
\label{sec:showcase}
This section collects the qualitative results of \cref{sec:results}: generated scenes of the final model, its synchronized POV players, its remaining failure types, and rendering from Rust-engine states. \Cref{sec:visual_catalogue} then shows every engine-evaluation view and scripted case.

\subsection{The final model on seven maps}
\label{sec:showcase_maps}
\begin{figure}[!htbp]
\centering
\includegraphics[width=\linewidth,height=0.70\textheight,keepaspectratio]{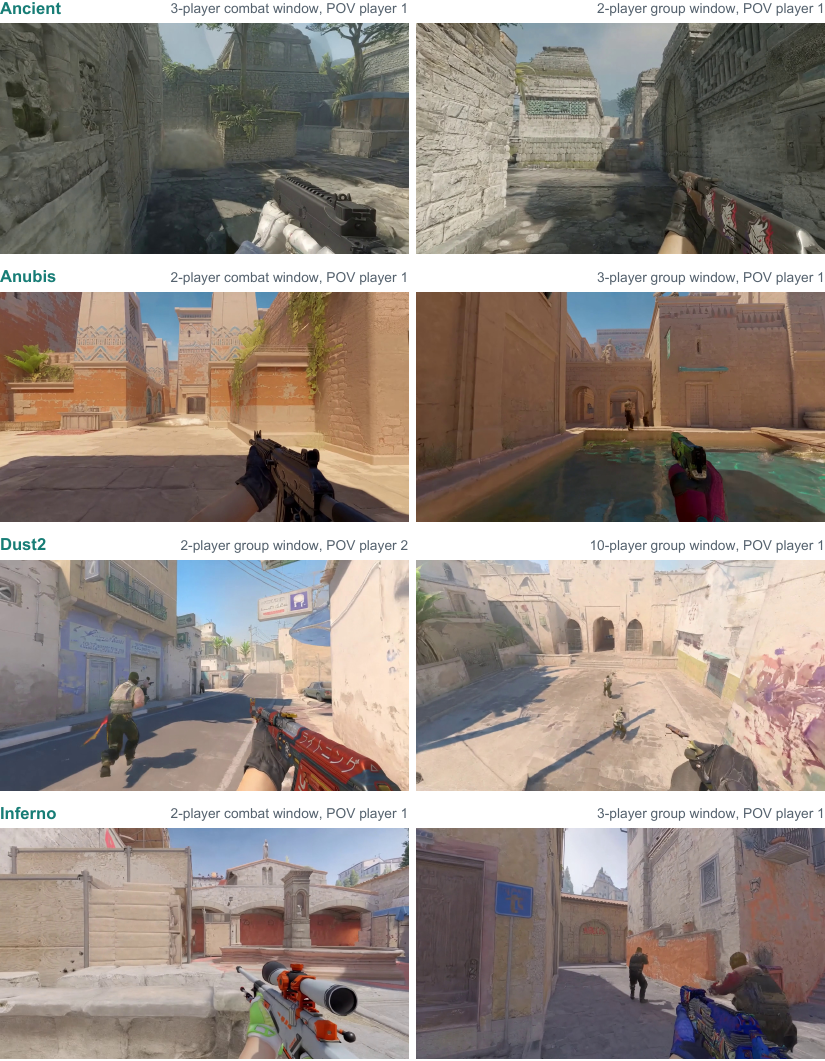}
\caption{\textbf{Generated scenes, part I: Ancient, Anubis, Dust2, and Inferno.} Frames of the final model at four seconds, two views per map from different benchmark windows, at $1280\times720$. Labels give the window type and the POV player. Selected visually; \cref{fig:final_timeline1,fig:final_timeline2} show rule-selected views next to the recording.}
\label{fig:generated_showcase1}
\end{figure}

\begin{figure}[!tbp]
\centering
\includegraphics[width=\linewidth]{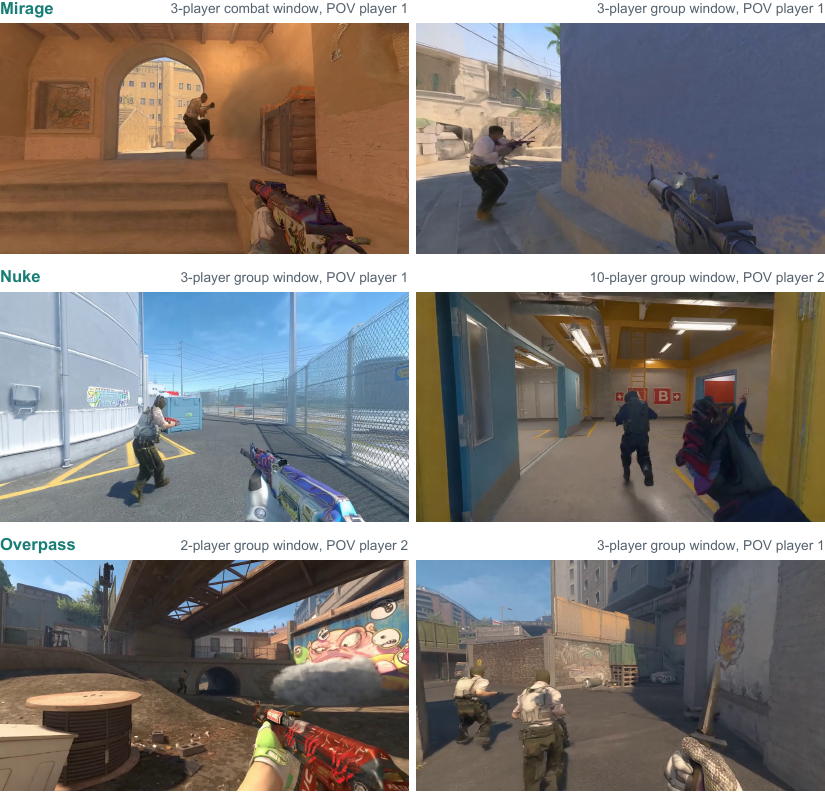}
\caption{\textbf{Generated scenes, part II: Mirage, Nuke, and Overpass.} Same conventions as \cref{fig:generated_showcase1}.}
\label{fig:generated_showcase2}
\end{figure}

The top of \cref{fig:teaser} and \cref{fig:generated_showcase1,fig:generated_showcase2} show frames of the final model on all seven maps, four seconds into the window. They were selected visually from the 145 scored benchmark views (\cref{sec:selection}). The frames show the architecture of each map from the camera position given by the state, its materials and lighting (weathered stone and vegetation on Ancient, sunlit sandstone on Anubis and Dust2, painted plaster on Inferno and Mirage, the industrial yard and halls of Nuke, the concrete and graffiti of Overpass), other players, smoke, and the POV player's own hands and weapon.

\begin{figure}[p]
\centering
\includegraphics[width=\linewidth,height=0.903\textheight,keepaspectratio]{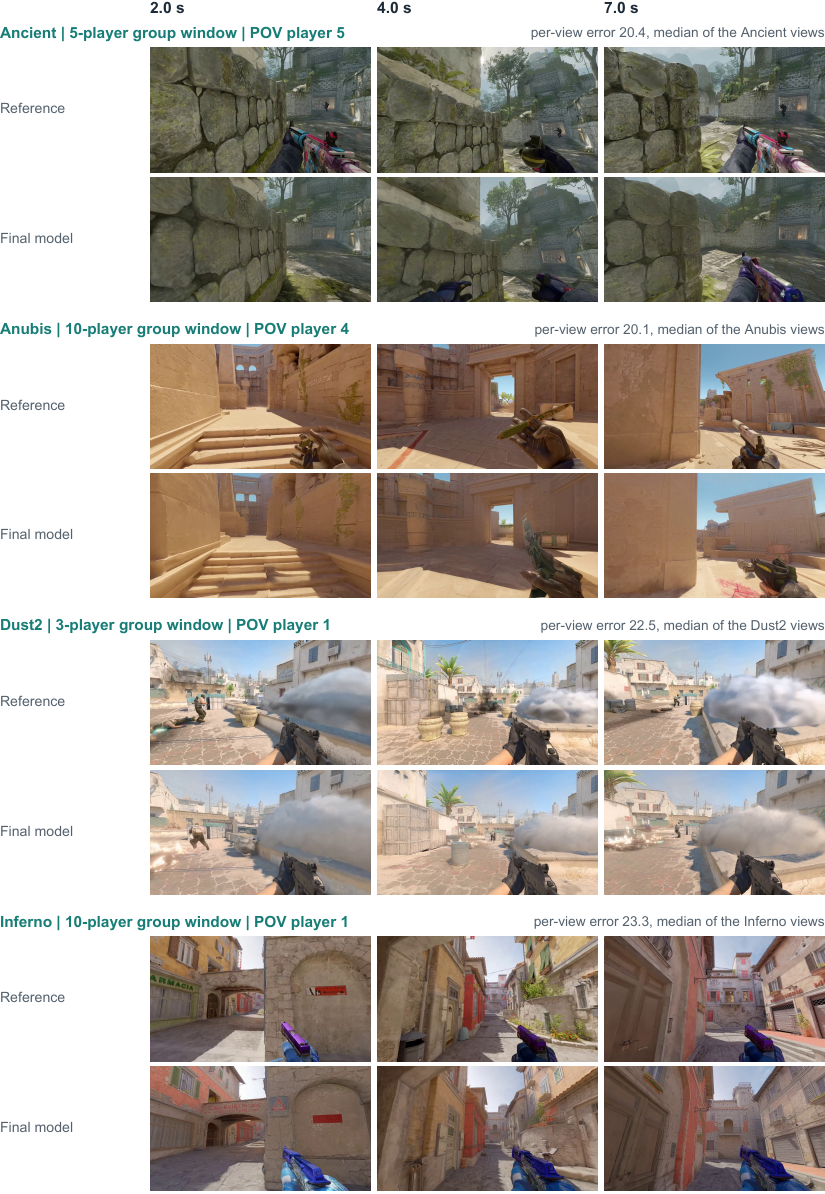}
\caption{\textbf{Final model against the recording over time, part I: Ancient, Anubis, Dust2, and Inferno.} For each map, the reference video and the final model's output at 2, 4, and 7 seconds for the view whose per-view error is the median of the map's benchmark views. The generated video starts from the recorded first frame and follows the recorded state trajectory.}
\label{fig:final_timeline1}
\end{figure}

\begin{figure}[!tbp]
\centering
\includegraphics[width=\linewidth]{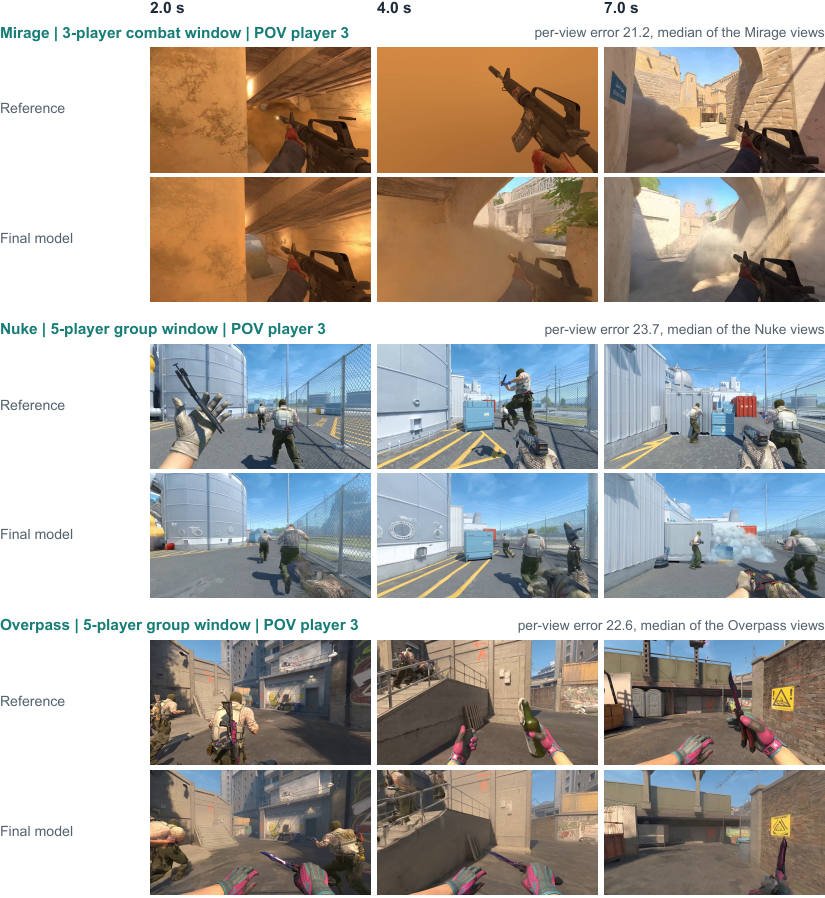}
\caption{\textbf{Final model against the recording over time, part II: Mirage, Nuke, and Overpass.} Same conventions as \cref{fig:final_timeline1}.}
\label{fig:final_timeline2}
\end{figure}

\Cref{fig:final_timeline1,fig:final_timeline2} compare the generated video with the recording at 2, 4, and 7 seconds. Here the view of each map is chosen by rule, as the view with the median per-view error of that map, so these examples show typical rather than best quality. On all seven maps the generated video keeps the map structure and follows the camera through movement and turns up to seven seconds: walls, doorways, and buildings appear where the recording shows them, and players and smoke appear in roughly the recorded places. The differences lie in detail and in transient content. Contrast is slightly lower and colors deviate in places; on Mirage at four seconds the recording is inside a smoke cloud while the generated view shows the room behind it; and on Anubis and Overpass at four seconds the POV player holds a different item than in the recording.

\FloatBarrier
\subsection{Synchronized POV players}
\label{sec:showcase_multiview}
\begin{figure}[!htbp]
\centering
\includegraphics[width=\linewidth]{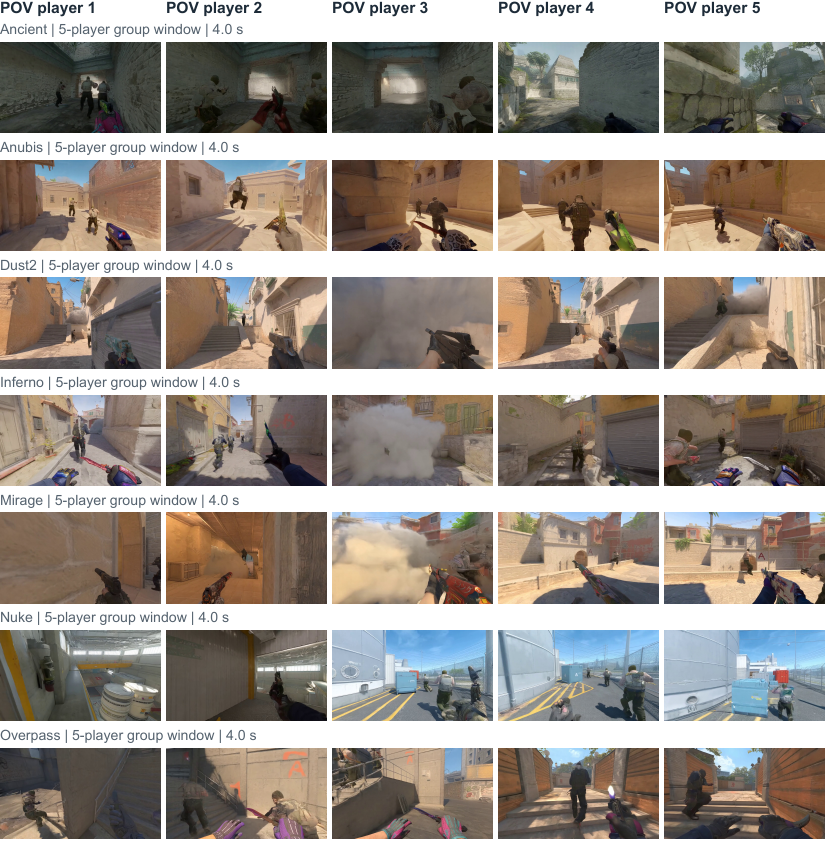}
\caption{\textbf{Five POV players of one world, on every map.} All five POV players of the 5-player window of each map at four seconds, generated by the final model from one shared recorded state. The views are generated separately with the same weights. Every 5-player window of the benchmark is shown; there is no further selection.}
\label{fig:final_multiview}
\end{figure}

\begin{figure}[!tbp]
\centering
\includegraphics[width=\linewidth]{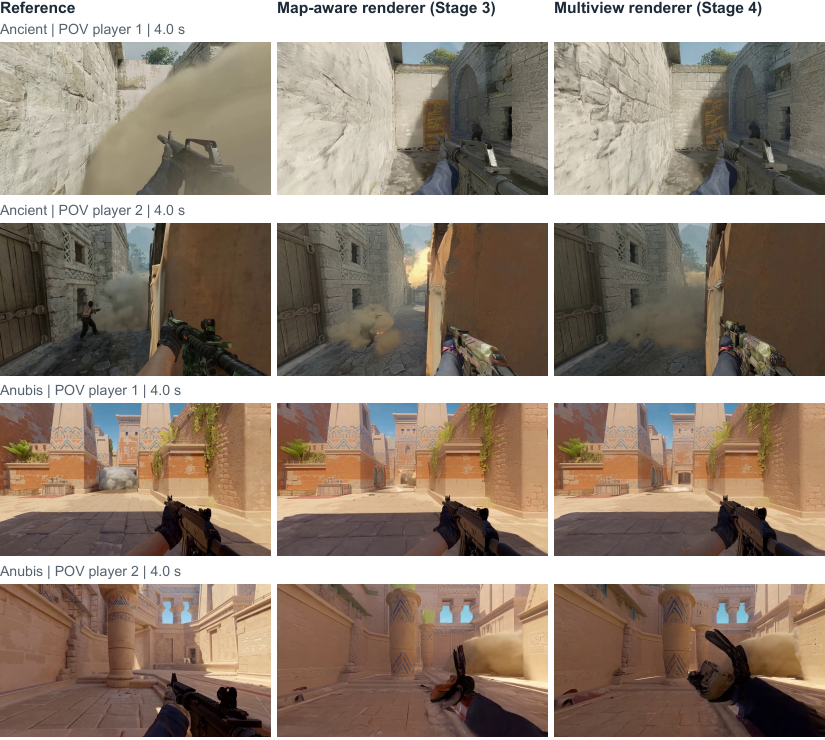}
\caption{\textbf{Two POV players of the same world, map-aware renderer and final model.} Reference, map-aware renderer (Stage~3), and final model (Stage~4) at 4\,s; each pair of rows shows both POV players of one synchronized window. The windows are the 2-player combat cases of Ancient and Anubis, the first two maps alphabetically, not selected by improvement.}
\label{fig:multiview_training_examples}
\end{figure}

\Cref{fig:final_multiview} shows all five POV players of the 5-player window of each map at the same instant. Each view is generated in a separate call with the same weights, so agreement between views comes only from the shared world state and the conditions compiled from it. Players and smoke that one POV player sees appear in the views of the others from their own positions: on Anubis and Nuke, POV players 3 to 5 look at the same players in the same street and yard, and on Dust2, Inferno, and Mirage the same smoke cloud fills the view of one POV player and the background of another. The bottom of \cref{fig:teaser} shows all ten POV players of one Mirage window. It is generated by the map-aware renderer, because the stored outputs of the final model contain at most six views per window. Agreement between views has been measured only for the map-aware renderer (\cref{tab:multiview_stage}). \Cref{fig:multiview_training_examples} compares both POV players of two combat windows between the map-aware renderer and the final model.

\FloatBarrier
\subsection{Edge strength and failure types}
\label{sec:showcase_failures}
\begin{figure}[!htbp]
\centering
\includegraphics[width=\linewidth]{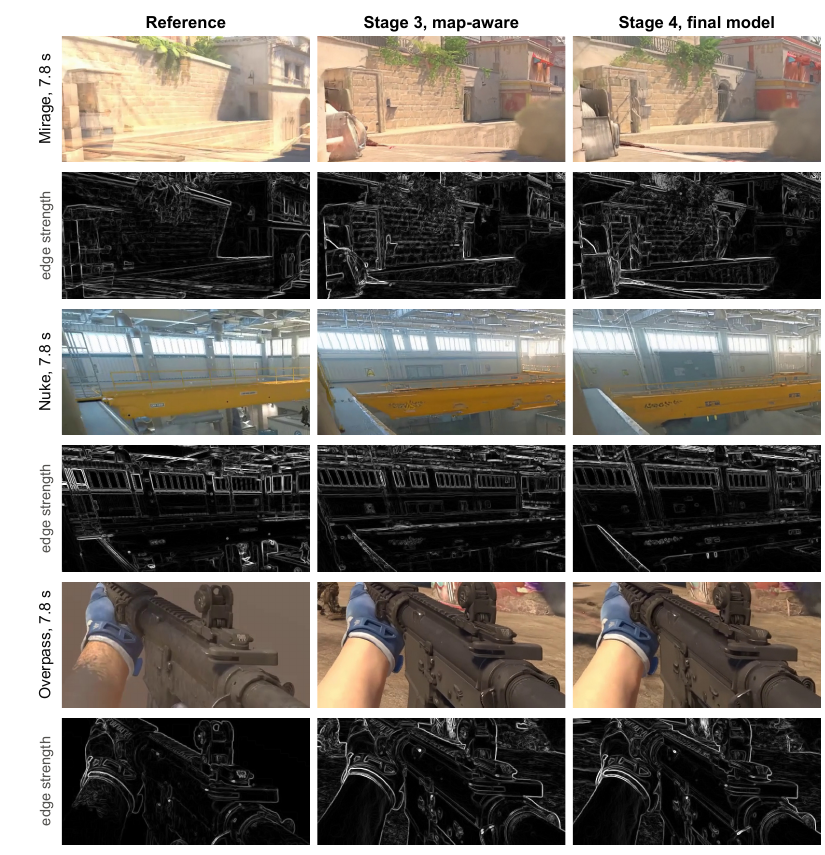}
\caption{\textbf{Edge strength of the map-aware renderer and the final model.} Reference, map-aware renderer, and final model at 7.8\,s in three benchmark windows, with the review tool's edge-strength maps. The frames look nearly the same; the final model's edges are slightly weaker, mostly from its lower contrast.}
\label{fig:multiview_crops}
\end{figure}

\begin{figure}[!tbp]
\centering
\includegraphics[width=\linewidth]{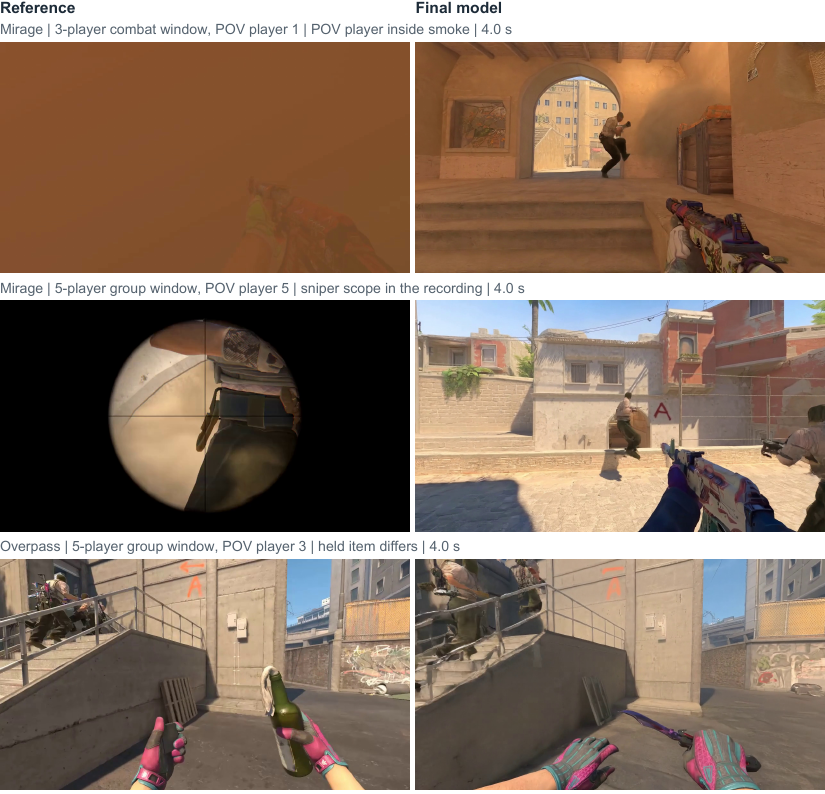}
\caption{\textbf{Failure types of the final model.} Reference and final model at 4\,s. Top: inside smoke, the model renders the room behind it. Middle: a scoped view is rendered unscoped. Bottom: a grenade is rendered as a knife. The first two are among the ten views with an edge-strength ratio above one; the third is the Overpass view of \cref{fig:final_timeline2}.}
\label{fig:final_failures}
\end{figure}

\Cref{fig:multiview_crops} shows the edge-strength maps behind the measurements of \cref{sec:results_quantitative}, and \cref{fig:final_failures} the three failure types of \cref{sec:results_failures}.

\FloatBarrier
\subsection{Rendering from Rust-engine states}
\label{sec:showcase_engine}
\begin{figure}[!htbp]
\centering
\includegraphics[width=0.76\linewidth]{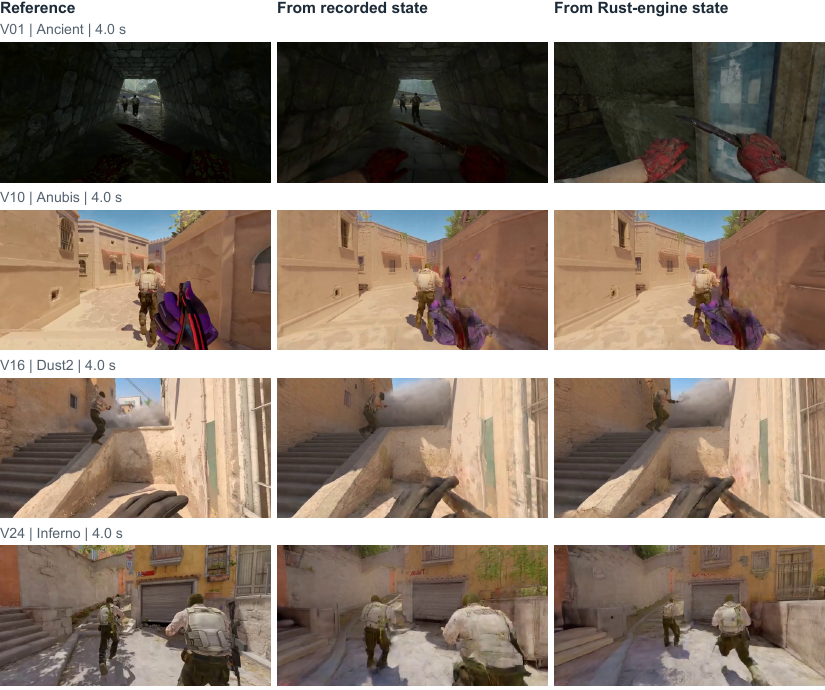}
\caption{\textbf{Rendering from recorded and Rust-engine states, part I.} Ancient, Anubis, Dust2, and Inferno at four seconds. Each row is the lower-median Rust-state-error view of its map. Columns are the reference and the proxy-refined renderer driven by recorded state and by Rust state, with the fixed default first-person camera. Ancient's only view has a large trajectory deviation.}
\label{fig:gallery1}
\end{figure}

\begin{figure}[!htbp]
\centering
\includegraphics[width=0.76\linewidth]{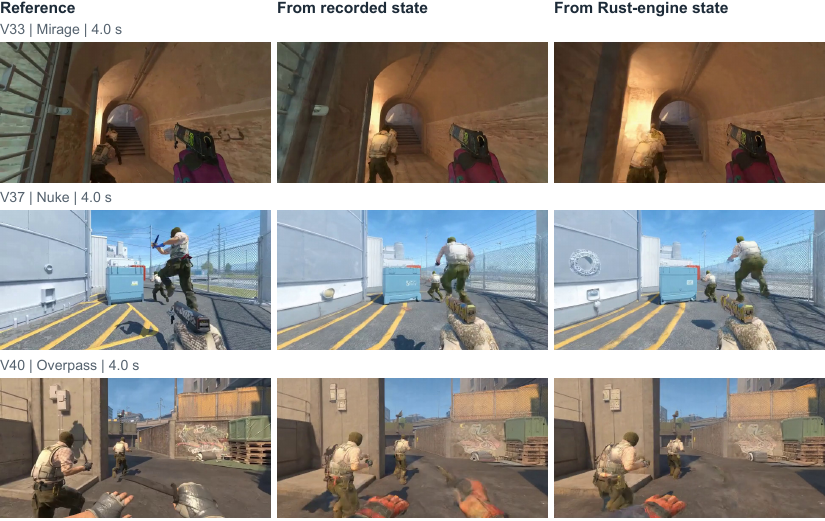}
\caption{\textbf{Rendering from recorded and Rust-engine states, part II.} Mirage, Nuke, and Overpass under the same selection and display rules as \cref{fig:gallery1}.}
\label{fig:gallery2}
\end{figure}

\begin{figure}[!tbp]
\centering
\includegraphics[width=\linewidth]{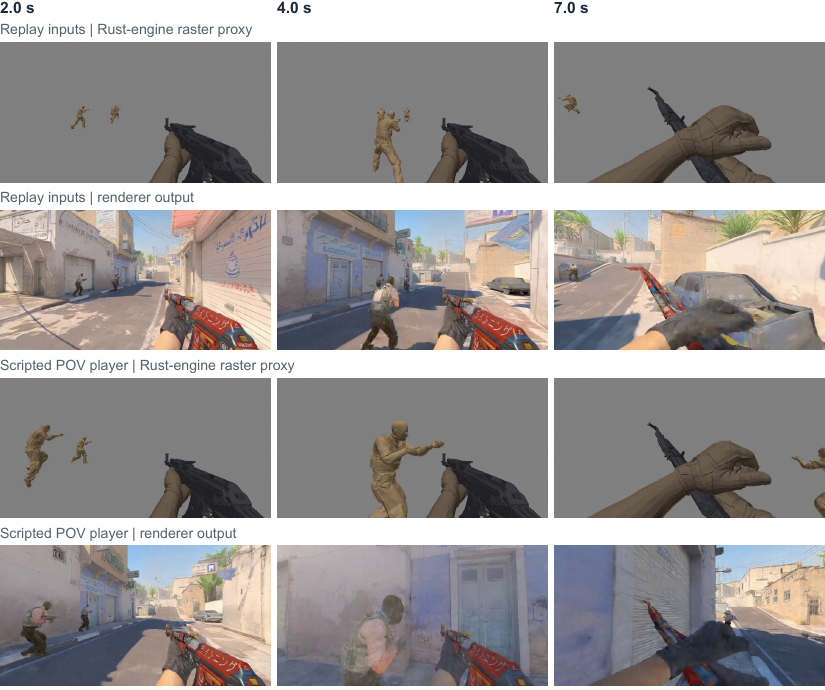}
\caption{\textbf{Code-controlled POV-player trajectory.} One of eight Dust2 cases at 2, 4, and 7 seconds. The upper pair uses replay inputs; the lower pair uses scripted POV player movement and turns. Each pair shows the engine proxy and the corresponding neural output. Other players keep recorded inputs, combat and death states follow the demo, and round rules are disabled in the scripted case.}
\label{fig:script}
\end{figure}

\begin{figure}[!tbp]
\centering
\includegraphics[width=\linewidth]{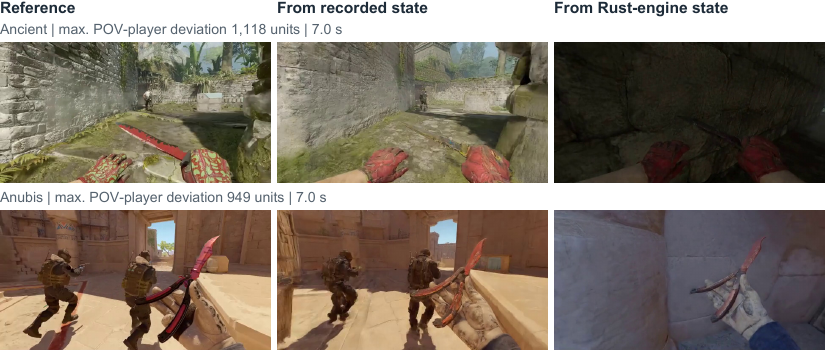}
\caption{\textbf{High-deviation engine cases.} Ancient and Anubis at seven seconds, with maximum position deviation of the POV players of about 1,118 and 949 world units. The reference, demo-state output, and engine-state output of the proxy-refined renderer are shown together; the engine-state output shows a different view because the engine trajectory has left the recorded path.}
\label{fig:failures}
\end{figure}

\Cref{fig:gallery1,fig:gallery2} show one view per map at four seconds, chosen as the view with the lower-median Rust-state error in each map. \Cref{fig:script} shows a POV player whose path is changed through the Rust input script, and \cref{fig:failures} two views whose engine trajectory leaves the recording.

\FloatBarrier
\section{Related Work}
\label{sec:related}

\paragraph{World models and generative game environments.}
Learned world models began as compact latent simulators for control \citep{ha2018worldmodels,micheli2023iris,hafner2025dreamerv3}. Diffusion models then made visually detailed game simulation possible. DIAMOND \citep{alonso2024diamond} trains diffusion world models on Atari and on Counter-Strike: Global Offensive, and GameNGen \citep{valevski2024gamengen} runs DOOM as a real-time neural game engine. Oasis \citep{decart2024oasis}, MineWorld \citep{guo2025mineworld}, and Matrix-Game \citep{zhang2025matrixgame} model Minecraft from pixels and actions, and Matrix-Game~2.0 \citep{he2025matrixgame2} distills such a model into a real-time, few-step autoregressive generator. Genie \citep{bruce2024genie} learns latent actions from unlabeled video; Genie~2 and Genie~3 \citep{parkerholder2024genie2,parkerholder2025genie3} extend it to general interactive 3D worlds, the latter at 720p and 24 frames per second. GameGen-X \citep{che2025gamegenx}, GameFactory \citep{yu2025gamefactory}, and Hunyuan-GameCraft \citep{li2025gamecraft,tang2025gamecraft2} train controllable game video generators across many titles, and WHAM \citep{kanervisto2025wham} models the game Bleeding Edge for gameplay ideation. In these systems one network learns both how the world changes and how it looks. CS:WM keeps the dynamics in an executable engine and trains the network to render.

\paragraph{Counter-Strike as a testbed.}
Counter-Strike combines fast first-person motion, ten interacting players, and fixed competitive maps. \Citet{pearce2022counterstrike} released large-scale CS:GO deathmatch data for behavioural cloning, on which DIAMOND later trained its Dust~II world model. EgoCS-400K \citep{guo2026egocs} provides more than 10,000 hours of egocentric CS:GO and CS2 video reconstructed from professional demos, paired with actions, states, and events. The Esports World Model Dataset \citep{ma2026esports} provides synchronized CS2 player views with native actions and structured state; together with OpenCS2 \citep{opencs2} it forms our training data. WorldCast \citep{ye2026worldcast} generates multiplayer CS2 video with a video generator and a state model on each player's client that share one world state. CS:WM renders full five-versus-five rounds on seven maps from the state of an executable CS2 engine.

\paragraph{Multiplayer and multi-agent world models.}
Multiverse \citep{enigma2025multiverse} simulated two players sharing a racing environment. Solaris \citep{savva2026solaris} builds a multiplayer Minecraft world model with staged training, MultiGen \citep{po2026multigen} adds an editable external memory to a multiplayer DOOM engine, and MIRA \citep{hu2026mira} trains a multiplayer Rocket League model on representation-autoencoder latents. WanToFight \citep{hu2026wantofight} renders two-player fighting games in real time. ShareVerse \citep{zhu2026shareverse} and MultiWorld \citep{wu2026multiworld} generate consistent videos for several agents in one world, Gamma-World \citep{liu2026gammaworld} scales generation beyond two players, and WorldWeaver \citep{mo2026worldweaver} streams multi-agent video with world-state registers. Multics \citep{huang2026multics} exchanges information among players at the player, group, and global levels for four- and six-player games, and Prisma-World \citep{sun2026prismaworld} provides camera-controllable multi-agent video generation. ConsistWorld \citep{xu2026consistworld} routes visual evidence between an agent's past views and the concurrent views of its peers, Khora \citep{zhao2026khora} separates shared world-state evolution from per-agent observation across scene geometries, MASS \citep{cai2026mass} advances an authoritative typed state with a learned logic engine for up to 1,024 players, and CoCode-World \citep{li2026cocode} conditions multi-player generation on a shared programmable 3D proxy. MultiWorldBench \citep{xu2026multiworldbench} evaluates whether independently controlled views describe one shared world. MASS learns how joint actions update a shared state, while WorldCast clients estimate player positions from local video and control inputs and exchange those estimates \citep{cai2026mass,ye2026worldcast}. CS:WM executes the rules of a five-versus-five round on all ten players' inputs and writes the resulting trajectory in the same format as a recorded match. We can therefore replay the recorded inputs and use the same renderer to view either trajectory from a selected player's camera (\cref{sec:integration_protocols}).

\paragraph{Explicit state and engine-driven rendering.}
A second line of work separates world state from appearance. Code World Model \citep{chen2026code} has a coding agent maintain the world state and connects it to video generation through a proxy video, and Code World Model~2.0 \citep{wang2026cwm2} extends this design toward unbounded controllable video generation. CoDeR \citep{fang2026coder} builds persistent, executable worlds with collaborating coding agents and renders observations with generative models, Mallea \citep{liu2026mallea} builds, steers, and memorizes worlds with a coding agent, and WorldDraft \citep{hou2026worlddraft} asks whether video models can simply render worlds built in code. Programmable World Model \citep{huang2026programmable} compiles natural-language instructions into programs for a lightweight engine and links its state to a pretrained video model through 3D oriented boxes. From Pixels to States \citep{li2026pixelstates} treats interactive world models as game engines with explicit state; Marionette \citep{meng2026marionette} predicts a 3D world state, computes geometry and occlusion with a parameter-free graphics bridge, and paints appearance with video diffusion; and \citet{garcin2026beyond} give world models a persistent 3D state. Magpie \citep{zhan2026magpie} lets a game engine resolve actions while a render server turns the engine's untextured frames into video, and Matrix-Game~4.0 \citep{zhang2026matrixgame4} combines a lightweight game engine, a multimodal coding agent, and a video renderer for real-time playable worlds. Fight World Model \citep{li2026fightworld} executes combat rules in an engine, rasterizes the resulting records into a visual interaction proxy, and renders the continuation with a video diffusion Transformer. Earlier work synthesized environment dynamics directly as code for agents \citep{tang2024worldcoder,dainese2024gifmcts}. On the rendering side, \citet{richter2023epe} enhance game frames using the engine's G-buffers, and DiffusionRenderer \citep{liang2025diffusionrenderer} renders video from geometry and material buffers with a video diffusion model. CS:WM belongs to this line: a recorded match or a CS2 game engine supplies the state, and the renderer is conditioned on raycast geometry, a world-indexed appearance atlas, past observation memory, and the state and actions of all players.

\paragraph{Long-horizon consistency and memory.}
Revisiting a location requires memory beyond the generation window. WorldMem \citep{xiao2025worldmem} stores past frames with their poses in a memory bank, Context-as-Memory \citep{yu2025contextmemory} retrieves relevant past frames as context, and GEN3C \citep{ren2025gen3c} maintains a 3D cache that is rendered into each new view. Our renderer indexes appearance by surface identity and world position, through a canonical atlas built from training matches and an observation memory of the current round.

\paragraph{Video diffusion backbones and causal generation.}
Diffusion Transformers \citep{peebles2023dit} and flow matching \citep{lipman2023flowmatching} underlie current video foundation models such as Cosmos \citep{nvidia2025cosmos}, Wan \citep{wan2025wan}, and Cosmos~3 \citep{nvidia2026cosmos3}. We adapt the Cosmos3-Nano Mixture-of-Transformers model with the Wan2.2 video autoencoder \citep{wan2025wan22}. Our dense spatial conditioning is related to ControlNet \citep{zhang2023controlnet}; the proxy path reuses the video encoder and the existing latent-to-token projection and adds only a per-channel gate. Diffusion Forcing \citep{chen2024diffusionforcing}, CausVid \citep{yin2025causvid}, and Self Forcing \citep{huang2025selfforcing} turn bidirectional video diffusion into causal, streaming generation and inform the causal generation path discussed in \cref{sec:limitations}.

\paragraph{Geometry and segmentation models.}
MoGe-2 \citep{wang2025moge2} is the frozen geometry judge in our training losses and evaluation, Depth Anything~3 \citep{lin2025depthanything3} provides depth estimates for evaluation, and SAM~2 \citep{ravi2024sam2} provides automated player masks. Neural scene representations such as NeRF \citep{mildenhall2020nerf} reconstruct a scene from images; our renderer takes the known map geometry as input instead.

\section{Discussion}
\label{sec:limitations}

\paragraph{Code state and neural observation.}
Keeping the world state in code makes every game variable persistent and inspectable, and the renderer turns that state into photorealistic observations for every player. Because the renderer is learned, it can still omit a player, distort a weapon, or depict inconsistent geometry for a valid state, and a smooth video can hide an engine trajectory that has left the recording. We therefore evaluate both state evolution and observation generation in CS:WM, through native-server calibration and replay deviation for the engine and image-level metrics for the renderer.

\begin{figure}[!tbp]
\centering
\includegraphics[width=\linewidth]{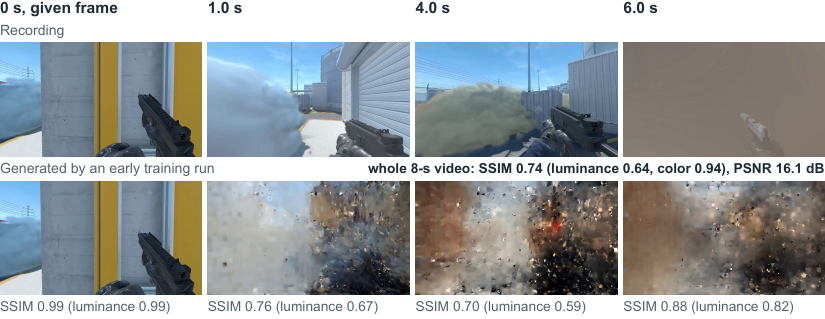}
\caption{\textbf{SSIM does not detect a collapsed video.} Recording (top) and the output of an early training run that was later discontinued (bottom), for one eight-second 720p window. After the given first frame, the output turns into blurred grain in which no scene, weapon, or player can be recognized. SSIM against the recording nevertheless lies between 0.70 and 0.88 in the frames shown and is 0.74 over the whole video, because the color channels of a blurred image match the recording easily (0.94). The highest value, 0.88 at 6\,s, occurs where the recording is filled with smoke and has little structure itself. SSIM and PSNR are computed with ffmpeg over the luminance and the two color channels.}
\label{fig:metric_collapse}
\end{figure}

\paragraph{Measuring what a player sees.}
\label{sec:metric_discussion}
The image-level metrics fall short of that task. They average over the whole frame, and so do the common alternatives. During development we also tracked PSNR and SSIM \citep{wang2004ssim} against the recording. In one early run, the output turned into blurred grain from the first generated frame on, with no recognizable scene, weapon, or player, yet its SSIM against the eight-second recording was still 0.74 (\cref{fig:metric_collapse}). Averaged over luminance and the two color channels, SSIM was carried by the color channels at 0.94, which a blurred image matches easily, while luminance alone gave 0.64. In later diagnostic runs, once a generated view drifted from the recorded camera, PSNR and SSIM favored blurry outputs over sharper ones, and we used them only as an aid beside side-by-side comparisons of the videos. LPIPS \citep{zhang2018lpips} also averages over the frame, and FVD \citep{unterthiner2018fvd} compares distributions of whole clips. In training the renderer, these averages did not track the quality that mattered: a global shift of color or contrast moved them more than the failures that make a frame wrong, a deformed or missing weapon in the POV player's hands or a distorted player, and differences between checkpoints often came from color alone (\cref{sec:metric_limits}). The hands, the weapon, and the other players cover a small part of the frame, yet they carry most of what a player acts on. Judging these failures therefore relied on inspecting the videos, which does not scale and is not reproducible. We consider this a central open problem for training world models, not only for CS:WM. When observations are rendered from an explicit state, the state suggests tests at the level of entities: whether every player in the state appears at its projected position with a plausible body, whether the item in the POV player's hands is the weapon in the state, and whether a static surface looks the same from two views, as the cross-view discrepancy of \cref{sec:metrics} measures. The player-silhouette and hands-and-weapon measures of this report move in that direction, but they compare masks and edges with proxies rather than judging whether a shape is plausible.

\paragraph{Toward interactive play.}
All results in this report use bidirectional eight-second windows whose state trajectory is prepared before generation. The codebase also contains a causal generation path with past-only attention and observation-memory updates in query-before-commit order, and a runtime condition builder that compiles engine states as they are produced. Following causal distillation methods \citep{chen2024diffusionforcing,yin2025causvid,huang2025selfforcing}, these components are the route from the batch setting of this report to video generated live from the engine.

\paragraph{Toward generalized world models.}
Although CS:WM's current weights and Rust engine target Counter-Strike~2's seven environments, the Coactive Code World Model factorization is not specific to a single game. Separating executable multi-agent state evolution from neural observation synthesis isolates domain rules inside code while exposing a typed, camera-agnostic rendering interface: scene geometry, world-indexed appearance, past observation memory, camera trajectory, and agent entities. Extending this paradigm into a generalized multi-agent world model requires two advances beyond the scope of this report: (i)~automated synthesis and calibration of executable dynamics by coding agents for arbitrary new environments, and (ii)~scaling the neural renderer across diverse asset families and visual styles so that it generalizes to unseen environments without per-domain retraining. CS:WM validates the underlying interface, staged training pipeline, and decoupled evaluation protocol in a concrete, high-stress ten-agent setting.

\paragraph{Limitations.}
The renderer covers the seven maps of the data contract and requires their canonical assets and correct map identity. Rendering from engine states is measured with the proxy-refined renderer (\cref{sec:results_engine}). After 300 updates of Stage~4 the final model follows the recording more closely than the map-aware renderer, but its edge strength is about 12\% lower, mainly through slightly lower contrast, and its cross-view surface discrepancy has not been measured (\cref{tab:multiview_stage}). Per-view error and layout correlation compare each view with its own recording; whether the views also agree better with each other remains to be measured. The final model does not reproduce a POV player standing inside smoke or looking through a sniper scope, and the item in the POV player's hands sometimes differs from the recording. The engine approximates native CS2: movement is calibrated on Dust2, replay drifts when state restoration or inputs are incomplete, and the scripted POV-player cases keep recorded combat and deaths with round rules disabled. Generation latency has not been measured. The player-shape and engine evaluations use 40 selected views with uneven map coverage, automated masks, and one sampling seed, and the proxy-refined renderer has no equal-budget continuation without the proxy. Observation memory adds little when it mostly repeats the initial frames, and revisits beyond the eight-second window have not been evaluated.

\paragraph{Conclusion.}
We have presented the Coactive Code World Model and its ten-agent instantiation \textbf{CS:WM} on Counter-Strike~2: a coding-agent-authored Rust engine maintains an explicit, observer-invariant world state under joint actions, and a single map-aware video Transformer renders first-person observations across seven environments. The final model renders every view of a seven-map synchronized benchmark from one clean frame and the state trajectory and follows the recording more closely than its map-aware parent. The Rust engine matches native one-step movement closely and drives the renderer without further training through an explicit state-to-condition interface. Training on OpenCS2 and the CS2 portion of our Esports World Model Dataset proceeds from visual adaptation and a duration and resolution curriculum to map-aware training on calibrated geometry and synchronized multiview alignment, and each stage targets a specific failure: blur, camera turning, map structure, surface appearance, or agreement across viewpoints. Cross-view evaluation of the final model, multiview alignment that preserves recording contrast, long-horizon and live causal generation, and extending the Coactive Code World Model toward generalized multi-agent environments are the next steps.

\FloatBarrier
\bibliographystyle{plainnat}
\bibliography{references}
\clearpage
\appendix
\section{Designs that did not work}
\label{app:negative}
\begin{figure}[p]
\centering
\includegraphics[width=\linewidth,height=0.735\textheight,keepaspectratio]{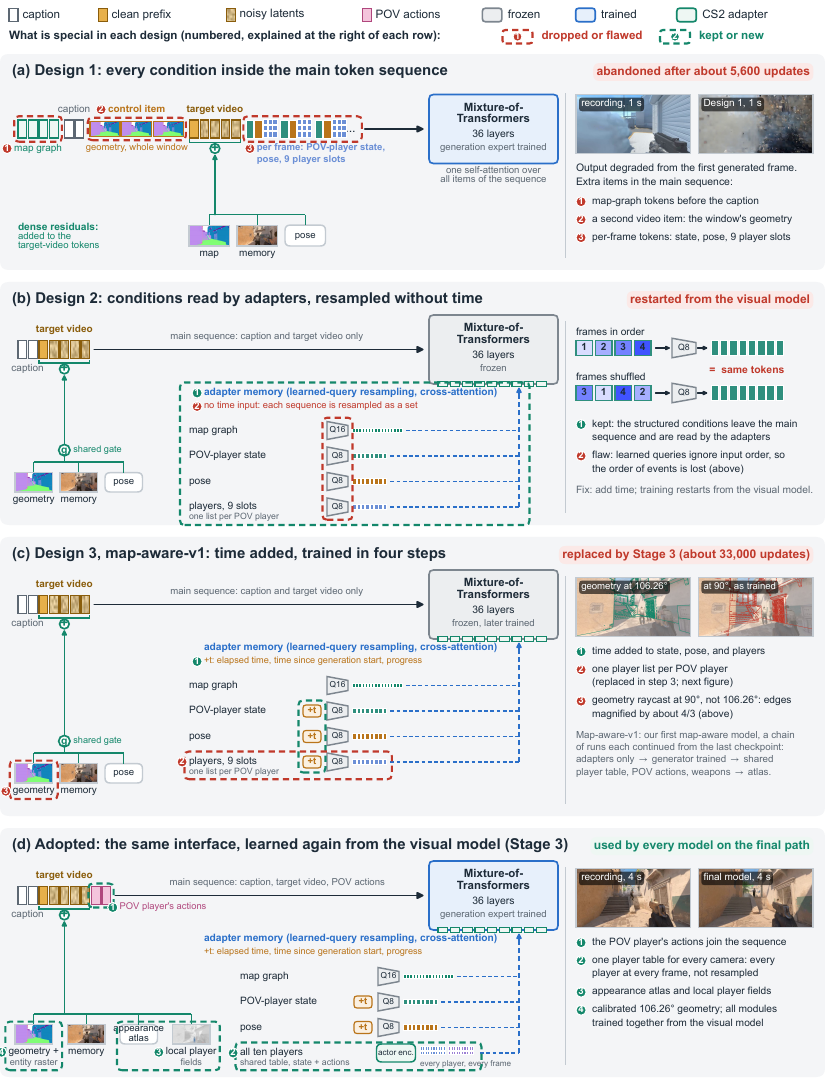}
\caption{\textbf{How conditions entered Cosmos3-Nano, from the first design to the adopted one.} Each row draws one design for one camera, with the evidence that ended it on the right; numbered dashed boxes mark what is special in the design (red: dropped or flawed; green: kept or new), and the numbers are explained at the right of the row. (a)~Design~1, trained together with the generation expert (the reasoning expert stays frozen in every design), put map-graph tokens, a control video item with the geometry of the whole window, and per-frame tokens of the POV-player state, the pose, and nine player slots into the main self-attention sequence; right, the recording and the output of this design at one second, from its stored evaluation of another window. (b)~Design~2 kept only the caption and the target video in the main sequence and read the structured conditions through learned-query resamplers and the adapters; without a time input, shuffled frames give the same tokens. (c)~Map-aware-v1, our first map-aware model, trained as a chain of runs each continued from the previous checkpoint, added time to the state, pose, and player inputs and was trained in four steps, on geometry raycast with a $90^\circ$ instead of a $106.26^\circ$ field of view; right, edges of the collision mesh at both fields of view over the recorded frame at 2.0\,s. (d)~Stage~3 learns the final interface again from the visual model (\cref{fig:renderer,fig:conditions}). Real images are from view~2 of the Dust2 window of \cref{fig:system}, except the frames in (a); boxes and token glyphs are schematic.}
\label{fig:arch_evolution}
\end{figure}

This appendix collects the condition designs, losses, and training recipes that we tried and abandoned while building the renderer, each with the measurement that decided it, so that others need not repeat them. Most were tested on map-aware-v1, our first map-conditioned model (\cref{sec:training_problems}), before the camera geometry was calibrated, as short paired runs on one node of eight H100 GPUs with one sampling seed. A negative result therefore rules out a design at the stated starting point and budget, not in general. Where a later design replaced one, we name it. \Cref{fig:arch_evolution} shows how the way conditions enter the backbone changed from the first design to the adopted one.

\subsection{Map-aware-v1: the first map-conditioned model}
\label{sec:training_problems}
Our first map-conditioned model, map-aware-v1, added the map-aware conditions incrementally, each step continuing from the checkpoint of the previous one: condition adapters first, then an unfrozen generation backbone, then complete player state and actions with weapon semantics. Its main defect appeared late in the window. In 720p eight-second generation, the first two to three seconds followed the reference, but from about four seconds newly revealed content was invented: a street became a wall, a blue wall became white, a building became vegetation, and contrast and texture faded. Doubling the sampling steps from 20 to 40 or shortening windows to six seconds did not restore the structure, so the problem lay in how the model followed its conditions, not in sampling or output resolution. Four diagnostics on map-aware-v1 shaped Stage~3.

\paragraph{The camera follows the time-varying geometry.} Freezing the eight geometry channels at their first-frame values made the generated camera largely stop at its initial viewpoint; layout correlation with the reference fell to 0.1--0.3 within one to two seconds on four diagnostic clips. Turning is therefore driven by the per-frame raycast geometry: a turn changes which surfaces enter the image and where their boundaries lie, and the ordered four-frame packing of \cref{sec:renderer} keeps that change inside each latent interval.

\paragraph{The geometry was miscalibrated.} The raycasts used a $90^\circ$ horizontal field of view, whereas the recorded video uses about $106.26^\circ$. The conditioning geometry was magnified by about $4/3$, displacing pillars, doorways, and building edges, and roughly the outer 44\% of the image had no geometry at all. The conditions of map-aware-v1 had been learned on these misaligned inputs.

\paragraph{Stronger supervision and an appearance branch help only slightly.} Raising the geometry-loss coefficients 32-fold improved normal error by about $1.1^\circ$ over a same-length continuation at unit scale, left depth error unchanged, did not remove the late-window drift, and reduced motion in the unsupervised hands-and-weapon region. We then compared two 500-update continuations on corrected $106.26^\circ$ inputs that share their parent, data order, noise, and backbone learning rates: a control and a run with the canonical appearance branch of \cref{sec:appearance}. The appearance branch reduced the median relative new-region RGB error by 6.6\% (39 of 56 windows improved) and the all-static-region error by 4.7\% (34 windows), with normal and depth error unchanged. Removing the learned appearance residual, or shuffling its association with world positions, increased color error in five further diagnostics, so the model does use the atlas. The appearance run was continued to 1,500 updates.

\paragraph{Map-graph and memory inputs were barely used.} Removing the map-graph content or the observation-memory residual hardly changed alignment with the reference. The memory mostly repeated the initial frames and covered few of the surfaces revealed late in the window.

These results indicate that the conditions had been learned on wrong geometry and that adding losses or branches on top of them yields only small gains. Stage~3 therefore returns to the visual model and learns the whole condition interface again, with calibrated geometry, geometry supervision, and the appearance branch active from the first update.

\begin{figure}[!tbp]
\centering
\includegraphics[width=\linewidth]{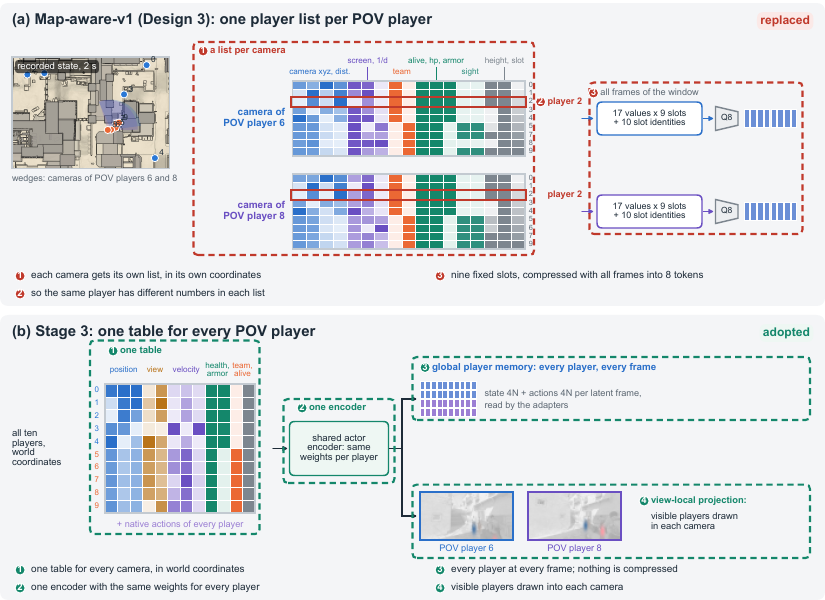}
\caption{\textbf{Players: one list per POV player in map-aware-v1, one shared table in Stage~3.} Dust2 window of \cref{fig:system} at 2.0\,s. Numbered dashed boxes mark the differences (red: replaced; green: adopted). (a)~In map-aware-v1 (Design~3 of \cref{fig:arch_evolution}), each camera received its own list of the nine other players in its own coordinates, so the same player (outlined: player~2) has different values in each list, with the 17 fields of map-aware-v1 (camera-space position and distance, screen position and inverse distance, team relation, alive status, health, armor, line of sight, relative height, occupancy, and round slot), shown for the cameras of POV players 6 and 8; each list was encoded with ten slot identities and resampled, with all frames of the window, into eight memory tokens. (b)~Stage~3 keeps one table of all ten players in world coordinates for every camera; one shared encoder turns it into a memory of every player at every frame, and a view-local projection draws the visible players into each camera. Cells are recorded values normalized per column; line of sight is computed from the collision mesh; the table in (b) shows the recorded position, view angles, velocity, health, armor, team, and alive status.}
\label{fig:arch_players}
\end{figure}

\paragraph{A player list per POV player.} Map-aware-v1 prepared the players separately for each camera (\cref{fig:arch_players}): the nine other players in that camera's coordinates, with relative position, distance, screen position, inverse distance, relation, alive status, health, armor, line of sight, relative height, occupancy, and a round-slot index (17 values each), encoded with ten learned identity embeddings and compressed, together with all frames of the window, into eight memory tokens. The current interface replaces it with a table that is the same for every POV player, one encoder shared by all players whose parameters do not depend on their number, a memory that keeps every player at every frame, and a separate projection into each camera (\cref{fig:conditions}). The per-POV-player list survives only in the eight-channel entity raster of \cref{tab:conditions} and in the player mask of the observation memory (\cref{sec:appearance}).

\begin{figure}[!tbp]
\centering
\includegraphics[width=\linewidth]{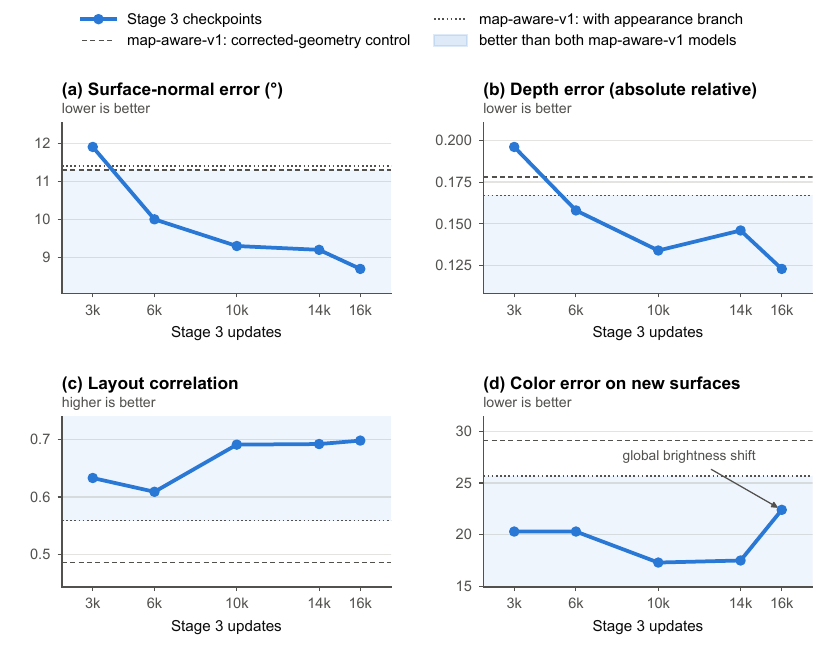}
\caption{\textbf{Stage~3 overtakes map-aware-v1 within 6,000 updates.} Measures over seconds 4--8 at every Stage~3 checkpoint on the 56-window evaluation of \cref{tab:anchoring_history}; horizontal lines are the two strongest map-aware-v1 models, and the shaded side is better than both. (a,b)~Normal and depth error against the map geometry. (c)~Layout correlation. (d)~Color error on surfaces first revealed after the prefix; its rise at 16,000 updates is a global brightness shift.}
\label{fig:anchoring_curve}
\end{figure}

\paragraph{Stage~3 against map-aware-v1.} \Cref{tab:anchoring_history} compares two Stage~3 checkpoints with the two strongest map-aware-v1 models on a 56-window, seven-map evaluation at 720p. By 10,000 updates, Stage~3 is better on every structure metric, and the layout no longer falls below the half-time threshold within the eight-second window. Against the 1,500-update appearance run, the 16,000-update checkpoint improves normal error in 50 of 56 windows, depth error in 48, and layout correlation in 53. Its new-region color error is higher than at 10,000 updates because of a global brightness shift: its 4--8\,s frames are about nine RGB levels darker than those of the 14,000-update checkpoint in 55 of 56 windows, while the layout is unchanged. Color error is therefore sensitive to exposure and should be read together with the structure metrics. The map-aware-v1 models were trained for about 33,000 updates in total. \Cref{fig:anchoring_curve} shows the same metrics at every evaluated Stage~3 checkpoint.

\begin{table}[!htbp]
\caption{\textbf{Map anchoring: map-aware-v1 versus Stage~3.} Seven maps, 56 windows, 720p, eight seconds, one sampling seed. Errors and layout correlation are medians over windows of the per-window mean over seconds 4--8. ``Control'' and ``Appearance'' are the 500-update corrected-geometry control and the appearance run continued to 1,500 updates (\cref{sec:training_problems}).}
\label{tab:anchoring_history}
\centering\small
\begin{tabularx}{\linewidth}{@{}Y r r r r@{}}
\toprule
& \multicolumn{2}{c}{Map-aware-v1} & \multicolumn{2}{c}{Stage~3} \\
\cmidrule(lr){2-3}\cmidrule(l){4-5}
Metric & Control & Appearance & 10,000 & 16,000 \\
\midrule
Normal error ($^\circ$) $\downarrow$ & 11.3 & 11.4 & 9.3 & 8.7 \\
Depth absolute-relative error $\downarrow$ & 0.178 & 0.167 & 0.134 & 0.123 \\
Layout correlation $\uparrow$ & 0.486 & 0.559 & 0.691 & 0.698 \\
New-region RGB error $\downarrow$ & 29.1 & 25.7 & 17.3 & 22.4 \\
Median layout half-time & 4.5\,s & 7\,s & $\geq$8\,s & $\geq$8\,s \\
\bottomrule
\end{tabularx}
\end{table}

The structure metrics use frozen MoGe-2 normal estimates \citep{wang2025moge2} and Depth Anything 3 depth estimates \citep{lin2025depthanything3}, pooled to the $80\times45$ geometry raster. Depth is median-scaled per frame to the raycast forward depth before computing the mean absolute-relative error on static cells. The scored vertical band spans 12--58\% of the image height, and frames where the normal judge disagrees strongly with the reference itself are excluded. New-region RGB error is measured on the 0--255 scale over atlas-covered static cells that are not visible in the clean prefix. Layout correlation is the grayscale normalized cross-correlation with the reference at $160\times90$. For the half-time, each sequence is rescaled so that its first-second correlation is one and a same-map unrelated-video baseline is zero, and we record the first second at which it falls below 0.5, capped at the eight-second window length.

\subsection{How conditions enter the backbone}
\label{app:negative_conditions}

\paragraph{Conditions inside the main token sequence.} Our first map-aware design (\cref{fig:arch_evolution}a) packed every sample as two video items, a full-length control item followed by the target video, and added the map, memory, and pose residuals to the video tokens; it placed the map-graph tokens before the text and added per-frame tokens for the POV-player state, the pose, and nine player slots to the same self-attention sequence. After about 5,600 updates its 720p eight-second generations degraded from the first generated frame on, while the clean prefix frame was correct. Correcting the sampler shift from 5 to 10 and loading the averaged weights did not restore quality, and the checkpoint copy matched its source. We did not isolate which change caused the failure. None of them is guaranteed to leave the pretrained model's function unchanged at initialization, even with zero-initialized projections, so we abandoned the family instead of training it longer. Every later design keeps the target video as the only video item of the main sequence: structured conditions are read by cross-attention adapters, dense rasters are added as gated residuals on the video tokens, and only the POV player's own action tokens join the generation sequence (\cref{sec:fusion}).

\paragraph{Resampling without time.} The second design (\cref{fig:arch_evolution}b) moved the structured conditions into the adapters, but its learned-query resamplers compressed each state and pose sequence into a fixed set of tokens without any time feature. Cross-attention from learned queries does not depend on the order of its inputs, so the order of events inside a window was lost. We added the physical elapsed time, the time since the start of generation, and the normalized progress through the window to every input before resampling. Because this changes the input of every resampler, the run had to start again from the visual model; the time-aware design began map-aware-v1.

\begin{figure}[!tbp]
\centering
\includegraphics[width=\linewidth]{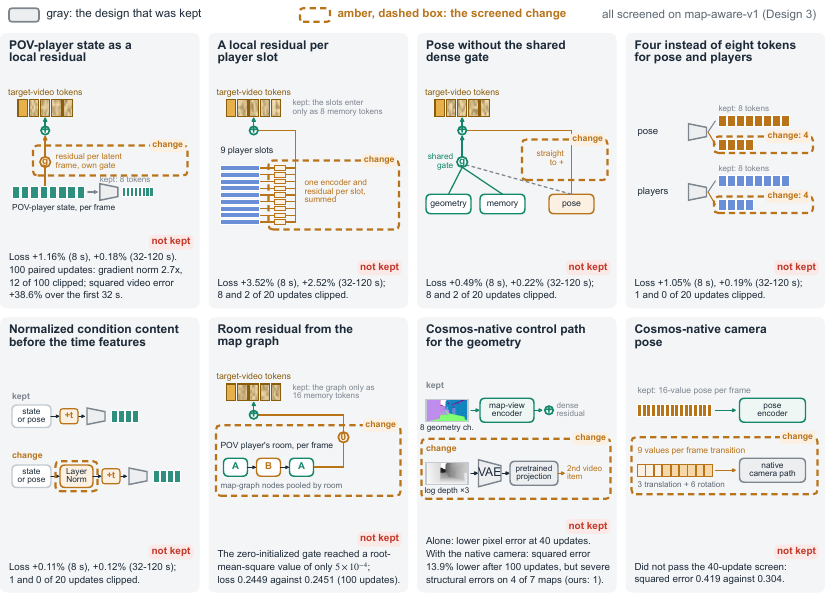}
\caption{\textbf{Branches screened on map-aware-v1 and not kept.} Each panel draws the screened change (amber, in a dashed box) against the design that was kept (gray), with its measured effect; all were screened on map-aware-v1. Top row and bottom left: the five local-branch screens of \cref{tab:neg_sidecar}, with losses relative to the kept design on the 8-s and 32--120-s screens. Bottom row, from the second panel: the room residual from the map graph; the Cosmos-native control path, which passes the raycast log depth through the frozen VAE as a clean video item; and the native camera pose (\cref{tab:neg_native}). Geometry images are rasterized from the collision mesh for the Dust2 window of \cref{fig:system}.}
\label{fig:arch_branches}
\end{figure}

\paragraph{Local branches.} On the time-aware design we screened five changes (\cref{fig:arch_branches}) in matched runs from the visual model, with the same seed, data order, and optimizer on one eight-GPU node with context parallelism of eight, for 20 updates on eight-second windows and, separately, on balanced 32-, 64-, and 120-second windows (\cref{tab:neg_sidecar}). The changes were a residual of POV-player state features aligned with the latent frames, a local residual per player slot, a pose path that bypasses the shared dense gate, fewer resampled tokens for pose and players, and layer normalization of the condition content before the time features are added. Each raised the training loss on both screens. The closest, the POV-player state residual, was continued for 100 paired updates and evaluated on the same 120-second window: its training loss was 0.09\% lower, but its gradient norm was 2.7 times higher, 12 of 100 updates were clipped against none, and the squared error of its generated video against the recording was 38.6\%, 9.1\%, and 1.6\% higher over the first 32 and 64 seconds and the whole 120 seconds. We kept the design without local branches, with eight tokens each for state, pose, and players and the shared pose gate.

\begin{table}[t]
\centering
\caption{\textbf{Local-branch screens.} Matched 20-update runs from the visual model on one eight-GPU node. Loss is the mean training loss, given for the baseline and as the change relative to it; clipped counts the updates out of 20 whose gradient was clipped, on the short and long screens. Lower is better in every column.}
\label{tab:neg_sidecar}
\small
\begin{tabularx}{\linewidth}{@{}Y r r c@{}}
\toprule
Change & Loss, 8\,s & Loss, 32--120\,s & Clipped \\
\midrule
None (kept) & 0.2474 & 0.2866 & 2 / 0 \\
POV-player state residual & +1.16\% & +0.18\% & 7 / 4 \\
Per-player-slot residual & +3.52\% & +2.52\% & 8 / 2 \\
Pose without the shared gate & +0.49\% & +0.22\% & 8 / 2 \\
4 tokens for pose and players & +1.05\% & +0.19\% & 1 / 0 \\
Normalized condition content & +0.11\% & +0.12\% & 1 / 0 \\
\bottomrule
\end{tabularx}
\end{table}

\paragraph{A room residual from the map graph.} A further branch (\cref{fig:arch_branches}) pooled the map-graph nodes by room and added the features of the POV player's current room, frame by frame, as a gated residual on the video tokens, so that a room sequence such as A$\to$B$\to$A would be visible in every frame. In a paired 100-update continuation of the map-aware-v1 model after 6,500 updates, on 1,680 windows with room changes, floor changes, and revisits, its zero-initialized gate reached a root-mean-square value of only $5\times10^{-4}$, and the final training loss was 0.2449 against 0.2451 without the branch. We left it off; the POV player's rooms are carried by the node roles and route steps of the global graph tokens (\cref{sec:map_graph}).

\paragraph{Graph edges.} On the map-aware-v1 model after 14,800 updates, we measured the paired training loss on all seven maps under input interventions. Removing every graph edge while keeping the nodes changed the loss by $+1.7\times10^{-5}$ and made it worse on only three maps. Keeping only the map identity, without node content, positions, or edges, raised it by 0.093 on all seven. For comparison, zeroing the dense geometry raster raised it by $8.5\times10^{-4}$ on all seven maps, and zeroing the observation memory lowered it by $3.2\times10^{-4}$. The graph's contribution lies in its nodes, not in message passing along its edges, so we did not try stronger graph networks. A change in loss is not the same as a change in the video: on a later map-aware-v1 model, zeroing the graph content left the layout of generated video almost unchanged (\cref{sec:training_problems}).

\paragraph{Cosmos-native geometry and camera paths.} Cosmos3-Nano has its own input paths for control videos and camera poses (\cref{fig:arch_branches}). We tested replacing our map-view encoder by the native control path, which passes the raycast log depth, copied to three channels, as a clean video item through the frozen VAE and the pretrained input projection; and replacing our 16-value pose encoder by the native relative camera pose of nine values per frame transition, three for translation and six for rotation. All four combinations started from the map-aware-v1 model after 14,800 updates with fresh optimizers, the same seed, and the same data order; they were screened at 40 updates, and the current design and the best alternative continued to 100 (\cref{tab:neg_native}). Pixel error favored the native paths. After 100 updates the fully native combination had 13.9\% lower squared error and was lower on five of seven maps, but in a blind review of anonymized videos it was preferred on three maps and the current design on four, and it showed severe structural errors, such as wrong room transitions or late-window instability, on four maps against one. We rejected the swap: lower pixel error came with worse structure. The comparison favors the current encoders, which had been trained for 14,800 updates. A comparison of all four from the visual model was started and stopped, because the native path receives only the depth of the eight geometry channels, without normals, hit validity, or surface classes, so the arms did not see the same map information.

\begin{table}[t]
\centering
\caption{\textbf{Swapping in the native Cosmos paths.} All runs start from the map-aware-v1 model after 14,800 updates. Errors are against the recording, with pixel values in $[-1,1]$ (lower is better): four windows at 40 updates, seven maps at 100 updates. Review counts the maps on which a blind review of anonymized videos preferred the design; severe counts maps with severe structural errors.}
\label{tab:neg_native}
\small
\begin{tabular}{@{}llccccc@{}}
\toprule
& & \multicolumn{2}{c}{40 updates} & \multicolumn{3}{c}{100 updates} \\
\cmidrule(lr){3-4}\cmidrule(lr){5-7}
Geometry & Pose & MSE / MAE & Review & MSE / MAE & Review & Severe \\
\midrule
Ours & Ours & 0.304 / 0.424 & reference & 0.272 / 0.399 & 4 of 7 & 1 \\
Native depth & Ours & 0.195 / 0.323 & 2 of 4 & -- & -- & -- \\
Ours & Native camera & 0.419 / 0.503 & not passed & -- & -- & -- \\
Native depth & Native camera & 0.224 / 0.350 & 3 of 4 & 0.234 / 0.358 & 3 of 7 & 4 \\
\bottomrule
\end{tabular}
\end{table}

\subsection{Hands, weapon, and player shape}
\label{app:negative_shape}

\paragraph{An ambiguous weapon field.} In map-aware-v1 the numeric weapon field merged different items: in the 56 evaluation windows, the value 0 stood for a high-explosive grenade, the C4 explosive, and two knife models. The weapon was therefore not identifiable from the state. We replaced the field by explicit weapon semantics before the weapon-conditioning experiments below.

\begin{figure}[!tbp]
\centering
\includegraphics[width=\linewidth]{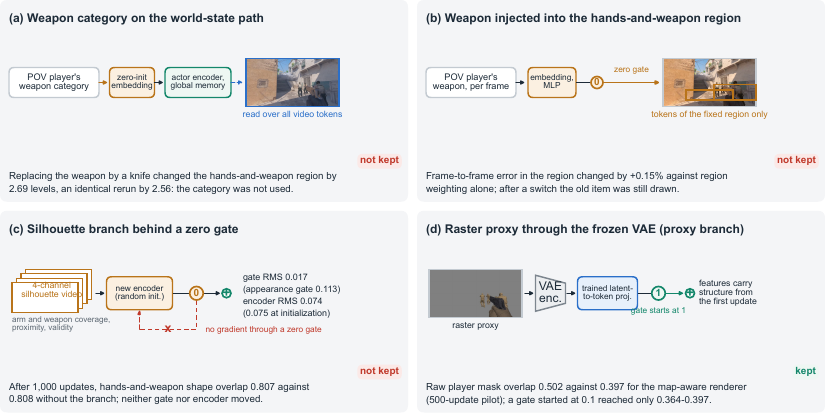}
\caption{\textbf{Four ways to give the renderer the hands, weapon, and player shape.} (a,b)~Pilots (ii) and (iv): the POV player's weapon category through the world-state path, read over all video tokens, and a weapon embedding added through a zero gate to the tokens of the fixed hands-and-weapon region (outlined). (c)~A posed silhouette video through a new encoder behind a zero gate: the gate passes no gradient to the randomly initialized encoder, and the gate sees only random features, so neither trained. (d)~The proxy branch: the raster proxy passes through the frozen VAE and the trained latent-to-token projection, and its gate starts at one (\cref{sec:proxy_branch}). Images: recorded frame and raster proxy of view~2 of the Dust2 window at 2.0\,s.}
\label{fig:arch_shape}
\end{figure}

\Cref{fig:arch_shape} draws the four ways of conditioning the hands, weapon, and player shape that this subsection compares.

\paragraph{Weapon identity, region weighting, and direct injection.} After a weapon switch the renderer often drew the previous or a deformed weapon for about one second after the new one was recognizable in the recording, and firing or drawing a weapon could melt it. Switches are not rare: 464 of the 891 eligible windows early in the training plan contain one. Starting from the 1,500-update appearance run of \cref{sec:training_problems}, four 500-update pilots were compared with controls continued on the same data: (i)~a doubled flow-loss weight in the fixed hands-and-weapon region, with windows containing reloads, switches, and inspections moved earlier in the data order; (ii)~(i) plus a zero-initialized embedding of the POV player's weapon category on the world-state path; (iii)~the region weight alone; and (iv)~(iii) plus a direct injection of the POV player's weapon into the tokens of the hands-and-weapon region through a zero-initialized gate. None met its threshold. We measured the error of frame-to-frame change in the region, generated against recorded, during hands-and-weapon events. Its paired median changed by $+1.8\%$ and $-0.3\%$ for (i) and (ii) relative to the control, against a required 10\% reduction, by $+0.4\%$ for (iii) relative to the control, and by $+0.15\%$ for (iv) relative to (iii). Replacing the POV player's weapon by a knife, or keeping the previous weapon, changed the hands-and-weapon region of (ii) and (iv) no more than rerunning with identical inputs: for (iv), 2.69 and 2.63 against 2.56 for the rerun. In switch windows every arm kept drawing the old item, for example the C4 instead of a pistol. A probe of (ii) showed that the weapon signal reaches the actor encoder and the global readout, but that the readout contributes little to the backbone and is not localized to the region; in (iv), the gradient with respect to the weapon has appreciable size only at nearly pure noise, a small share of training.

\paragraph{A learned silhouette branch behind a zero gate.} We then rendered posed first-person arm and weapon models, with a camera calibrated per player, into a four-channel silhouette video (arm and weapon coverage, nearest-surface proximity, and validity) and added it through a new encoder of the map-view type and a zero-initialized per-channel gate. After 1,000 updates from the map-aware renderer, the hands-and-weapon shape overlap matched that of a control continued without the branch (0.807 and 0.808). The weights explain why: the gate's root-mean-square value was 0.017, against 0.113 for the appearance gate, and the encoder's first layer had a root-mean-square value of 0.074, as at random initialization (0.075). A zero gate passes no gradient to the encoder, and the gate receives gradient only through random encoder features, so neither moves. The proxy branch avoids this (\cref{sec:proxy_branch}): its proxy is encoded by the frozen VAE and the trained latent-to-token projection, so its features carry structure from the first update, and its gate starts at one. Starting the gate at 0.1 was not compensated by a larger proxy-region loss weight (\cref{tab:pilots}).

\paragraph{Imposing the pose at sampling time.} Before training the proxy branch, we tested whether posed player renders could be imposed during sampling alone. For noise levels $\sigma\ge0.9$, the first 8 of 20 sampler calls, the predicted clean latent was pulled toward the VAE encoding of the render inside the player regions. On 170 reliable players in 40 views of the map-aware renderer, raw mask overlap rose from 0.397 to 0.428 (median gain 0.025; 113 players improved), short of the required 0.05. The output copied the flat shading of the render, a translucent ghost appeared at the render wherever the model placed its own player elsewhere, and the frame outside the players changed by 5.0 levels, against 2.3 for a rerun. The proxy has to be learned with the renderer.

\paragraph{The autoencoder is not the bottleneck.} On 362 reliable players of the synchronized benchmark, the shape-only overlap of SAM~2 masks (\cref{sec:metrics}) is 0.933 after a VAE round trip of the recorded frames, but 0.545 for the map-aware renderer and 0.556 for the final model, no better than an upright cylinder placed at each player's position (0.565). Player shape is lost in generation, not in the autoencoder; the proxy branch addresses it.

\paragraph{Proxy-branch pilots.} Four 500-update pilots of the proxy branch (\cref{sec:proxy_branch}) share the same starting point and budget but differ in gate initialization and proxy-region weighting (\cref{tab:pilots}). Initializing the gate to one with region coefficient one gives the highest raw IoU of the four configurations. A smaller initial gate does not reach the same result by increasing the proxy-region weight: at gate 0.1, coefficients 0, 1, and 3 give raw IoUs of 0.397, 0.364, and 0.392.

\begin{table}[!htbp]
\caption{\textbf{500-update proxy pilots.} All four start from the map-aware renderer with a fresh optimizer, train on eight H100 GPUs with one window per update and 20 warm-up updates, use the same data order, and are evaluated on the same 170 retained instances. The map-aware renderer is shown for reference.}
\label{tab:pilots}
\centering\small
\setlength{\tabcolsep}{4pt}
\begin{tabular}{@{}lrrrrr@{}}
\toprule
Configuration & Initial gate & Region coefficient & Raw IoU $\uparrow$ & Shape IoU $\uparrow$ & MAE $\downarrow$ \\
\midrule
Map-aware renderer & -- & -- & 0.397 & 0.549 & 33.226 \\
Small gate, weighted & 0.1 & 1 & 0.364 & 0.528 & 34.044 \\
Small gate, unweighted & 0.1 & 0 & 0.397 & 0.527 & 33.984 \\
Selected pilot & 1.0 & 1 & \textbf{0.502} & \textbf{0.601} & \textbf{32.894} \\
Small gate, stronger weight & 0.1 & 3 & 0.392 & 0.532 & 33.570 \\
\bottomrule
\end{tabular}
\end{table}

On the hands and weapon, the selected pilot agrees more with the proxy edges than the final proxy-refined renderer (0.577 against 0.449) but reproduces the recorded appearance less closely (foreground MAE 39.725 against 35.785); the final run, with proxy dropout and right-handed views only, trades part of that edge agreement for appearance fidelity.

\subsection{Multiview alignment}
\label{app:negative_multiview}
Three single-node runs of 152 updates, ten views per update, started from the map-aware renderer at 256p and differed in the views and losses of each window: (a)~all living players without a cross-view term, (b)~all living players with the cross-view term of \cref{eq:cross_view_training}, and (c)~only views that share static surfaces, with the term. The cross-view color difference of generated frames, relative to that of the recordings, was 1.58, 1.53, and 1.53 during training; the difference between (b) and (a) was not significant. On a validation set of 112 eight-second 720p windows, seven maps with half of the windows containing a weapon switch, (b) had higher color, normal, and depth error than both its parent and (a), while (c) was better than the parent on all four measures (\cref{tab:neg_multiview}). Enforcing agreement between views that see little of the same scene costs quality; Stage~4 therefore keeps only co-visible views (\cref{sec:data_stages}).

\begin{table}[t]
\centering
\caption{\textbf{Which views to align.} Medians over 112 validation windows of the per-window mean over seconds 4--8, with the measures of \cref{tab:anchoring_history}. All arms start from the map-aware renderer and train for 152 updates of ten views: (a)~all living players without the cross-view term, (b)~all living players with it, (c)~only co-visible views with it.}
\label{tab:neg_multiview}
\small
\begin{tabularx}{\linewidth}{@{}Y r r r r@{}}
\toprule
Metric & Map-aware & (a) & (b) & (c) \\
\midrule
Normal error ($^\circ$) $\downarrow$ & 7.39 & 7.57 & 8.07 & 7.25 \\
Depth absolute-relative error $\downarrow$ & 0.129 & 0.127 & 0.142 & 0.113 \\
Layout correlation $\uparrow$ & 0.709 & 0.725 & 0.711 & 0.732 \\
New-region RGB error $\downarrow$ & 15.38 & 15.69 & 16.60 & 15.27 \\
\bottomrule
\end{tabularx}
\end{table}

\subsection{Real-time generation}
\label{app:negative_causal}
\begin{figure}[!tbp]
\centering
\includegraphics[width=\linewidth]{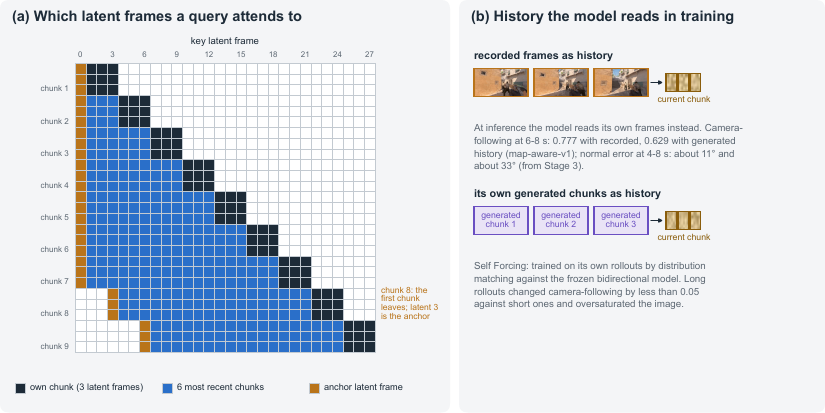}
\caption{\textbf{Chunk-causal attention of the real-time attempts.} (a)~Latent frames visible to each query: its own chunk of three latent frames in both directions, the six most recent earlier chunks, and one anchor latent frame, which is the first latent frame until the window slides and then the last latent frame of the chunk that left it. (b)~Reference-history training reads recorded frames as history; Self Forcing reads the model's own generated chunks. The numbers are those of this subsection, and the frames in (b) are recorded frames of the Dust2 window.}
\label{fig:arch_causal}
\end{figure}

The bidirectional renderer needs the state trajectory of the whole window and many denoising steps; live play needs a model that generates short chunks from past frames only. All attempts below use chunk-causal attention with three latent frames per chunk, attending to the six most recent chunks and one anchor latent frame (\cref{fig:arch_causal}).

\paragraph{Training on reference history only.} The first causal model started from the map-aware-v1 model with complete player state and actions and was trained with reference frames as history, using a perceptual loss, the feature distance of a frozen InternVideo2 video encoder, as the only visual objective; the latent flow loss was logged but not optimized. At inference the model reads its own history and writes its own frames into the observation memory. Generations followed the camera too little and drifted in scene and texture. As a camera-following measure we use the agreement of the two-dimensional optical-flow direction in the upper part of the image with the recording (one means the same direction). On seven clips at 6--8\,s it was 0.629 with generated history and 0.777 with reference history. From the same causal model, a paired 1,000-update continuation with the corrected $106.26^\circ$ raycasts lowered this measure to 0.074, while a continuation with the original $90^\circ$ raycasts gave 0.481 (32 windows, two seeds); conditions learned on wrong geometry did not adapt to the corrected geometry, consistent with the decision of Stage~3 to learn them again from the visual model.

\paragraph{Self-generated history with distribution matching.} Following Self Forcing \citep{huang2025selfforcing}, we trained this causal model on its own rollouts with the distribution-matching objective used there and in CausVid \citep{yin2025causvid}, with the frozen bidirectional model as the reference score. Four variants started from the same causal model: short rollouts, long rollouts, long rollouts mixed with reference history, and long rollouts with an auxiliary flow loss. Evaluated after 200 student updates on 32 windows with two seeds, the long-rollout variants changed the camera-following measure at 6--8\,s by less than 0.05 relative to short rollouts and improved it in only 30--57\% of the windows, against a required 0.05 and 70\%. They reduced late blur but oversaturated the image: relative to the recording, sharpness rose to 1.86--2.13, saturation to 1.43--1.52, and contrast to 1.33--1.37.

\paragraph{Reference history with the flow loss restored.} After calibration, we repeated reference-history training from Stage~3 after 16,000 updates, keeping the perceptual loss and the geometry losses and adding the flow loss with weight $\alpha\in\{0,1,10\}$, for 1,000 updates at 256p each. With reference history, 500 updates lowered the median normal error from 22.6$^\circ$ to about 10.8$^\circ$, with no measurable difference between $\alpha=0$ and $\alpha=1$; $\alpha=10$ raised the training normal loss by 17--32\% relative to $\alpha=0$ and was dropped. With generated history, the 4--8\,s normal error was 38.8$^\circ$ for the parent, 36.9$^\circ$ for $\alpha=0$, and 33.0$^\circ$ for $\alpha=1$ after 1,000 updates. The gap between about 11$^\circ$ with reference history and about 33$^\circ$ with generated history comes from accumulated error, which no loss weight closes. None of these recipes has a separate distillation stage between reference-history training and training on generated history; this is the part of the route to live generation (\cref{sec:limitations}) that remains to be built.

\subsection{What these results suggest}
\label{app:negative_summary}
\begin{itemize}
    \item Keep the pretrained main sequence: add conditions through cross-attention adapters and gated residuals, not as extra video items or per-frame tokens in self-attention.
    \item Give every resampled condition sequence explicit time; learned-query resampling does not see order.
    \item Calibrate the camera of the conditioning geometry before training. Conditions learned on miscalibrated geometry did not recover through continued training, stronger geometry losses, or extra branches.
    \item A new branch needs informative features at initialization. A zero gate in front of a randomly initialized encoder did not train; reusing the frozen VAE and the trained input projection with a gate of one did.
    \item A categorical identity read only through global features was ignored, even with a zero-gated path to its image region; an image-space proxy was used.
    \item Judge changes on structure in video, not on pixel error or loss sensitivity: pixel error favored a path that broke map structure, and inputs that moved the loss could leave the video unchanged.
    \item Training on reference history alone leaves a large gap to generation from the model's own history.
\end{itemize}

\FloatBarrier
\clearpage
% Generated by scripts/prepare_assets.py from existing local artifacts.

\section{Extended Visual Results}

\label{sec:visual_catalogue}

This section shows all 40 engine-evaluation views, temporal comparisons for all seven maps, and all eight scripted POV-player cases, rendered by the proxy-refined renderer (\cref{sec:proxy_branch}).

\subsection{All 40 engine-evaluation views}

\label{sec:all_views}

Views are ordered lexicographically by their source identifier and assigned stable display identifiers V01--V40. The correspondence is recorded in the figure manifest. Every view is shown at frame 128, or four seconds. Columns compare the reference video with the proxy-refined renderer driven by recorded states and by Rust-engine states. Both generated columns use the same fixed default first-person camera. The row labels report the maximum position deviation of the POV player over the entire window. All views are included, among them the six with deviations of 100 world units or more. The panels of this section are shown at the stored $640\times360$ resolution of the evaluation montages.

\begin{figure}[htbp]

\centering

\includegraphics[width=\linewidth,height=0.86\textheight,keepaspectratio]{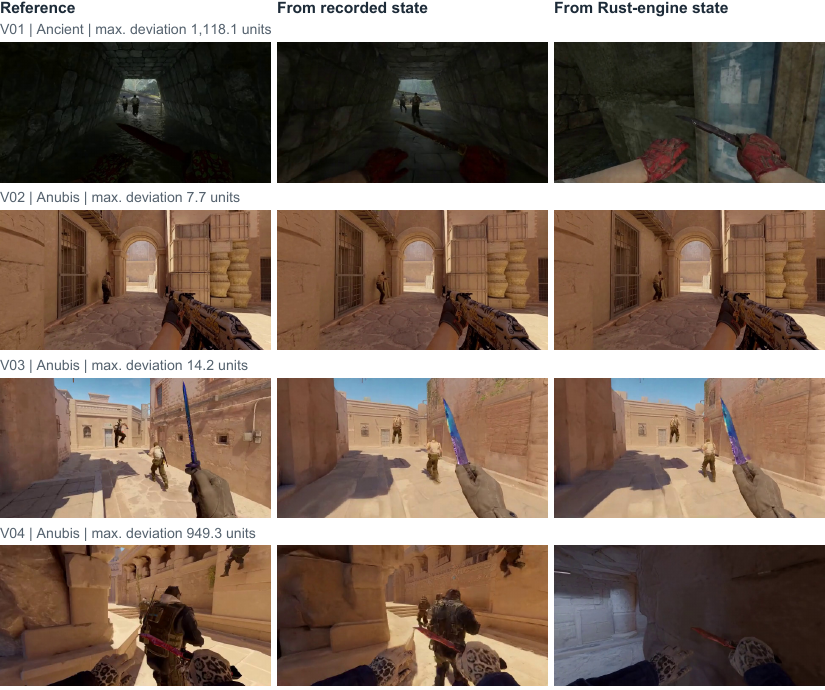}

\caption{\textbf{Complete engine-evaluation catalogue, 1/7.} V01--V04. All panels are at four seconds. Both generated columns use the proxy-refined renderer with the same fixed camera settings, driven by recorded or Rust-engine states. Position deviation in each row is the maximum over the full window.}

\label{fig:all_engine_01}

\end{figure}

\clearpage

\begin{figure}[p]

\centering

\includegraphics[width=\linewidth,height=0.86\textheight,keepaspectratio]{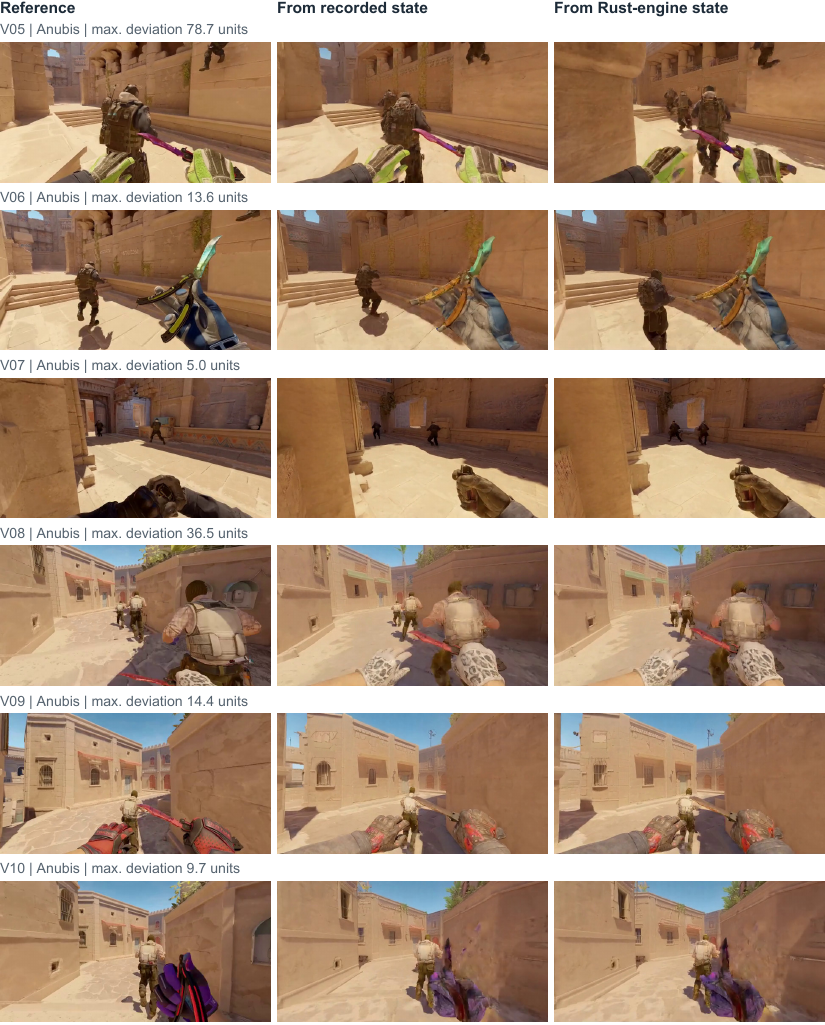}

\caption{\textbf{Complete engine-evaluation catalogue, 2/7.} V05--V10. All panels are at four seconds. Both generated columns use the proxy-refined renderer with the same fixed camera settings, driven by recorded or Rust-engine states. Position deviation in each row is the maximum over the full window.}

\label{fig:all_engine_02}

\end{figure}

\clearpage

\begin{figure}[p]

\centering

\includegraphics[width=\linewidth,height=0.86\textheight,keepaspectratio]{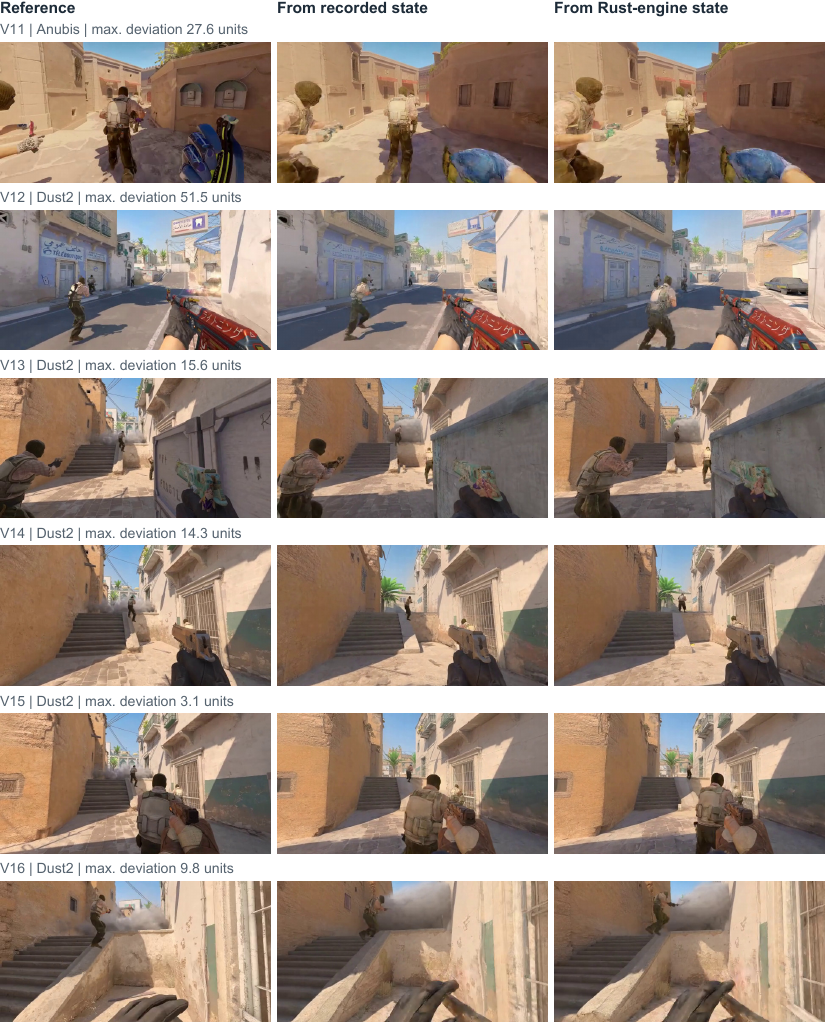}

\caption{\textbf{Complete engine-evaluation catalogue, 3/7.} V11--V16. All panels are at four seconds. Both generated columns use the proxy-refined renderer with the same fixed camera settings, driven by recorded or Rust-engine states. Position deviation in each row is the maximum over the full window.}

\label{fig:all_engine_03}

\end{figure}

\clearpage

\begin{figure}[p]

\centering

\includegraphics[width=\linewidth,height=0.86\textheight,keepaspectratio]{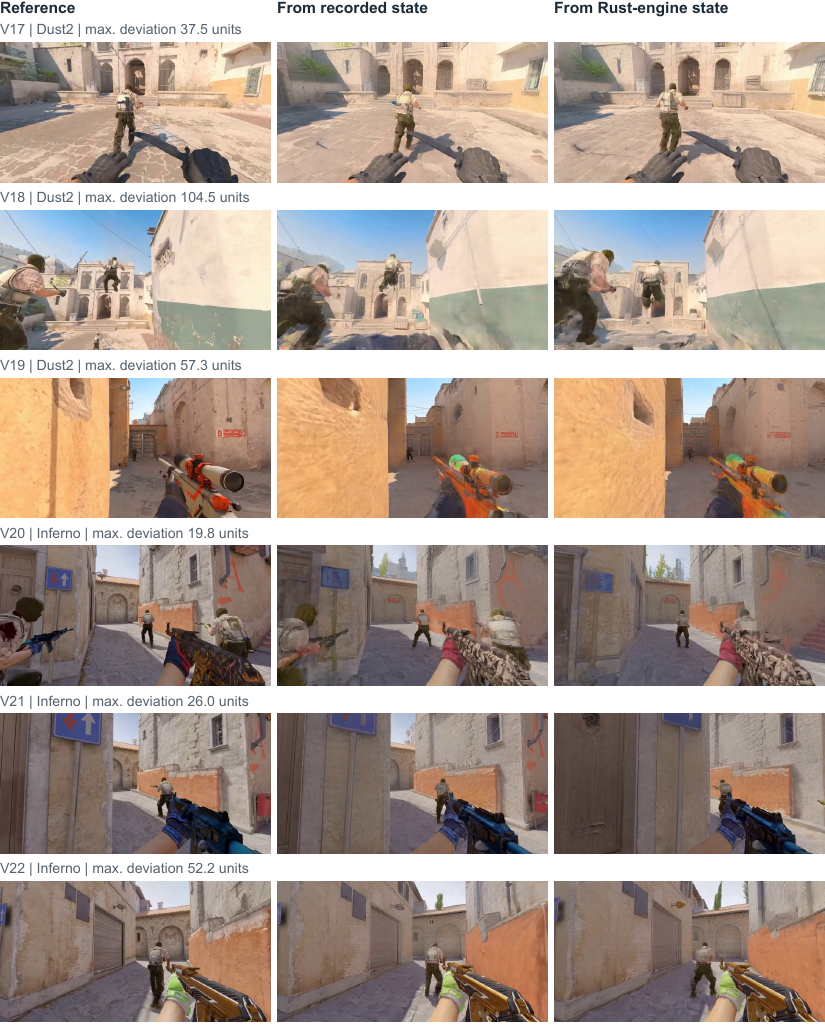}

\caption{\textbf{Complete engine-evaluation catalogue, 4/7.} V17--V22. All panels are at four seconds. Both generated columns use the proxy-refined renderer with the same fixed camera settings, driven by recorded or Rust-engine states. Position deviation in each row is the maximum over the full window.}

\label{fig:all_engine_04}

\end{figure}

\clearpage

\begin{figure}[p]

\centering

\includegraphics[width=\linewidth,height=0.86\textheight,keepaspectratio]{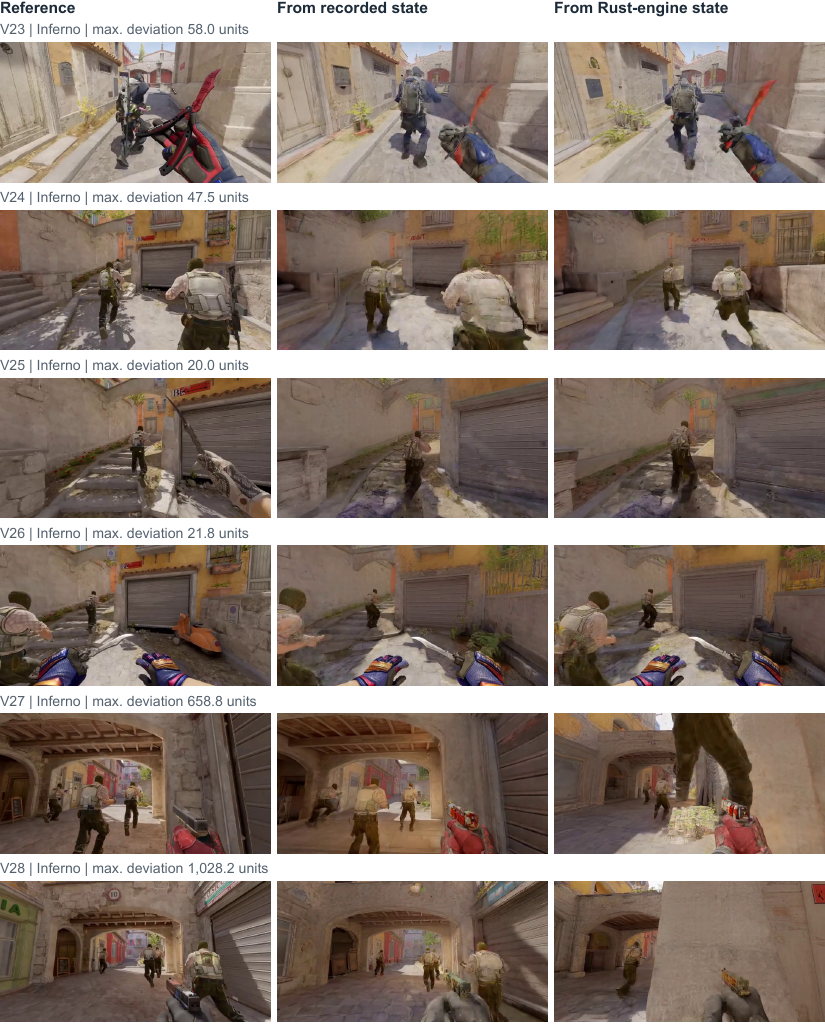}

\caption{\textbf{Complete engine-evaluation catalogue, 5/7.} V23--V28. All panels are at four seconds. Both generated columns use the proxy-refined renderer with the same fixed camera settings, driven by recorded or Rust-engine states. Position deviation in each row is the maximum over the full window.}

\label{fig:all_engine_05}

\end{figure}

\clearpage

\begin{figure}[p]

\centering

\includegraphics[width=\linewidth,height=0.86\textheight,keepaspectratio]{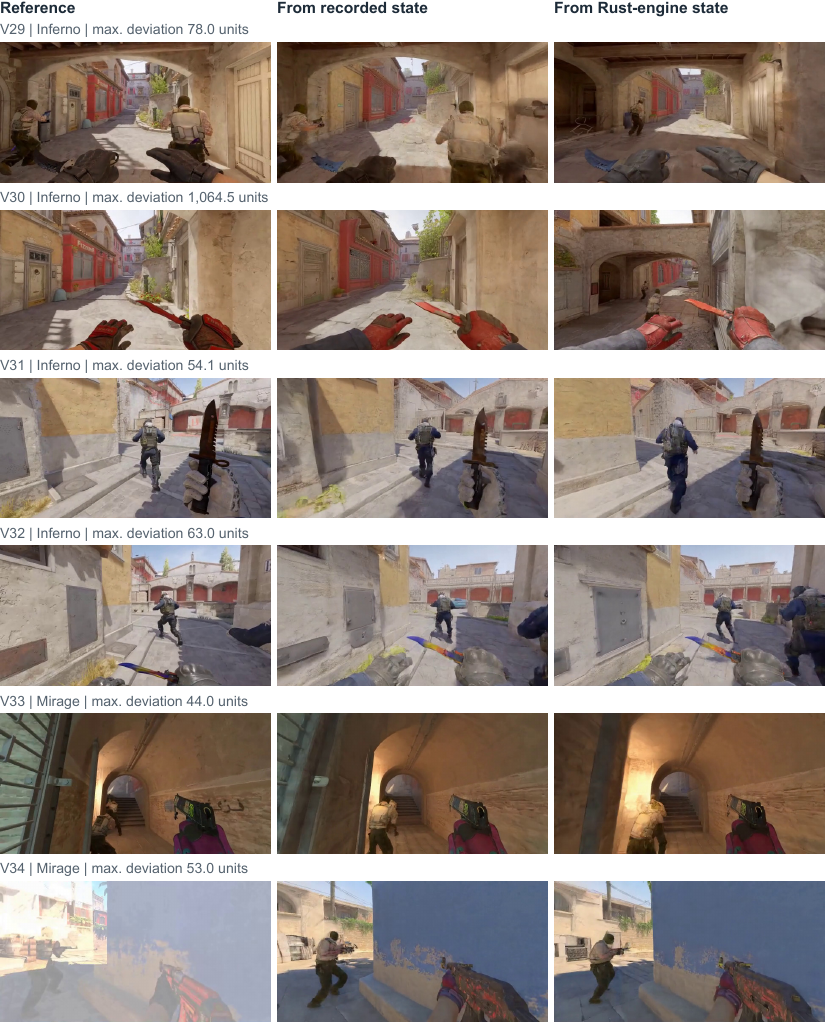}

\caption{\textbf{Complete engine-evaluation catalogue, 6/7.} V29--V34. All panels are at four seconds. Both generated columns use the proxy-refined renderer with the same fixed camera settings, driven by recorded or Rust-engine states. Position deviation in each row is the maximum over the full window.}

\label{fig:all_engine_06}

\end{figure}

\clearpage

\begin{figure}[p]

\centering

\includegraphics[width=\linewidth,height=0.86\textheight,keepaspectratio]{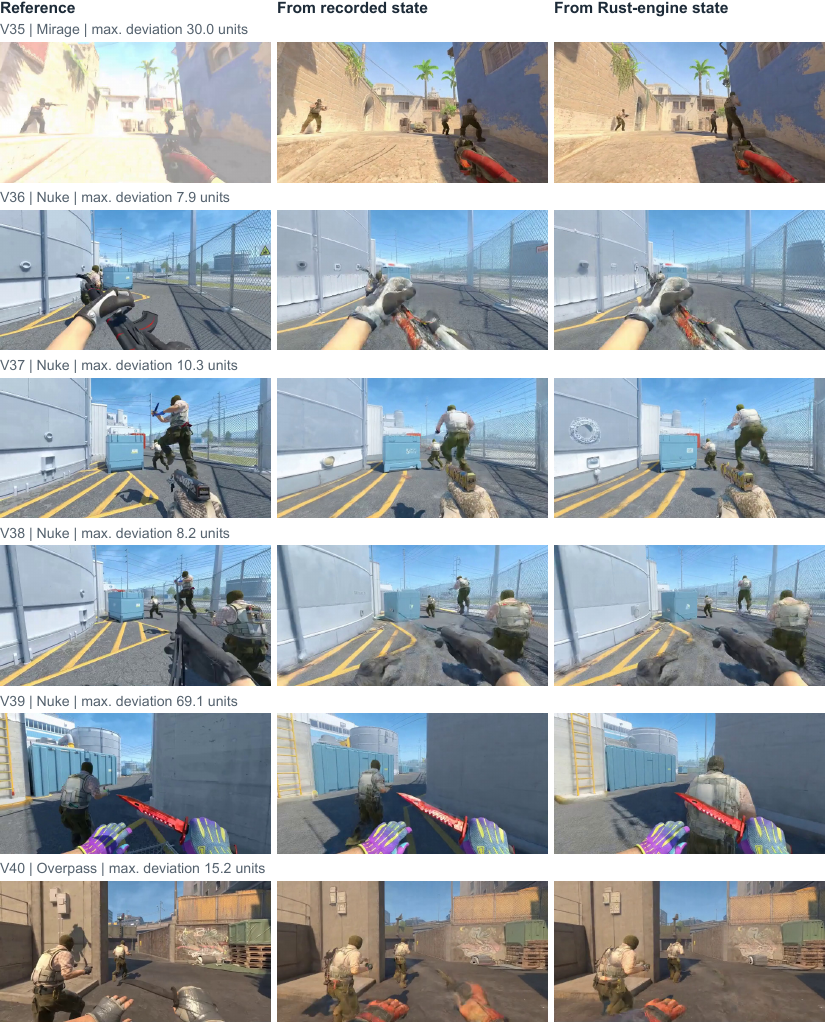}

\caption{\textbf{Complete engine-evaluation catalogue, 7/7.} V35--V40. All panels are at four seconds. Both generated columns use the proxy-refined renderer with the same fixed camera settings, driven by recorded or Rust-engine states. Position deviation in each row is the maximum over the full window.}

\label{fig:all_engine_07}

\end{figure}

\clearpage

\subsection{Seven-map temporal comparisons}

\label{sec:map_timelines}

The seven map representatives are shown at two, four, and seven seconds, with reference, recorded-state generation, and Rust-state generation. Selection and camera conventions match the overview gallery; Ancient's high-deviation case is retained.

\begin{figure}[htbp]

\centering

\includegraphics[width=\linewidth,height=0.86\textheight,keepaspectratio]{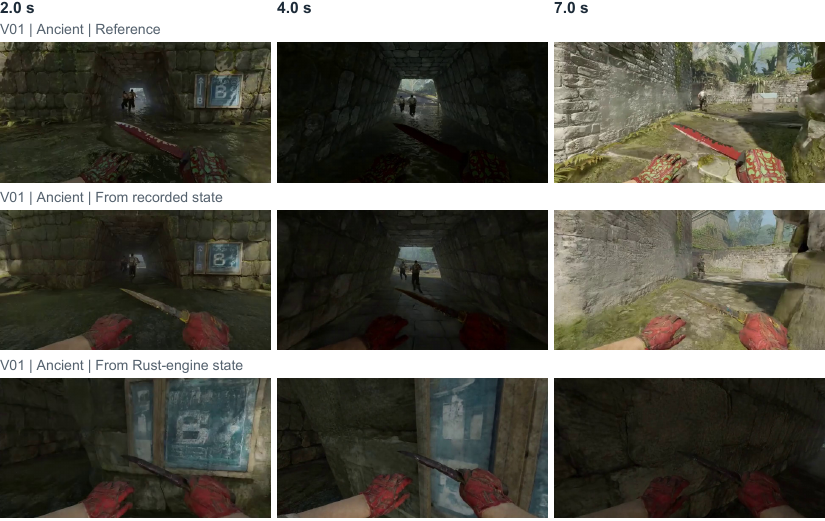}

\caption{\textbf{Temporal comparison: Ancient.} Each group of three rows compares reference, recorded-state generation, and Rust-state generation at the same timestamps. The two generated trajectories use the same renderer and default first-person camera.}

\label{fig:map_timeline_01}

\end{figure}

\clearpage

\begin{figure}[p]

\centering

\includegraphics[width=\linewidth,height=0.86\textheight,keepaspectratio]{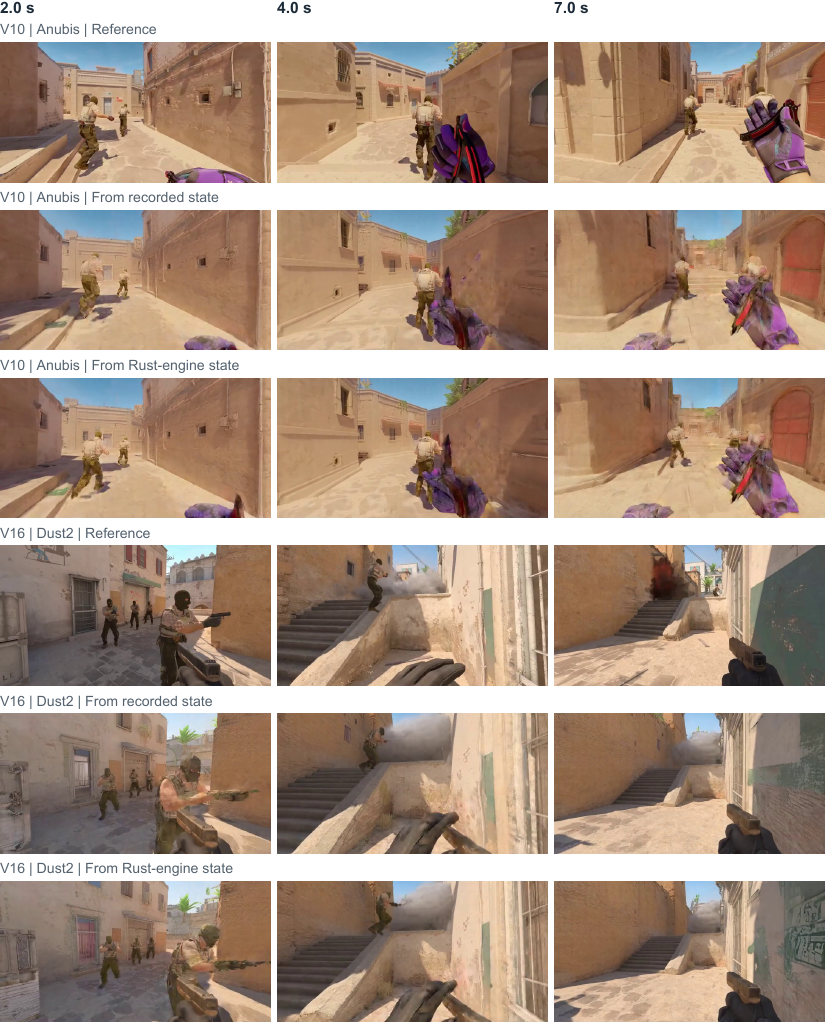}

\caption{\textbf{Temporal comparison: Anubis and Dust2.} Each group of three rows compares reference, recorded-state generation, and Rust-state generation at the same timestamps. The two generated trajectories use the same renderer and default first-person camera.}

\label{fig:map_timeline_02}

\end{figure}

\clearpage

\begin{figure}[p]

\centering

\includegraphics[width=\linewidth,height=0.86\textheight,keepaspectratio]{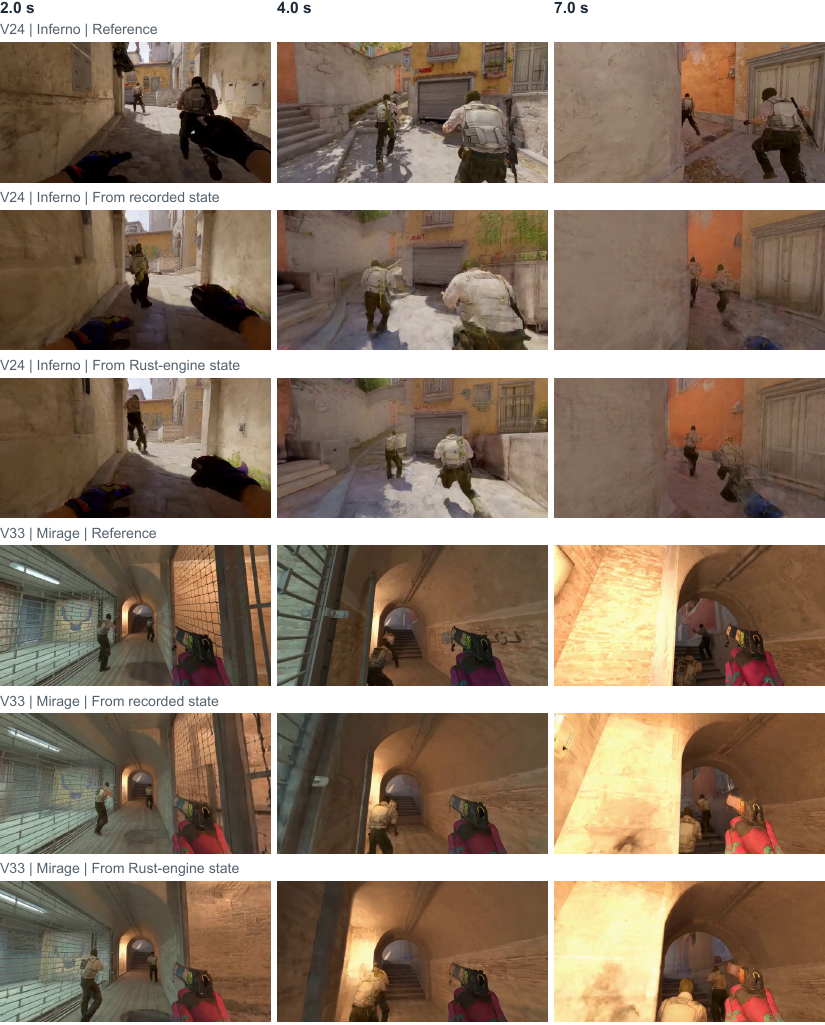}

\caption{\textbf{Temporal comparison: Inferno and Mirage.} Each group of three rows compares reference, recorded-state generation, and Rust-state generation at the same timestamps. The two generated trajectories use the same renderer and default first-person camera.}

\label{fig:map_timeline_03}

\end{figure}

\clearpage

\begin{figure}[p]

\centering

\includegraphics[width=\linewidth,height=0.86\textheight,keepaspectratio]{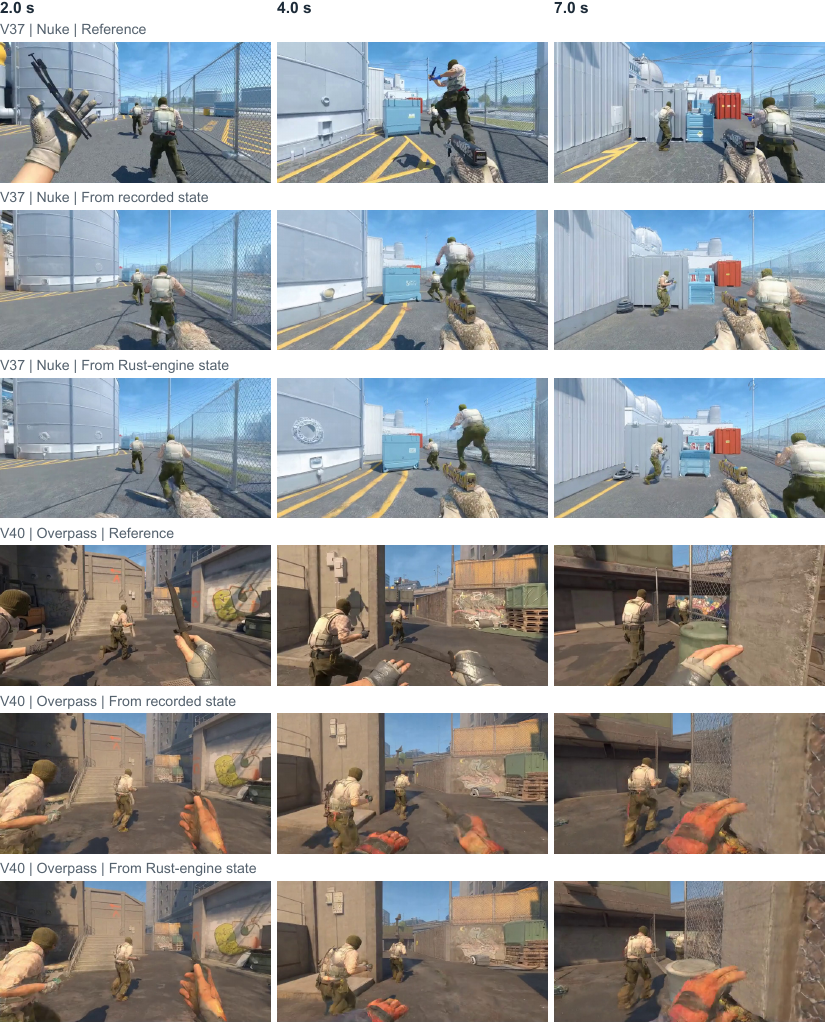}

\caption{\textbf{Temporal comparison: Nuke and Overpass.} Each group of three rows compares reference, recorded-state generation, and Rust-state generation at the same timestamps. The two generated trajectories use the same renderer and default first-person camera.}

\label{fig:map_timeline_04}

\end{figure}

\clearpage

\subsection{All eight scripted POV-player cases}

\label{sec:all_scripts}

All eight available Dust2 scripted POV-player cases are shown below. Each case has a replay-input output row and a scripted POV-player output row, with columns at two, four, and seven seconds. The renderer, map, and default camera convention are shared, while the POV-player trajectory changes through engine inputs. In the scripted protocol, other players keep recorded inputs, combat and death states follow the demo, and round rules are disabled. There is no native reference video for the scripted trajectory. The plates include imperfect and degraded frames.

\begin{figure}[htbp]

\centering

\includegraphics[width=\linewidth,height=0.86\textheight,keepaspectratio]{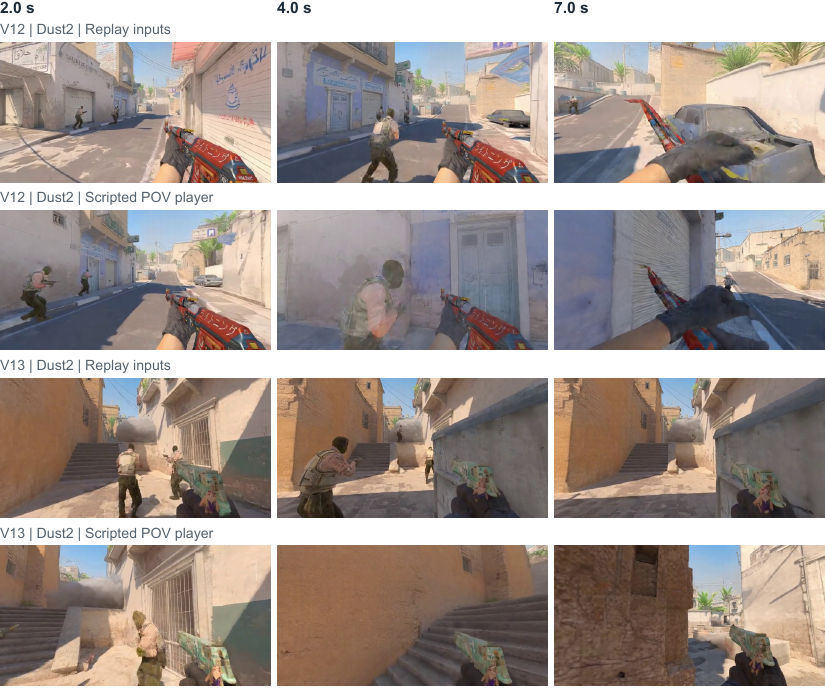}

\caption{\textbf{Scripted POV-player catalogue: V12 and V13.} For each case, compare replay-input rendering with the scripted POV-player rendering below it. The images are generated observations of different engine trajectories. Recorded combat and death states and disabled round rules apply to the scripted case.}

\label{fig:scripted_cases_01}

\end{figure}

\clearpage

\begin{figure}[p]

\centering

\includegraphics[width=\linewidth,height=0.86\textheight,keepaspectratio]{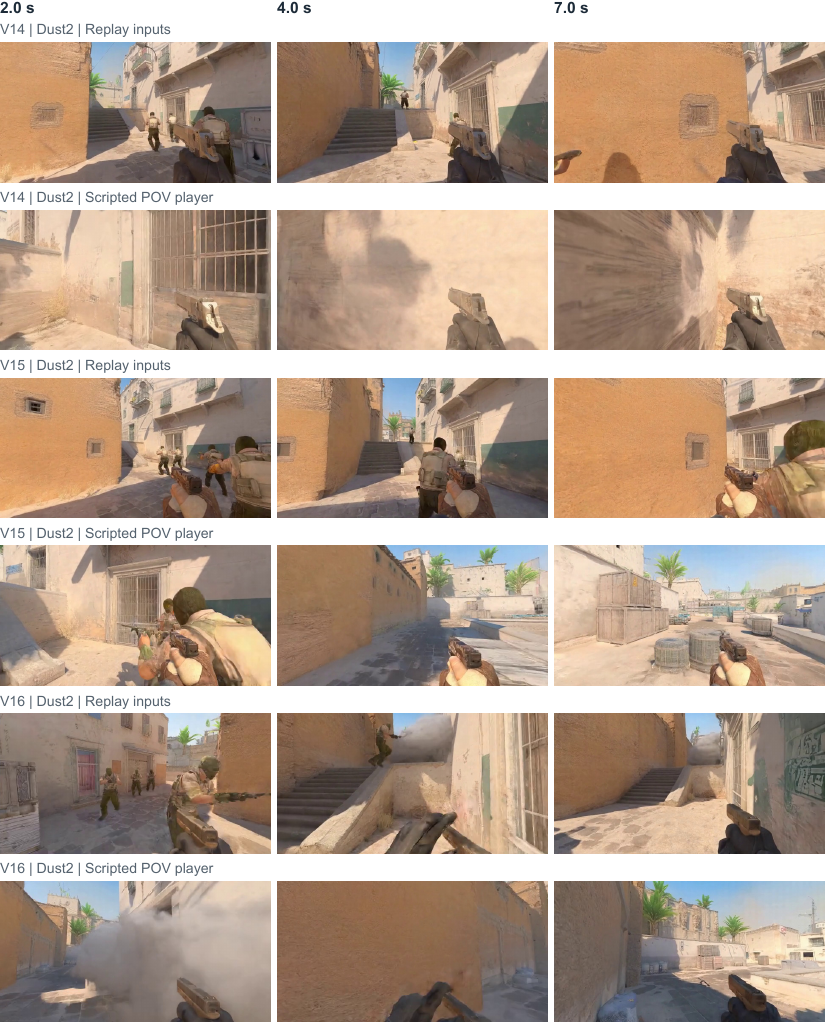}

\caption{\textbf{Scripted POV-player catalogue: V14 and V15 and V16.} For each case, compare replay-input rendering with the scripted POV-player rendering below it. The images are generated observations of different engine trajectories. Recorded combat and death states and disabled round rules apply to the scripted case.}

\label{fig:scripted_cases_02}

\end{figure}

\clearpage

\begin{figure}[p]

\centering

\includegraphics[width=\linewidth,height=0.86\textheight,keepaspectratio]{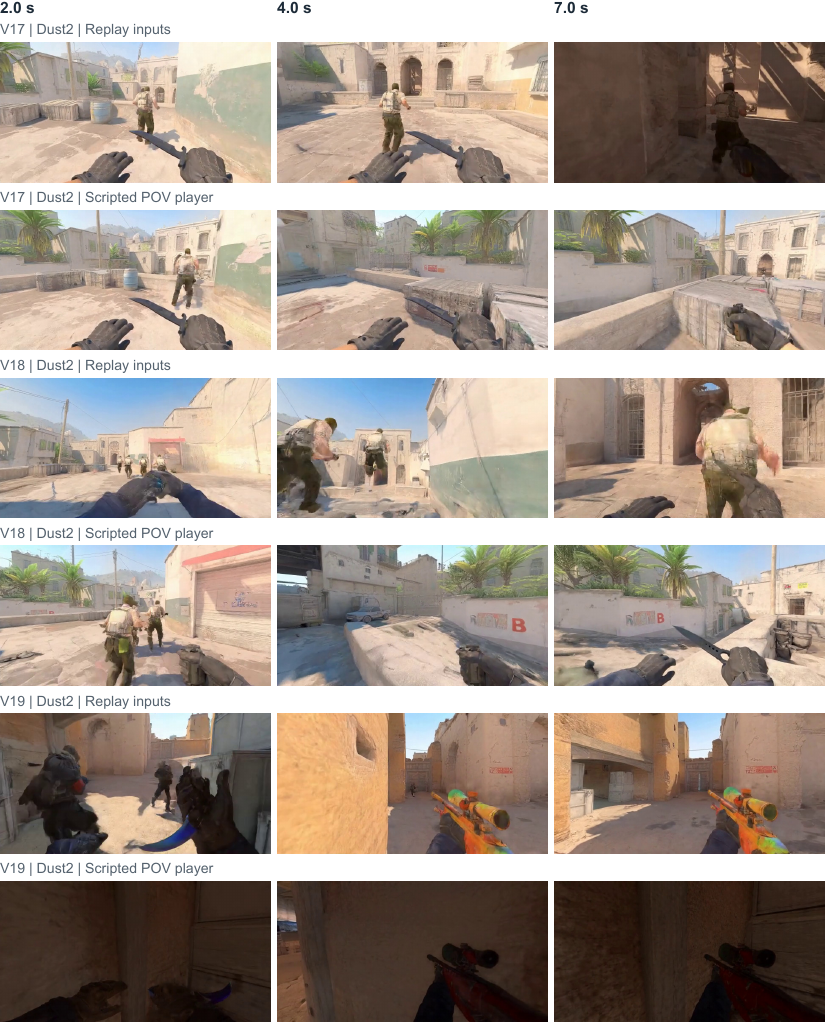}

\caption{\textbf{Scripted POV-player catalogue: V17 and V18 and V19.} For each case, compare replay-input rendering with the scripted POV-player rendering below it. The images are generated observations of different engine trajectories. Recorded combat and death states and disabled round rules apply to the scripted case.}

\label{fig:scripted_cases_03}

\end{figure}

\clearpage

\end{document}